\documentclass{article} 
\usepackage{iclr2027_conference,times}

\usepackage{graphicx}   
\usepackage{booktabs}   
\usepackage{multirow}   
\usepackage{tabularx}   
\usepackage[most]{tcolorbox}  
\usepackage{xcolor}
\usepackage{multicol}
\usepackage{enumitem,titletoc}
\definecolor{headerblue}{HTML}{2F4A7D}
\definecolor{borderblue}{HTML}{3A5F9A}
\definecolor{bggray}{HTML}{F4F6F8}

\usepackage{multirow, colortbl}
\definecolor{lightblue}{RGB}{232, 244, 248}
\definecolor{lightpink}{RGB}{254, 238, 237}

\definecolor{bluelink}{RGB}{0,113,188}
\definecolor{greenlink}{RGB}{0,188,113}

\definecolor{titlebar}{RGB}{224, 224, 220}
\definecolor{closed_models}{RGB}{255, 245, 170}
\definecolor{open_models_small}{RGB}{195, 255, 194}
\definecolor{open_models_large}{RGB}{177, 252, 226}
\definecolor{reasoning_models-c}{RGB}{234, 193, 245}
\definecolor{reasoning_models-o}{RGB}{192, 168, 237}
\definecolor{spatial_specific_models}{RGB}{171, 229, 247}
\definecolor{human_baseline}{RGB}{255, 190, 168}

\usepackage{amsmath,amsfonts,bm}

\def\eqref#1{equation~\ref{#1}}

\def\1{\bm{1}}

\DeclareMathAlphabet{\mathsfit}{\encodingdefault}{\sfdefault}{m}{sl}
\SetMathAlphabet{\mathsfit}{bold}{\encodingdefault}{\sfdefault}{bx}{n}

\usepackage{hyperref}
\usepackage{url}

\newcommand{\benchmarkname}{\textsc{DeepVisualMath}}
\title{\benchmarkname: Comprehensive Evaluation of Visual Mathematical Reasoning in Large Multimodal Models}

\iclrfinalcopy 

\author{%
  {\normalfont
  \textbf{Azmine Toushik Wasi}\textsuperscript{1,2,*}\quad
  \textbf{Wahid Faisal}\textsuperscript{1,3,*}\quad
  \textbf{Mohammed Eunus Ali}\textsuperscript{4}\quad
  \textbf{Md Rizwan Parvez}\textsuperscript{5}}\\[5pt]
  {\normalfont\small\textsuperscript{1}Computational Intelligence and Operations Laboratory (CIOL), Bangladesh}\\
  {\normalfont\small\textsuperscript{2}Surrey Institute for People-Centred AI, University of Surrey, UK}\\
  {\normalfont\small\textsuperscript{3}Shahjalal University of Science and Technology, Bangladesh}\\
  {\normalfont\small\textsuperscript{4}Monash University, Australia}\\
  {\normalfont\small\textsuperscript{5}Qatar Computing Research Institute (QCRI), Qatar}\\[3pt]
  {\normalfont\small\textsuperscript{*}\emph{Equal contribution.}}%
}

\begin{document}

\maketitle

\begin{abstract}
Visual mathematical reasoning requires integrating visual evidence with mathematical concepts, yet its evaluation in multimodal large language models (MLLMs) remains fragmented across benchmarks targeting limited domains and skills. We introduce \benchmarkname{}, a unified benchmark and evaluation framework for holistic assessment of visual mathematical reasoning. The benchmark comprises \textbf{10,298 questions}, organized into \textbf{7 categories, 18 subcategories, and 80 tasks}, spanning applied sciences, continuous mathematics, relational geometry across dimensions, discrete mathematics and formal logic, plane geometry, contextual mathematics, and solid geometry. Beyond the benchmark, we provide an automated curation pipeline, a reproducible evaluation harness, and an automated error analysis framework for detailed diagnosis across the task hierarchy. Evaluation of 10 MLLMs reveals substantial and uneven performance gaps: across models scored on all questions, overall accuracy ranges from 15.50\% to 51.36\%, and the strongest model trails high school students by 34.38 points. Performance also varies markedly across mathematical domains; the leading model achieves 70.94\% in continuous mathematics but only 13.89\% on physics-grounded applied problems, highlighting limitations obscured by aggregate scores. These findings demonstrate that strong performance in one mathematical domain does not imply broad visual mathematical competence. \benchmarkname{} provides a systematic foundation for evaluating these capabilities and identifying priorities for improving mathematical reasoning grounded in visual evidence.

\end{abstract}

\section{Introduction}
Mathematical reasoning is fundamental to scientific discovery, engineering, education, data analysis, and decision making~\citep{hendrycks2021math,cobbe2021gsm8k}. Yet in practice, mathematical concepts rarely appear as plain text alone; they are intrinsically tied to rich visual representations, including geometric constructions, function plots, structured charts, and physical illustrations~\citep{antol2015vqa,johnson2017clevr,masry2022chartqa}. Solving such problems requires models to execute a tightly coupled pipeline: isolating visual primitives, inferring spatial and relational structures, grounding visual evidence into formal mathematical representations, and conducting multi-step symbolic or quantitative reasoning~\citep{lu2024mathvista,zhang2024mathverse}. This interplay between visual perception and formal reasoning demands capabilities that far transcend isolated image understanding or text-based problem solving.

Recent large multimodal models have advanced substantially in visual understanding and instruction following~\citep{alayrac2022flamingo,li2023blip2,liu2023llava,team2023gemini,wang2024qwen2vl}. However, relying solely on aggregate accuracy masks critical failure modes: a model may recognize a diagram yet misread its scale, extract a plotted point but fail to infer the underlying trend, select the correct formula but plug in incorrect visual quantities, or output a correct answer without relying on the image. Aggregate metrics alone obscure whether errors stem from visual perception, mathematical grounding, symbolic reasoning, or numerical computation—conflating distinct competencies into a single score.

\setlength{\textfloatsep}{6pt}
\setlength{\floatsep}{6pt}
\setlength{\abovecaptionskip}{2pt}
\setlength{\belowcaptionskip}{2pt}

\begin{figure*}[t]
    \centering
    \includegraphics[width=\linewidth]{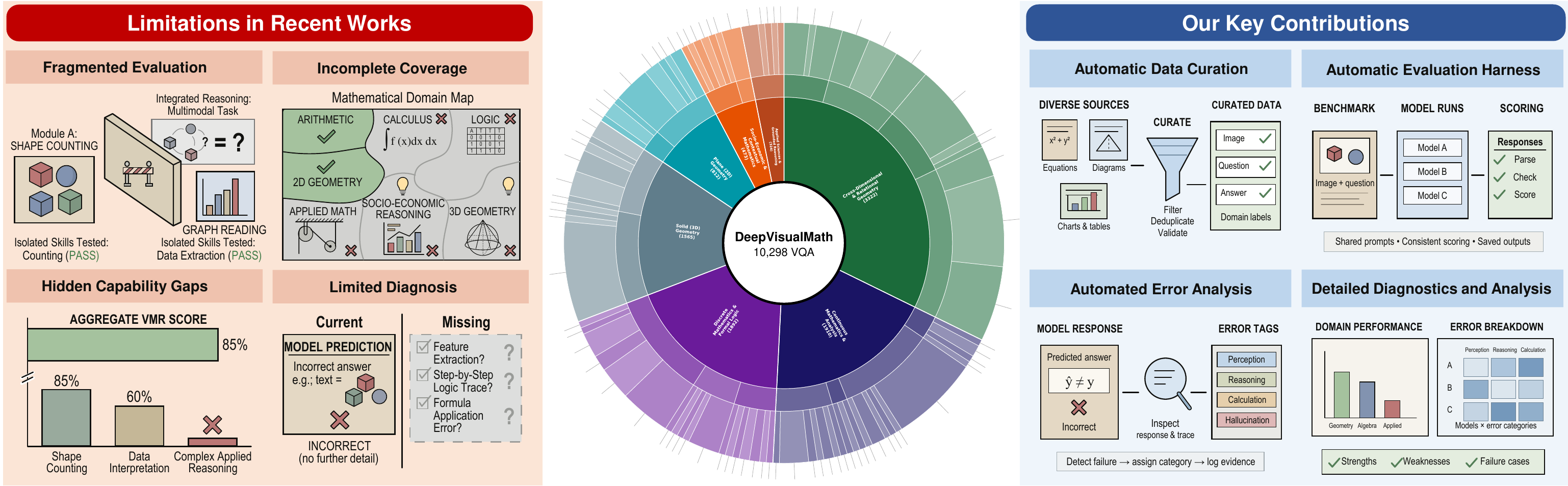}
    \caption{\textbf{Overview of \benchmarkname{}.} Existing benchmarks suffer from fragmented evaluation, incomplete coverage, hidden capability gaps, and limited diagnosis. \benchmarkname{} provides a unified taxonomy of 7 categories, 18 subcategories, and 80 tasks, supported by automated curation, evaluation, and error analysis pipelines for fine grained model assessment.}
    \label{fig:Overall}
\end{figure*}

Existing benchmarks offer valuable but fragmented perspectives on visual mathematical reasoning. Standard text-based datasets such as GSM8K and MATH assess symbolic manipulation and competition-level mathematics without visual grounding~\citep{cobbe2021gsm8k,hendrycks2021math}. Geometry-focused benchmarks (e.g., Geometry3K, GeoQA, UniGeo, TheoremQA) incorporate diagrams but remain restricted to narrow geometric skills~\citep{lu2021geometry3k,chen2021geoqa,chen2022unigeo,chen2023theoremqa}. Similarly, chart- and plot-reading benchmarks (DVQA, PlotQA, ChartQA) emphasize visual data extraction rather than mathematical derivation, while broader multimodal benchmarks like ScienceQA and MMMU cover general scientific knowledge~\citep{kafle2018dvqa,methani2020plotqa,masry2022chartqa,lu2022scienceqa,yue2024mmmu}. Although recent efforts such as MathVista, MathVerse, MATH Vision, and WE MATH combine mathematical problems with visual contexts, they rely on disparate taxonomies, task definitions, and evaluation protocols~\citep{lu2024mathvista,zhang2024mathverse,wang2024mathvision,qiao2025wemath}, making standardized cross-domain comparison and fine-grained diagnosis difficult.

A unified account of visual mathematical competence is therefore still missing. Current evaluations fragment visual mathematics across isolated benchmarks rather than assessing it holistically, leaving major domains -- including continuous analysis, relational geometry across dimensions, discrete logic, applied science, 3D spatial reasoning, socio-economic contexts, and knowledge-grounded reasoning -- evaluated in isolation or omitted altogether. Furthermore, relying on a single aggregate score conflates distinct reasoning stages: visual perception, domain knowledge, symbolic manipulation, and numerical execution. Evaluating these dimensions separately masks critical interdependencies, such as a model succeeding via textual shortcutting rather than visual grounding, or excelling at symbolic computation while failing on spatial relations. Examining these complementary domains jointly across a consistent evaluation harness is therefore essential to reveal systematic capability gaps and track genuine visual mathematical intelligence.

To address this gap, we introduce \benchmarkname{}, a unified benchmark and diagnostic framework for holistic assessment of visual mathematical reasoning in MLLMs (Figure~\ref{fig:Overall}). Rather than treating evaluation as a collection of isolated tasks, \benchmarkname{} provides an integrated framework that standardizes assessment across perceptual, structural, symbolic, quantitative, and knowledge-grounded reasoning. We make the following contributions:

\begin{enumerate}[itemsep=0.3pt, topsep=0.3pt, parsep=0pt, partopsep=0pt,
leftmargin=16pt]
\item \textbf{Comprehensive Taxonomy of Visual Mathematical Reasoning.} We introduce a unified taxonomy with 7 categories, 18 subcategories, and 80 fine-grained tasks spanning continuous, discrete, geometric, applied, and contextual reasoning, enabling analysis beyond a single score.
\item \textbf{Automated Curation, Evaluation, and Error Analysis.}
We introduce a reproducible pipeline for curating, standardizing, verifying, de-duplicating, and balancing heterogeneous visual mathematics resources, producing a benchmark of 10,298 questions with hierarchical error diagnostics spanning perception, mathematical interpretation, reasoning, computation, and answering.
\item \textbf{Large Scale Empirical Study.} We evaluate 10 contemporary MLLMs at category, subcategory, and task levels, revealing systematic capability gaps that remain hidden in narrow benchmarks.
\item \textbf{Agent Based Hard Case Evaluation.} We study difficult instances missed by all evaluated VLMs using three agentic setups: \textit{MathSolver}, a multi agent system, a \textit{Claude Code} agent, and a \textit{Codex} agent. Their ability to solve some of these cases suggests that decomposition and tool assisted reasoning can improve performance on challenging visual mathematics problems.
\end{enumerate}

Current MLLMs are not yet uniformly reliable visual mathematical reasoners. Across models scored on all questions, overall accuracy ranges from \textbf{15.50\%} to \textbf{51.36\%}, with large differences across domains. The strongest model scores \textbf{70.94\%} on Continuous Mathematics and Analysis but only \textbf{13.89\%} on Applied Sciences, a gap of 57 points, and no model comes within 34 points of high school students. Similar variation appears in geometry, discrete mathematics, applied reasoning, and socio economic tasks. Thus, high overall accuracy does not guarantee broad competence. \benchmarkname{} offers a common framework for measuring these differences, identifying weaknesses, and guiding more reliable multimodal mathematical reasoning.

\begin{figure*}
    \centering
    \includegraphics[width=\linewidth]{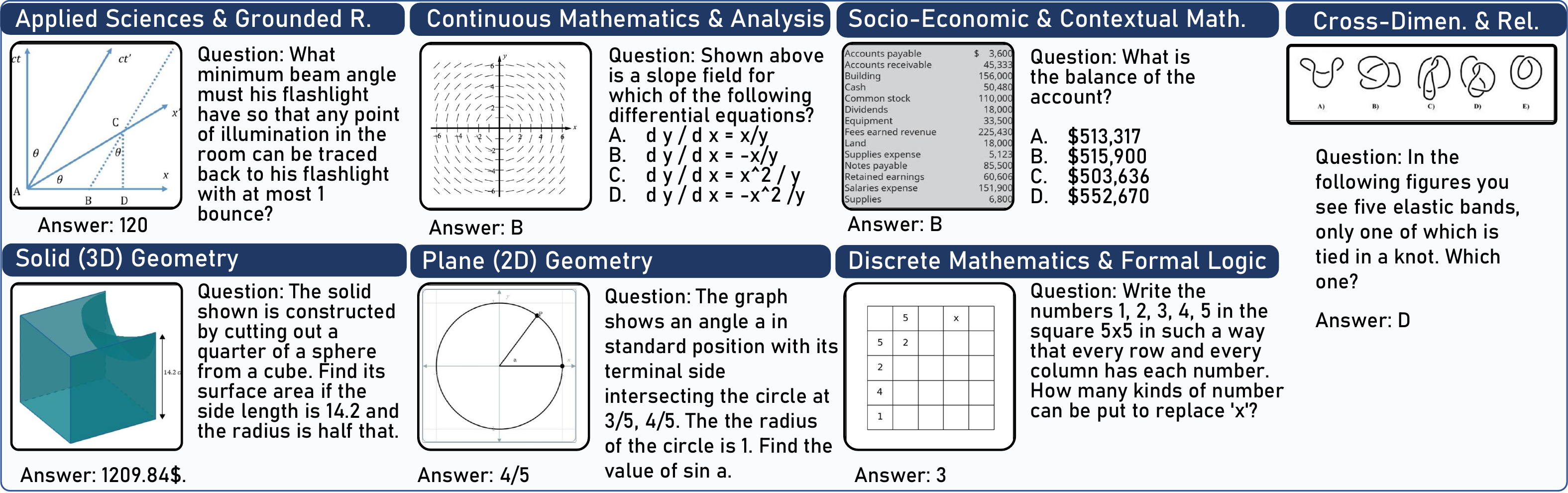}
    \caption{Some representative examples from \benchmarkname{}.}
    \label{fig:DatasetExample}
\end{figure*}

\section{Preliminaries}
\label{sec:preliminaries}

\textbf{Scope and Components.}
Visual mathematical reasoning is the ability to extract mathematical structure
from images and use it to derive a valid answer. It differs from text based
reasoning because it requires interpreting diagrams, plots, tables, charts,
geometric constructions, and symbolic expressions~\citep{lu2024mathvista,
zhang2024mathverse,qiao2025wemath}. It also goes beyond general visual
question answering by requiring mathematical abstraction, symbolic
manipulation, quantitative comparison, and valid derivation~\citep{antol2015vqa,
johnson2017clevr}. We represent the underlying visual content as
$\mathcal{Z}_i=(\mathcal{E}_i,\mathcal{R}_i,\mathcal{M}_i,\mathcal{C}_i)$,
where the four components denote visual entities, their relations, numerical
measurements, and mathematical constraints.

\textbf{Formal Task Model.}
A visual mathematical instance is
$x_i=(I_i,Q_i,A_i^{*},m_i)$, where $I_i$ is the visual input, $Q_i$ is the
question, $A_i^{*}$ is the reference answer, and $m_i$ stores task metadata.
A multimodal model produces
$\widehat{A}_i=f_{\theta}(I_i,Q_i)$ through the reasoning chain
where $\widehat{\mathcal{Z}}_i$ is the grounded mathematical representation
and $\widehat{D}_i$ is the derivation or computation. Reliable performance
therefore requires visual grounding, mathematical abstraction, compositional
derivation, and answer realization, so an error at any stage can invalidate
the final response.

\textbf{Why Partial Evaluation is Insufficient.}
Existing mathematical benchmarks typically isolate one source of difficulty:
MATH and GSM8K focus on symbolic and numerical reasoning~\citep{hendrycks2021math,cobbe2021gsm8k}, geometry benchmarks emphasize diagrammatic and theorem based problems~\citep{lu2021geometry3k,chen2021geoqa,chen2022unigeo}, and chart benchmarks target visual data extraction and comparison~\citep{kafle2018dvqa,methani2020plotqa,masry2022chartqa}. Although recent visual mathematics benchmarks provide broader coverage, they still differ in taxonomy, source distribution, visual complexity, answer format, and evaluation protocol~\citep{lu2024mathvista,zhang2024mathverse,wang2024mathvision,qiao2025wemath}. Realistic visual mathematics often requires several capabilities simultaneously: a question about a transformed figure may involve object identification, geometric interpretation, numerical recovery, comparison, and final calculation, while a three dimensional problem may combine perception, dimensional reasoning, algebra, and measurement.\\
Let $\mathcal{C}=\{c_1,\ldots,c_7\}$ denote the top level categories and
$\mathcal{S}_i\subseteq\mathcal{C}$ the capabilities required by instance
$x_i$, which is compositional when $|\mathcal{S}_i|\geq2$. Since aggregate
accuracy can hide failures on rare or compositional tasks, we report results at
the instance, task, subcategory, category, and overall levels. This hierarchy
distinguishes broad mathematical competence from narrow success on particular
visual problem types and motivates the design of \benchmarkname{}.

\begin{figure*}[t]
    \centering
    \includegraphics[width=\linewidth]{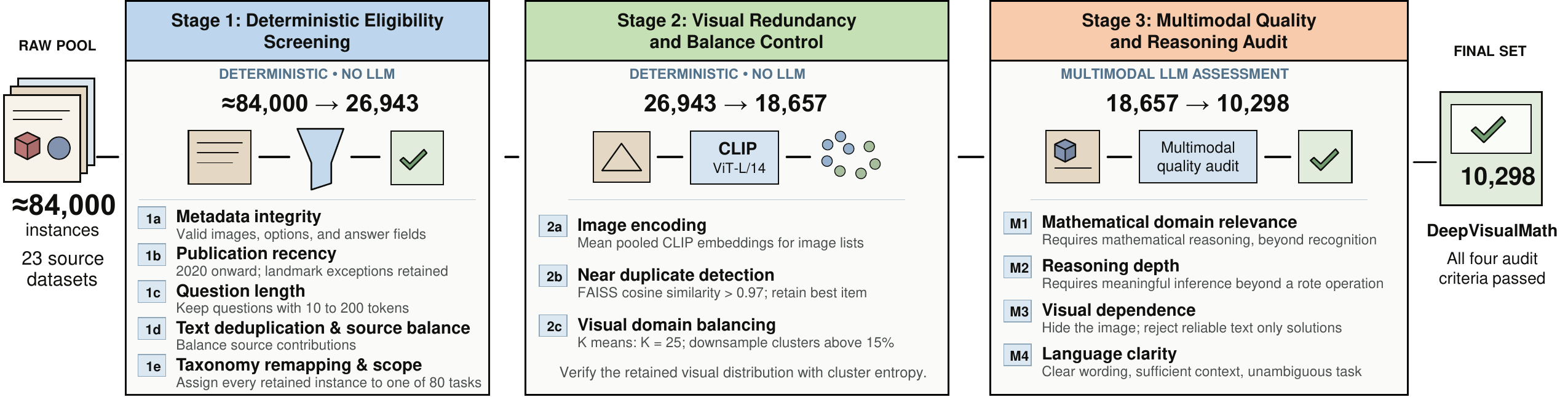}
    \caption{\textbf{Automated curation pipeline for \benchmarkname{}.} Starting from approximately 84,000 instances across 21 datasets, deterministic eligibility screening, visual de-duplication and balancing, and multi-modal quality auditing retain 10,298 instances, with explicit criteria and logged rejection reasons throughout.}
    \label{fig:data-prep}
\end{figure*}

\textbf{A Taxonomy of Visual Mathematical Reasoning.}
\benchmarkname{} organizes visual mathematical reasoning into a four level
hierarchy:
$\text{Category}
\longrightarrow
\text{Subcategory}
\longrightarrow
\text{Task}
\longrightarrow
\text{Instance}$.
The seven top level categories represent complementary mathematical faculties
and visual problem settings. Their distributions are summarized in
Table~\ref{tab:category-breakdown} and some examples are provided in Figure \ref{fig:DatasetExample}.

\begin{enumerate}[itemsep=0.3pt, topsep=0.3pt, parsep=0pt, partopsep=0pt,leftmargin=16pt]

\item \textbf{Applied Sciences and Grounded Reasoning}
(\textit{Applied}; $n=324$, 1 subcategory, 5 tasks).
This category evaluates mathematical reasoning grounded in scientific,
engineering, and real world contexts. Problems may require interpreting
physical quantities, scientific measurements, experimental setups, or applied
formulas from visual evidence.

\item \textbf{Continuous Mathematics and Analysis}
(\textit{Continuous}; $n=1{,}910$, 4 subcategories, 20 tasks).
This category covers functions, limits, derivatives, integrals, rates of
change, continuity, optimization, and the interpretation of graphs or
continuous quantities. It tests whether models can connect visual trends and
curves with the underlying analytical structure.

\item \textbf{Cross Dimensional and Relational Geometry}
(\textit{Cross Dim.}; $n=3{,}322$, 4 subcategories, 12 tasks).
This category focuses on relations that span coordinate systems, dimensions, or
geometric representations, including transformations, projections, distances,
angles, intersections, correspondences, and relationships between visual
objects. It emphasizes structural and relational reasoning beyond a single
geometric theorem.

\item \textbf{Discrete Mathematics and Formal Logic}
(\textit{Discrete}; $n=1{,}892$, 3 subcategories, 18 tasks).
This category includes counting, sequences, sets, combinatorial structures,
graphs, patterns, Boolean relations, and proof like deductions. The relevant
visual evidence may encode symbolic configurations, finite structures, or
logical constraints.

\item \textbf{Plane Geometry}
(\textit{Plane}; $n=812$, 2 subcategories, 8 tasks).
This category evaluates reasoning over two dimensional Euclidean constructions,
including triangles, polygons, circles, angles, lengths, areas, congruence,
similarity, and geometric relations represented in plane diagrams.

\item \textbf{Socio Economic and Contextual Mathematics}
(\textit{Socio Econ.}; $n=473$, 2 subcategories, 7 tasks).
This category covers percentages, ratios, rates, financial quantities,
statistics, population information, and other mathematical problems grounded
in everyday or socio economic contexts. Solving these tasks requires combining
visual information with contextual interpretation.

\item \textbf{Solid Three Dimensional Geometry}
(\textit{Solid}; $n=1{,}565$, 2 subcategories, 10 tasks).
This category evaluates reasoning about three dimensional objects, including
volume, surface area, spatial constructions, nets, cross sections, and
relationships among faces, edges, and vertices. It requires models to infer
three dimensional structure from two dimensional visual representations.
\end{enumerate}

The distinction between Cross Dimensional and Relational Geometry, Plane
Geometry, and Solid Geometry is deliberate. Plane and Solid Geometry focus on
domain specific properties and measurements within two and three dimensional
objects, respectively. Cross Dimensional and Relational Geometry instead
emphasizes transformations, correspondences, projections, and relations that
may connect multiple representations or dimensions. Together, these categories
separate the geometric object being reasoned about from the relational
operations required to interpret it.

\section{\benchmarkname{}}
\label{sec:benchmark}

\benchmarkname{} is a large scale, holistic benchmark for evaluating
mathematical reasoning in vision language models (VLMs). We construct it by
consolidating and curating instances from 21 existing datasets through a
three stage automated pipeline ($\S$\ref{app:curation_pipeline}). The resulting
benchmark contains \textbf{10,298 image question answer pairs}, organized in a
four level hierarchy comprising \textbf{7 categories}, \textbf{18 subcategories},
and \textbf{80 fine grained tasks}. Its taxonomy
spans major dimensions of mathematical reasoning, including arithmetic and
algebraic foundations, continuous analysis, plane and solid geometry,
discrete structures, applied sciences, and socio economic quantitative
reasoning.

Unlike prior benchmarks that focus on narrower portions of visual mathematical
reasoning~\citep{lu2023mathvista,zhang2024mathverse,yue2023mmmu,
chernyshev2024umath}, \benchmarkname{} provides simultaneous coverage across
these complementary capabilities. It supports both multiple choice and open
ended formats, enabling evaluation of discriminative accuracy as well as
generative mathematical reasoning. As shown in
Table~\ref{tab:math_benchmark_comparison_subcat}, \benchmarkname{} is the only
benchmark in the comparison with coverage across all 18 subcategories in our
taxonomy. Representative examples are shown in Figure~\ref{fig:DatasetExample},
while additional examples are
provided in $\S$\ref{sec:examples}.

\subsection{Data Curation Pipeline}
\label{sec:curation_overview}

We construct \benchmarkname{} through a three stage automated curation pipeline
(Figure~\ref{fig:data-prep}, Table~\ref{tab:pipeline_stats}). The pipeline is
designed to be reproducible, scalable, and transferable to other reasoning
domains. Starting from 84,000 instances collected from 20 source datasets, we
apply increasingly strict quality checks and retain 10,298 high quality
instances. Further details are provided in
\S\ref{app:curation_pipeline}.

\textbf{Stage 1: Deterministic Eligibility Screening ($\approx84{,}000 \to 26{,}943$).}
We first apply five deterministic filters without using an LLM. We validate
metadata integrity by checking that image paths resolve and answer fields are
non empty; remove instances associated with pre 2020 annotation artifacts;
retain questions containing between 10 and 200 tokens; remove duplicates and
rebalance categories across source datasets; and remap each instance to our
taxonomy. We also remove any instance that cannot be assigned to one of the
80 tasks in the \benchmarkname{} hierarchy. This final taxonomy check acts as
a quality gate and removes mathematically irrelevant or otherwise incompatible
examples. Together, these filters reduce the raw pool by $\approx$68\%
at zero LLM cost.

\textbf{Stage 2: Visual Redundancy and Distribution Control
($26{,}943 \to 18{,}657$).}
We next remove visual redundancy and control the distribution of image types.
We encode every image using a CLIP ViT-L/14 encoder and index the embeddings
with FAISS. We cluster near duplicates using a cosine similarity threshold of
$0.97$ and retain the instance with the strongest text quality signal from
each cluster, reducing the pool from 26,943 to 23,468 instances. We then apply
$K$ means clustering to the image embeddings, identify over represented visual
domains, and stratified downsample those domains to obtain a more balanced
collection of 18,657 instances. This step shows that approximately 31\% of
the Stage 1 survivors contain near duplicate visual content across source
datasets, redundancy that text only filtering would miss.

\textbf{Stage 3: Multimodal Quality and Reasoning Audit
($18{,}657 \to 10{,}298$).}
Finally, we use a structured multimodal LLM evaluation to score each remaining
instance on four criteria. \textbf{M1} measures mathematical domain relevance,
\textbf{M2} measures the depth of reasoning required, \textbf{M3} measures
visual dependence, namely whether the image contributes essential information
beyond the question text, and \textbf{M4} measures language clarity. We flag
2,795 instances for M1, 1,536 for M2, 6,018 for M3, and 1,685 for M4. We
retain an instance only when it satisfies all four criteria. Because a single
instance may fail multiple criteria, the counts overlap: the combined
reduction is 8,359 instances, approximately 45\% of the Stage 2 pool, rather
than the sum of the individual flagged counts, 12,034.

\noindent\textbf{Benchmark Statistics and Coverage.}
Table~\ref{tab:category_dist} reports the final category distribution. This
distribution is determined by source availability, filtering decisions, and
the per category and per task coverage thresholds; it should therefore be
interpreted as benchmark composition rather than as the prevalence of
mathematical skills in a natural population. Because the overall score is
instance weighted, we also report the unweighted macro average across the
categories included in Table~\ref{tab:category-breakdown} (Macro). The resulting
rankings are highly consistent with the weighted scores, with Kendall's
$\tau=0.933$, at most a two position shift, and the top four and bottom two
models unchanged. Further details on task construction and coverage are
provided in \S\ref{sec:task-design-desc}.

\subsection{Automated Evaluation Harness}
\label{sec:eval_harness}

To support reproducible, large scale evaluation across \textbf{10 models} and
\textbf{10,298 mathematical reasoning instances}, we developed
\textsc{DeepMathEvaluator}, a two stage automated pipeline. First, a structured
LLM judge evaluates each response and produces machine readable signals for
\textit{accuracy}, \textit{off topic content}, and \textit{refusal}. This
separates answer correctness from irrelevant or non responsive outputs and
supports both multiple choice and open ended responses. Second, the harness
summarizes and compares model performance using \textbf{500 resample}
bootstrap confidence intervals, paired McNemar tests with Bonferroni
correction, and Cohen's $d$. 
The harness saves intermediate outputs and skips rows that have already been
processed, allowing evaluations to resume after interruptions and extend to new
models or benchmark items without repeating completed work. Further
implementation details are provided in \S\ref{sec:harness_appendix}, and the
code and reproduction instructions are available through the Code URL in the
submission form.

\begin{table*}[t]
\centering
\caption{\textbf{Accuracy (\%)($\uparrow$) across mathematical reasoning categories, with macro aggregates.} Macro is the unweighted mean across the seven categories.}
\label{tab:category-breakdown}
\resizebox{\textwidth}{!}{%
\begin{tabular}{l|ccccccc|cc}
\toprule
\multirow{2}{*}{\textbf{Model}} 
& \textbf{Cross-Dim.} & \textbf{Discrete} & \textbf{Solid-3D}
& \textbf{Continuous} & \textbf{Applied} & \textbf{Plane-2D}
& \textbf{Socio-Econ.} & \textbf{Overall} & \textbf{Macro} \\
& (\#3322) & (\#1842) & (\#1565) & (\#1398) & (\#836)
& (\#812) & (\#523) & (\#10298) & Avg. \\
\midrule

\multicolumn{10}{l}{\textbf{\textit{Proprietary Models}}} \\

\rowcolor{closed_models!50}
Claude Sonnet 4.6
& 45.45 & 34.04 & 32.42 & 60.52 & 50.36 & 34.98 & 45.32
& 43.04 & 43.30\\

\rowcolor{closed_models!50}
Gemini 2.5 Flash
& 48.42 & 34.75 & 34.79 & 55.99 & 49.82 & 39.98 & 37.86
& 43.84 & 43.09\\

\rowcolor{closed_models!50}
Gemini 3.1 Flash Lite
& 55.52 & \textbf{40.07} & \textbf{39.41} & 63.99 & 51.50 & 46.16 & 46.73
& 49.95 & 49.05\\

\rowcolor{closed_models!50}
Gemini 3.5 Flash
& \textbf{60.54} & 34.64 & 36.36 & \textbf{66.60} & \textbf{56.10} & \textbf{51.23} & \textbf{48.76}
& \textbf{51.36} & \textbf{50.60} \\

\rowcolor{closed_models!50}
GPT-5.4 mini
& 57.10 & 37.35 & 39.11 & 65.52 & 55.86 & 44.33 & 45.32
& 50.27 & 49.23  \\

\midrule
\multicolumn{10}{l}{\textbf{\textit{Open-Source Models}}} \\

\rowcolor{open_models_large!60}
Gemma 4 31B it
& 38.29 & 23.13 & 25.26 & 48.21 & 48.09 & 29.19 & 27.92
& 34.49 & 34.30 \\

\rowcolor{open_models_large!60}
GLM-4.5V
& 34.01 & 20.47 & 21.31 & 44.70 & 45.04 & 27.25 & 27.99
& 31.17 & 31.54 \\

\rowcolor{open_models_large!60}
\textbf{Kimi K2.5}
& \textbf{69.47} & \textbf{63.77} & \textbf{66.33}
& \textbf{77.36} & \textbf{60.58} & \textbf{51.85} & \textbf{64.29}
& \textbf{66.67} & \textbf{64.81}\\

\rowcolor{open_models_large!60}
Qwen3.6 Plus
& 20.63 & 12.92 & 15.28 & 26.70 & 31.94 & 18.23 & 16.44
& 19.78 & 20.31 \\

\rowcolor{open_models_large!60}
Qwen3.7 Flash
& 14.81 & 11.40 & 13.10 & 22.25 & 25.00 & 13.30 & 11.66
& 15.50 & 15.93 \\

\midrule
\multicolumn{10}{l}{\textbf{\textit{Human Baselines}}} \\

\rowcolor{human_baseline!60}
High School
& 86.91 & 82.14 & 82.15 & 91.08 & 88.84 & 83.70 & 85.66
& 85.74 & 85.78 \\

\rowcolor{human_baseline!60}
Undergraduate
& 92.87 & 92.35 & 91.37 & 91.42 & 92.22 & 93.97 & 89.29
& 92.20 & 91.93 \\

\rowcolor{human_baseline!60}
Engineering Grad
& 99.39 & 98.62 & 98.49 & 99.33 & 98.76 & 98.48 & 98.09
& 98.92 & 98.74 \\

\rowcolor{human_baseline!60}
Mathematics Grad
& \textbf{99.77} & \textbf{99.33} & \textbf{99.47} & \textbf{99.71} & \textbf{99.72} & \textbf{99.51} & \textbf{99.55}
& \textbf{99.60} & \textbf{99.58} \\

\bottomrule
\end{tabular}%
}
\end{table*}

\subsection{Error Analysis Pipeline}
\label{sec:error_analysis_main}

Aggregate accuracy shows whether a model succeeds, but not why it fails. We
therefore add an automated error-analysis pipeline that converts incorrect
responses into fine-grained, reproducible diagnostics. The pipeline has three
components: \textbf{(1) Failure Signal Preparation}, \textbf{(2) Inductive Error
Pattern Discovery}, and \textbf{(3) Cross-Model Diagnostic Reporting}.

\textbf{Failure Signal Preparation.}
We normalize the scored responses and retain correctness, off-topic, refusal,
category, subcategory, and task metadata. This separates answer failures from
invalid or non-responsive outputs and creates a consistent failure record for
downstream analysis.

\textbf{Inductive Error Pattern Discovery.}
We embed each incorrect instance using its question, reference answer, and
model prediction. HDBSCAN then groups recurring failure patterns, while an LLM
labels representative examples. The resulting clusters are mapped to a
reference taxonomy covering perceptual, grounding, conceptual, computational,
multi-step, language--mathematical, and format/refusal errors.

\textbf{Cross-Model Diagnostic Reporting.}
We aggregate the error labels into per-model error profiles and task-level skill
vectors. Bootstrap confidence intervals, paired McNemar tests with
multiple-comparison correction, and Cohen's $d$ quantify uncertainty and
differences between models. These analyses reveal failure mechanisms that
aggregate accuracy can hide, including distinct error profiles among similarly
accurate models and persistent bottlenecks in visual grounding and
multi-step mathematical reasoning. Further details are provided in
\S\ref{app:error_analysis}, with code and reproduction instructions available
through the Code URL in the submission form.

\section{Experiments and Evaluation}

\textbf{Models.}
We evaluate ten contemporary multimodal language models, divided into five
proprietary and five open source systems. The proprietary group includes
Claude Sonnet 4.6~\cite{anthropic2026sonnet46}, Gemini 2.5 Flash,
Gemini 3.1 Flash Lite, Gemini 3.5 Flash~\cite{geminisystem}, and GPT 5.4
mini~\cite{gpt54sysytem}. The open source group includes Gemma 4 31B it
\cite{gemmasystem}, GLM 4.5V~\cite{glm45system}, Kimi K2.5
\cite{kimi25system}, Qwen3.6 Plus, and Qwen3.7 Flash
\cite{qwen3system}. These models span different training sources, model
families, and capability levels, allowing us to compare both overall
performance and category specific strengths under a common evaluation
protocol. All models receive the same images and questions, and their
responses are scored using the evaluation harness described in
$\S$\ref{sec:eval_harness}; no task specific fine tuning is applied.
We use Gemma 4 31B it as the evaluation judge, achieving Cohen's $\kappa=0.930$ against the human majority compared with $\kappa=0.983$ for human to human agreement (Table~\ref{tab:ai_judge_main_metrics}; Appendix~\ref{sec:ai_judge_validation}).

\textbf{Human Baselines.}
We also report human baselines across four levels of mathematical training
($\S$\ref{sec:human_eval}): high school students in Grades 11 and 12,
undergraduates in Years 2 and 3, recent engineering graduates, and mathematics
graduates. Three volunteers from each level independently answer the complete
benchmark, and we aggregate their responses by majority agreement to reduce
the effect of individual annotator bias. These baselines provide reference
points for interpreting both the overall model gap and differences across
mathematical categories.

\textbf{Benchmark Representation and Evaluation.}
Let
$\mathcal{B}
=
\left\{
(I_i,Q_i,A_i^{*},c_i,s_i,t_i)
\right\}_{i=1}^{N}$
denote the complete \benchmarkname{} benchmark, where $c_i$, $s_i$, and $t_i$
identify the category, subcategory, and task associated with instance $i$.
For a model $f_{\theta}$, the evaluation harness generates
$\widehat{A}_i=f_{\theta}(I_i,Q_i)$
and applies the task specific evaluator
$g_{t_i}(\widehat{A}_i,A_i^{*})\in\{0,1\}.$
The evaluator supports numeric, symbolic, categorical, structured, and free
form answers. Scores are computed at the task, subcategory, category, and
benchmark levels.

We report two aggregate measures. Macro accuracy gives equal weight to the
seven categories, while overall accuracy is the instance weighted micro
accuracy:
$$
\operatorname{Acc}_{\mathrm{macro}}
=
\frac{1}{7}
\sum_{c\in\mathcal{C}}
\operatorname{Acc}(c),
\qquad
\operatorname{Acc}_{\mathrm{overall}}
\equiv
\operatorname{Acc}_{\mathrm{micro}}
=
\frac{1}{N}
\sum_{i=1}^{N}
g_{t_i}(\widehat{A}_i,A_i^{*}).
$$
Reporting both measures shows whether performance is broad or dominated by larger categories. Our error analysis further links incorrect responses to visual, abstraction, relation extraction, derivation, arithmetic, symbolic, and formatting failures, revealing which reasoning component breaks. Together, the taxonomy, evaluation protocol, and fine grained diagnostics support the empirical analysis that follows.

\begin{table*}[t]
\centering
\caption{\textbf{Distribution of the number of models that answered each question.} Each cell reports the raw number of questions followed by the percentage within the row; ranging from 0 models answered correctly to all 10 models answered correctly.}
\label{tab:model-coverage-distribution}
\resizebox{\textwidth}{!}{%
\begin{tabular}{c|c|ccccccccccc}
\toprule
\rowcolor{spatial_specific_models!80}
\textbf{Category} & \textbf{\#N}
& \textbf{0} & \textbf{1} & \textbf{2} & \textbf{3} & \textbf{4} & \textbf{5}
& \textbf{6} & \textbf{7} & \textbf{8} & \textbf{9} & \textbf{10} \\
\midrule
\shortstack{Cross Dimensional and\\Relational Geometry} & 3322 & \shortstack{322\\9.69\%} & \shortstack{485\\14.60\%} & \shortstack{493\\14.84\%} & \shortstack{434\\13.06\%} & \shortstack{288\\8.67\%} & \shortstack{255\\7.68\%} & \shortstack{250\\7.53\%} & \shortstack{290\\8.73\%} & \shortstack{258\\7.77\%} & \shortstack{207\\6.23\%} & \shortstack{40\\1.20\%} \\
\midrule
\shortstack{Discrete Mathematics \\and Formal Logic} & 1842 & \shortstack{499\\27.09\%} & \shortstack{412\\22.37\%} & \shortstack{261\\14.17\%} & \shortstack{134\\7.27\%} & \shortstack{138\\7.49\%} & \shortstack{88\\4.78\%} & \shortstack{72\\3.91\%} & \shortstack{84\\4.56\%} & \shortstack{78\\4.23\%} & \shortstack{67\\3.64\%} & \shortstack{9\\0.49\%} \\
\midrule
\shortstack{Solid and Three\\Dimensional Geometry} & 1565 & \shortstack{431\\27.54\%} & \shortstack{343\\21.92\%} & \shortstack{208\\13.29\%} & \shortstack{132\\8.43\%} & \shortstack{107\\6.84\%} & \shortstack{72\\4.60\%} & \shortstack{59\\3.77\%} & \shortstack{35\\2.24\%} & \shortstack{31\\1.98\%} & \shortstack{45\\2.88\%} & \shortstack{102\\6.52\%} \\
\midrule
\shortstack{Continuous Mathematics\\and Analysis} & 1398 & \shortstack{184\\13.16\%} & \shortstack{131\\9.37\%} & \shortstack{108\\7.73\%} & \shortstack{97\\6.94\%} & \shortstack{124\\8.87\%} & \shortstack{135\\9.66\%} & \shortstack{164\\11.73\%} & \shortstack{172\\12.30\%} & \shortstack{161\\11.52\%} & \shortstack{118\\8.44\%} & \shortstack{4\\0.29\%} \\
\midrule
\shortstack{Applied Sciences and\\Grounded Reasoning} & 836 & \shortstack{242\\28.95\%} & \shortstack{63\\7.54\%} & \shortstack{44\\5.26\%} & \shortstack{34\\4.07\%} & \shortstack{45\\5.38\%} & \shortstack{47\\5.62\%} & \shortstack{37\\4.43\%} & \shortstack{50\\5.98\%} & \shortstack{91\\10.89\%} & \shortstack{136\\16.27\%} & \shortstack{47\\5.62\%} \\
\midrule
\shortstack{Plane\\Geometry} & 812 & \shortstack{209\\25.74\%} & \shortstack{150\\18.47\%} & \shortstack{92\\11.33\%} & \shortstack{59\\7.27\%} & \shortstack{60\\7.39\%} & \shortstack{41\\5.05\%} & \shortstack{49\\6.03\%} & \shortstack{42\\5.17\%} & \shortstack{54\\6.65\%} & \shortstack{55\\6.77\%} & \shortstack{1\\0.12\%} \\
\midrule
\shortstack{Socio-Economic and\\Contextual Mathematics.} & 523 & \shortstack{151\\28.87\%} & \shortstack{73\\13.96\%} & \shortstack{46\\8.80\%} & \shortstack{42\\8.03\%} & \shortstack{34\\6.50\%} & \shortstack{43\\8.22\%} & \shortstack{36\\6.88\%} & \shortstack{40\\7.65\%} & \shortstack{26\\4.97\%} & \shortstack{31\\5.93\%} & \shortstack{1\\0.19\%} \\
\midrule
\rowcolor{spatial_specific_models!50}
\textbf{Overall} & 10298 & \shortstack{2038\\19.79\%} & \shortstack{1657\\16.09\%} & \shortstack{1252\\12.16\%} & \shortstack{932\\9.05\%} & \shortstack{796\\7.73\%} & \shortstack{681\\6.61\%} & \shortstack{667\\6.48\%} & \shortstack{713\\6.92\%} & \shortstack{699\\6.79\%} & \shortstack{659\\6.40\%} & \shortstack{204\\1.98\%} \\
\bottomrule
\end{tabular}%
}
\end{table*}

\textbf{Agent Based Evaluation Setup.}
We create a balanced hard case set from instances missed by all evaluated VLMs, sampling 50 questions from each of the seven categories for a total of 350 cases. This adversarial subset measures progress on problems that current models cannot solve reliably. We evaluate three agentic systems under identical
inputs and constraints: \textbf{MathSolver} (Appendix~\ref{sec:MathSolver}), a
multi agent framework with specialized reasoning roles; a
\textbf{Claude Code agent}~ \citep{anthropic2026claudecode}; and a
\textbf{Codex agent}~ \citep{openai_codex}, which performs sequential,
program assisted reasoning. MathSolver emphasizes parallel decomposition,
whereas the Claude Code and Codex agents rely on iterative tool assisted
execution.

\section{Experimental Findings}
\subsection{Overall Findings}

Across the evaluated MLLMs in Table \ref{tab:category-breakdown}, overall accuracy ranges from \textbf{15.50\%} to
\textbf{66.67\%}, revealing a wide capability gap. \textbf{Kimi K2.5} achieves
the strongest result among both open and proprietary models, outperforming the
best proprietary model, Gemini 3.5 Flash, by \textbf{15.31} points and leading
in all seven categories. Its performance is strongest on Continuous Mathematics
and Analysis (\textbf{77.36\%}), Cross Dimensional and Relational Geometry
(\textbf{69.47\%}), and Solid Geometry (\textbf{66.33\%}), but drops to
\textbf{51.85\%} on Plane Geometry. The remaining open models perform much
worse, with accuracy ranging from 15.50\% to 34.49\%, showing that model
availability alone does not predict mathematical reasoning ability.
\\
The human baselines expose a substantial remaining gap. High school students
reach \textbf{85.74\%}, undergraduates reach \textbf{92.20\%}, engineering
graduates reach \textbf{98.92\%}, and mathematics graduates reach
\textbf{99.60\%}; even Kimi K2.5 remains 19.07 points below the high school
baseline and 32.93 points below the mathematics graduate baseline. The
difference between overall and macro accuracy also confirms that category
imbalance affects aggregate results: Kimi scores 66.67\% overall versus
64.81\% macro, while Gemini 3.5 Flash scores 51.36\% versus 50.60\%.
Reporting both measures therefore distinguishes broad competence from gains
driven by larger categories, supporting the need for fine grained evaluation.

\begin{figure}
    \centering
    \includegraphics[width=\linewidth]{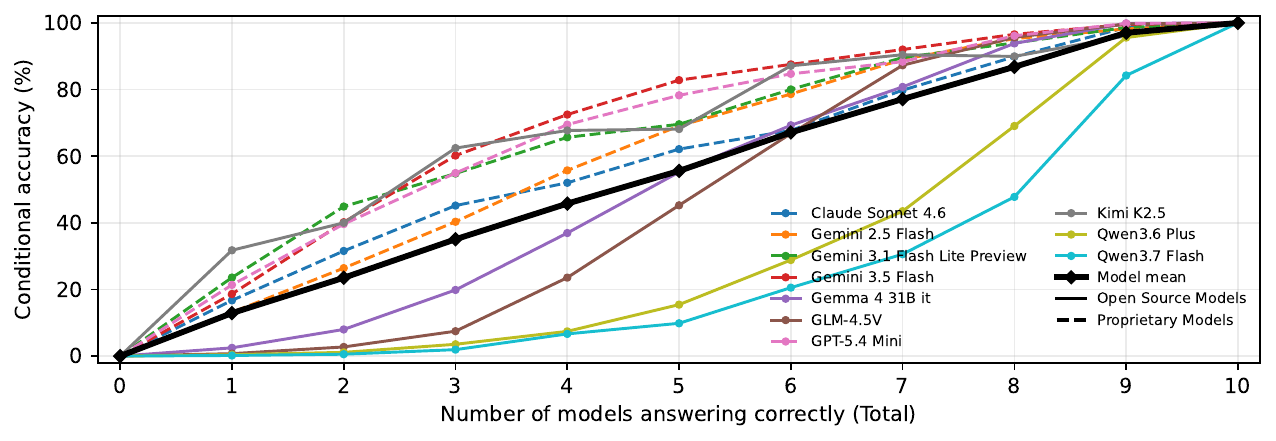}
    \caption{\textbf{Conditional accuracy by model agreement.} Open source models
trail proprietary models at low and moderate agreement, while Kimi K2.5 largely
closes the gap and all models converge at high agreement.}
    \label{fig:accuracy_vs_disagreement}
\end{figure}

\subsection{Difficulty and Model Capacity}

\textbf{$\checkmark$ Question-Level Coverage Reveals Uneven Difficulty.}
Distribution in Table \ref{tab:model-coverage-distribution} shows that \textbf{19.79\%} of all questions were answered
correctly by no model, while only \textbf{1.98\%} were solved by all ten,
confirming that many benchmark items remain difficult for current MLLMs. The
largest concentration occurs at the lower end, with a further \textbf{16.09\%}
of questions solved by only one model, indicating limited shared competence.
Difficulty varies strongly by category: Discrete Mathematics, Applied
Sciences, Solid Geometry, Plane Geometry, and Socio Economic Mathematics each
have roughly one quarter of their questions unanswered by every model. In
contrast, Continuous Mathematics has the smallest zero answer rate
(\textbf{13.16\%}) and the largest concentration of questions solved by six
to nine models, suggesting stronger but still incomplete model competence.
Applied Sciences and Solid Geometry show a polarized pattern, combining high
zero answer rates with relatively large fractions solved by all ten models,
which points to a mixture of easy and highly resistant tasks. Overall, the
broad spread across coverage levels supports reporting question level
difficulty and agreement in addition to aggregate accuracy.

\textbf{$\checkmark$ Agreement Analysis and the Open Model Gap.}
Figure \ref{fig:accuracy_vs_disagreement} shows each model’s accuracy conditioned on the number of models that
answer a question correctly, with higher agreement generally corresponding to
higher accuracy. Proprietary models consistently outperform the open source
average across the low and moderate agreement range, with the largest gap when
only two to six models are correct. The gap is especially clear for Qwen3.7
Flash and Qwen3.6 Plus, which remain below 50\% even when eight models answer
correctly, whereas most proprietary models exceed 80\% in this region. Kimi
K2.5 is a notable exception, closely matching or exceeding proprietary models
across much of the curve and approaching near perfect accuracy at high
agreement. The convergence of all models near nine or ten correct answers
suggests that open source weaknesses are concentrated in ambiguous and
moderately difficult questions rather than universally difficult items.

\subsection{Agent-Based Evaluation}
Across the 350 questions missed by all VLMs, the Multi Agent System leads overall ({31.71\%}), outperforming Codex ({17.71\%}) and Claude Code ({15.43\%}); it performs best on Socio Economic Mathematics ({38.00\%}), Cross Dimensional Geometry, and Solid Geometry ({34.00\%} each). Claude Code leads on Continuous Mathematics ({32.00\%}), while Codex reaches {28.00\%}; however, both show substantial weaknesses on specific geometry and contextual categories. These results indicate that agentic reasoning can recover VLM failures, but its effectiveness depends on task structure, supporting hybrid systems that combine decomposition, visual verification, and deep reasoning.

\begin{table}[t]
\centering
\caption{Agent-based performance on hard-question evaluation (50 hard tasks per category).}
\label{tab:agent_hardcase}
\resizebox{\linewidth}{!}{
\begin{tabular}{lcccc}
\toprule
\rowcolor{spatial_specific_models!90}
\textbf{Category} & \textbf{\# Questions} & \textbf{Multi-Agent System} & \textbf{Claude Code Agent} & \textbf{Codex Agent} \\
\midrule
\cellcolor{spatial_specific_models!25}
Applied Sciences \& Grounded Reasoning       & 50  & 32.00\% & 12.00\% & 16.00\% \\
\cellcolor{spatial_specific_models!25}
Continuous Mathematics \& Analysis       & 50  & 30.00\% & 32.00\% & 28.00\% \\
\cellcolor{spatial_specific_models!25}
Cross-Dimensional \& Relational Geometry & 50  & 34.00\% & 14.00\% & 24.00\% \\
\cellcolor{spatial_specific_models!25}
Discrete Mathematics \& Formal Logic       & 50  & 26.00\% & 24.00\% & 24.00\% \\
\cellcolor{spatial_specific_models!25}
Plane (2D) Geometry                          & 50  & 28.00\% & 8.00\%  & 12.00\% \\
\cellcolor{spatial_specific_models!25}
Socio-Economic \& Contextual Mathematics  & 50  & 38.00\% & 4.00\%  & 14.00\% \\
\cellcolor{spatial_specific_models!25}
Solid (3D) Geometry                           & 50  & 34.00\% & 14.00\% & 6.00\% \\
\midrule
\rowcolor{spatial_specific_models!50}
\textbf{Overall}                                       & \textbf{350} & \textbf{31.71\%} & \textbf{15.43\%} & \textbf{17.71\%} \\
\bottomrule
\end{tabular}}
\end{table}

\subsection{Error Analysis}
\label{sec:error_analysis_main}

To move beyond aggregate accuracy, we conduct an item level analysis of model
outputs and judge rationales. We assign each incorrect response to the earliest
point at which its solution loses grounding in the image or question, following
a first break principle. The resulting taxonomy contains seven categories:
perceptual failure (E1), representation grounding failure (E2), conceptual or
procedural failure (E3), quantitative computation failure (E4), multi step
reasoning failure (E5), language to mathematics mapping failure (E6), and
format or refusal failure (E7). This organization separates visual mistakes
from mathematical selection, execution, reasoning chain, language
interpretation, and answer delivery. It also connects failures to targeted
interventions, such as visual verification for E1 and E2, constraint checking
for E3 and E5, computational verification for E4, and constrained decoding for
E7. Because the stored error tags are incomplete and occasionally noisy, we
use correctness scores for quantitative comparisons and judge rationales for
qualitative diagnosis; full audit details are provided in
Appendix~\ref{sec:error_analysis}.

The dominant failure is loss of visual or task grounding before the final
calculation: many incorrect responses contain fluent algebra but operate on an
incorrect chart value, geometric relation, answer option, or question
polarity. Stronger models reduce gross perceptual and output failures, yet
remain vulnerable to ambiguous visual configurations and long chains of
dependent operations. Weaker models additionally show truncation, refusal,
malformed responses, and failure to follow the requested answer format. Across
models, discrete and solid geometry remain persistent stress points, whereas
continuous and cross dimensional tasks are relatively stronger for the best
systems. The response matrix also reveals complementary capabilities, so models
with similar aggregate accuracy can fail on different questions and for
different reasons. These findings motivate capability specific evaluation and
targeted improvements, while future releases should assign complete first break
labels to every incorrect item and validate them against human annotations.

\section{Discussion}
\label{sec:discussion}
The evaluation shows that visual mathematical reasoning is not a single capability, but an interaction among visual grounding, mathematical interpretation, symbolic manipulation, and computation. The variation across categories indicates that models can possess strong mathematical competence while remaining unreliable when success depends on extracting and relating information from visual representations. This suggests that aggregate performance can obscure qualitatively different reasoning profiles, where similar overall scores may arise from very different combinations of strengths and failure modes. The fine-grained evaluation therefore provides a more informative view of model behavior by locating failures at the level of specific reasoning components rather than treating every incorrect answer as the same type of error. The hard-case evaluation further suggests that some failures are not necessarily due to missing mathematical knowledge, but may arise from how models decompose a problem, maintain intermediate structure, or connect visual evidence to executable reasoning. The gains from tool-assisted and multi-step agents consequently point to a distinction between the capabilities available to a model and the capabilities it can reliably realize through a single-pass response. More broadly, these findings motivate evaluation settings that test not only whether a model reaches the correct answer, but whether it can consistently transform visual evidence into the structured reasoning required to obtain that answer.

\section{Conclusion}
\label{sec:conclusion}
We introduced \benchmarkname{}, a unified taxonomy and evaluation suite
for holistic visual mathematical reasoning in multimodal language models. Its
hierarchical taxonomy, automated curation pipeline, reproducible evaluation
harness, and structured error analysis expose capability differences that
narrow benchmarks and aggregate scores can conceal. Our experiments show that
current MLLMs remain substantially below human performance and are highly
uneven across mathematical domains, while agentic decomposition can recover
some otherwise unsolved cases. We hope \benchmarkname{} supports more precise
measurement, diagnosis, and development of multimodal systems that reason
reliably across diverse mathematical representations.

\subsection*{AI Use Statement}
The authors used AI tools for writing assistance, grammar checking, sentence editing, and
polishing. LLMs were also used in the data curation pipeline to assist with
filtering and quality assessment of existing instances; no synthetic benchmark
instances were generated. An LLM judge was used to evaluate model responses
under the protocol described in \S\ref{sec:eval_harness}. AI tools also
supported code debugging, finding relevant literature, and figure ideation. The authors reviewed all
AI outputs, verified the resulting analyses, and take full
responsibility for the content and claims of this paper.

\subsection*{Reproducibility Statement}
We provide the taxonomy, benchmark construction procedure, evaluation protocol,
and implementation details needed to reproduce our results. The complete data
curation process, including source aggregation, filtering, deduplication,
balancing, and quality checks, is described in
Appendix~\ref{app:curation_pipeline}, while the task hierarchy and category
definitions are given in \S\ref{sec:task-design-desc}. The evaluation harness,
answer judging procedure, aggregation rules, statistical comparisons, and
error analysis protocol are documented in
\S\ref{sec:eval_harness} and Appendix~\ref{sec:error_analysis}. We also
describe the human evaluation protocol in \S\ref{sec:human_eval} and the
agent configurations in \S\ref{sec:agents}, including the hard case
construction and model settings.

\bibliography{work}
\bibliographystyle{iclr2027_conference}

\appendix

\clearpage

\begin{center}
{\Large\bf Appendix}\\[3mm]
{\large\bf Table of Content}
\end{center}
\vspace{1em}
\startcontents[sections]
\printcontents[sections]{l}{1}{\setcounter{tocdepth}{3}}

\clearpage
\newpage

\section{Related Work}
\label{sec:RW}

\subsection{Text Based and Formal Mathematical Reasoning}
Research on mathematical reasoning initially focused on text only problems that isolate arithmetic, algebraic manipulation, symbolic derivation, and multi step deduction. The MATH benchmark evaluates competition level problems across several mathematical subjects and remains an important reference for measuring formal problem solving in language models~\citep{hendrycks2021math}. GSM8K instead emphasizes grade school word problems, requiring models to translate natural language descriptions into arithmetic operations and intermediate calculations~\citep{cobbe2021gsm8k}. U-MATH extends this direction to university level mathematics and includes problems drawn from real academic curricula~\citep{chernyshev2024umath}. OlympiadBench targets substantially more difficult bilingual scientific and mathematical problems, including multimodal questions and olympiad level reasoning~\citep{he2024olympiadbench}. These datasets provide useful measures of mathematical knowledge and symbolic reasoning, but their inputs generally do not require a model to recover mathematical structure from diagrams, plots, tables, or physical scenes. Their evaluation also tends to emphasize final answer correctness, which makes it difficult to distinguish failures in mathematical knowledge from failures in visual grounding or representation. Multimodal tutoring benchmarks such as MMTutorBench broaden the problem toward explanation, feedback, and educational interaction, but remain centered on tutoring scenarios rather than a comprehensive taxonomy of mathematical capabilities~\citep{yang2025mmtutorbench}. \benchmarkname{} builds on this foundation by retaining the need for formal mathematical reasoning while introducing broad visual coverage across continuous, discrete, geometric, applied, contextual, and quantitative problem settings.

\subsection{Geometry and Diagrammatic Mathematical Reasoning}

Geometry has been one of the most extensively studied areas of visual mathematical reasoning. Geometry3K introduced a large collection of diagram based geometry problems and established a standard setting for jointly interpreting natural language, geometric figures, and mathematical relations~\citep{lu2021geometry3k}. InterGPS further connected geometric perception with formal language generation and symbolic reasoning, demonstrating the value of structured intermediate representations for solving diagrammatic problems~\citep{lu2021intergps}. GeoQA and UniGeo expanded the problem by linking diagram understanding to numerical calculation, geometric recognition, and unified solution generation~\citep{chen2021geoqa,chen2022unigeo}. GeomVerse provided a systematic evaluation of geometric reasoning in large models, with emphasis on the diversity of geometric configurations and reasoning patterns~\citep{kazemi2023geomverse}. MathVerse examined whether multimodal models genuinely use diagrams by constructing multiple versions of the same problem with different proportions of textual and visual information~\citep{zhang2024mathverse}. More recent work studies specialized settings such as solid geometry, spatial visualization, and dynamic geometric reasoning~\citep{wu2025dynasolidgeo,wang2025spatialvizbench,qiao2025wemath2}. These benchmarks are valuable because they expose failures in diagram parsing, coordinate reasoning, projection, and theorem application, but they remain concentrated on geometric subsets of mathematical intelligence. As shown in Table~\ref{tab:math_benchmark_comparison_subcat}, most geometry benchmarks cover only a small number of the foundational, metric, plane, or solid geometry dimensions and provide limited coverage of calculus, probability, applied science, or socio economic mathematics. \benchmarkname{} incorporates geometric reasoning as a central component while explicitly separating plane measurement, solid measurement, solid visualization and projection, and cross dimensional relational reasoning within a broader mathematical hierarchy.

\subsection{Charts, Tables, Scientific Figures, and Grounded Quantitative Reasoning}

A separate line of work evaluates mathematical reasoning over charts, tables, plots, and scientific figures. DVQA introduced visual question answering over synthetic data visualizations, focusing on retrieving values and answering questions about chart structure~\citep{kafle2018dvqa}. PlotQA extended this setting to scientific plots and required models to perform numerical and relational reasoning over plotted data~\citep{methani2020plotqa}. ChartQA added natural and synthetic charts with questions requiring visual and logical reasoning, including comparisons, trends, and numerical operations~\citep{masry2022chartqa}. SciFIBench moved toward scientific figure interpretation and evaluated whether multimodal models can recover information from figures used in scientific communication~\citep{roberts2024scifibench}. ScienceQA and MMMU further incorporate scientific diagrams, tables, and discipline specific visual materials into broader multimodal question answering~\citep{lu2022scienceqa,yue2023mmmu}. Recent benchmarks such as CompareBench and CogAlign examine visual comparison, chart interpretation, and the reasoning failures that arise when models must align visual relations with numerical operations~\citep{cai2025comparebench,huang2025cogalign}. These datasets make visual quantitative reasoning measurable, but many of them are organized around a particular representation type rather than around the mathematical capability required to interpret it. A single chart may test arithmetic, probability, statistical comparison, semantic grounding, or operational reasoning, yet representation based taxonomies often place all such problems under one broad chart category. \benchmarkname{} instead categorizes instances according to their underlying mathematical demands and includes dedicated coverage for metric measurement, probability and statistics, operational and financial analytics, semantic and grounded representation, and physical systems reasoning.

\subsection{General Multimodal Mathematical Benchmarks}

Recent multimodal mathematics benchmarks attempt to combine multiple visual formats and mathematical subjects in a single evaluation. MathVista aggregates diverse visual mathematics problems and evaluates arithmetic, algebraic, geometric, logical, scientific, and statistical reasoning in visual contexts~\citep{lu2023mathvista}. MathVerse emphasizes diagram dependence and constructs multiple information conditions to test whether models actually use the image rather than relying on textual shortcuts~\citep{zhang2024mathverse}. MATH-Vision collects competition problems with visual contexts across a broad range of mathematical disciplines and introduces difficulty based analysis of multimodal mathematical reasoning~\citep{wang2024mathvision}. WE-MATH focuses on hierarchical mathematical concepts and distinguishes insufficient knowledge, inadequate generalization, complete mastery, and rote memorization~\citep{qiao2025wemath}. WE-MATH 2.0 further develops a large math book style evaluation setting intended to support knowledge organized visual reasoning~\citep{qiao2025wemath2}. Broad multimodal evaluations such as MMMU, MEGA-Bench, EMMA, MDK12-Bench, and MathNet place mathematical questions alongside problems from science, education, and other disciplines~\citep{yue2023mmmu,chen2024megabench,hao2025emma,zhou2025mdk12bench,alshammari2026mathnet}. These works substantially improve on isolated geometry or chart benchmarks, but their taxonomies remain heterogeneous and their coverage is uneven across mathematical subfields. In particular, calculus and advanced analysis, combinatorics and graph structures, operational mathematics, physical systems, socio economic contexts, and solid visualization are rarely evaluated together under a shared framework. Their aggregate scores therefore support broad model comparison but provide limited evidence about which mathematical capabilities are responsible for success or failure. \benchmarkname{} complements these efforts with a fixed four level hierarchy of 7 categories, 18 subcategories, and 80 tasks, allowing results from heterogeneous visual problems to be compared on a common mathematical axis.

\subsection{Robustness, Compositionality, and Genuine Visual Use}

Several recent studies move beyond static accuracy and investigate whether multimodal models are robust, compositional, and genuinely dependent on visual evidence. DynaMath introduces dynamic visual variants to test the stability of mathematical reasoning under controlled changes to visual inputs~\citep{zou2024dynamath}. IsoBench studies isomorphic representations and asks whether models preserve their answers when the same underlying structure is expressed through different visual forms~\citep{fu2024isobench}. Math Blind shows that failures in diagram understanding can undermine apparently successful mathematical reasoning, highlighting the importance of separating perception from downstream derivation~\citep{sun2025mathblind}. ZeroBench and RBench deliberately construct difficult visual reasoning settings to expose weaknesses that are hidden by conventional benchmark distributions~\citep{roberts2025zerobench,guo2025rbenchv}. MM-IQ studies abstraction and reasoning beyond direct visual recognition, while MV-MATH evaluates problems requiring multiple visual inputs rather than a single image~\citep{cai2025mmiq,wang2025mvmath}. Other work investigates perception time scaling, topology aware visual reasoning, and adaptive selection of reasoning modes~\citep{li2025perceptiontimescaling,li2025stelarvision,zhang2026adaptmmbench}. These benchmarks provide important stress tests, but they are usually designed around one failure mechanism, such as visual dependence, invariance, multi image integration, or adaptive inference. Consequently, they do not by themselves provide broad estimates of mathematical capability across all major domains. \benchmarkname{} is complementary to these robustness studies: it supplies the large capability taxonomy needed to localize failures, while the robustness protocols developed by prior work motivate future perturbation, counterfactual, and representation invariance extensions of our benchmark.

\subsection{Applied, Educational, Real World, and Multilingual Mathematical Reasoning}

Another group of benchmarks evaluates mathematical reasoning in settings that are closer to education, scientific practice, or everyday visual experience. ScienceQA combines questions, explanatory text, diagrams, and scientific knowledge, making it a useful reference for grounded scientific reasoning~\citep{lu2022scienceqa}. OlympiadBench evaluates difficult bilingual scientific problems, while EXAMS-V studies multilingual multimodal examination questions across academic disciplines~\citep{he2024olympiadbench,das2024examsv}. MathScape and MathReal move toward real world mathematical contexts, including visual scenes and practical quantitative reasoning~\citep{liang2024mathscape,feng2025mathreal}. MaRVL-QA investigates mathematical reasoning over visual landscapes, where spatial and contextual interpretation is intertwined with quantitative questions~\citep{pande2025marvlqa}. MMTutorBench frames mathematical reasoning as an educational interaction involving explanation and feedback, and PISA-Bench uses multilingual assessment material to evaluate vision language models in an education oriented setting~\citep{yang2025mmtutorbench,haller2025pisabench}. M3Kang extends the evaluation of multimodal mathematics to multilingual settings, while Math2Visual studies the generation of meaningful visual representations for mathematical word problems~\citep{torrescamps2026m3kang,wang2025math2visual}. These works broaden the ecological validity of evaluation, but each is tied to a particular application, language setting, educational level, or visual scenario. Such specialization is valuable for deployment specific analysis, yet it makes it difficult to compare capabilities across unrelated mathematical domains. \benchmarkname{} retains applied, contextual, and grounded reasoning as explicit categories while placing them alongside formal analysis, geometry, logic, and quantitative mathematics. This design supports both broad capability measurement and future domain specific subsets for educational, scientific, and practical applications.

\subsection{Positioning \benchmarkname{}}

The comparison in Table~\ref{tab:math_benchmark_comparison_subcat} makes the central distinction between \benchmarkname{} and prior benchmarks explicit. Existing resources often provide deep coverage of one representation or reasoning family, but their coverage is concentrated in a small subset of the 18 subcategories used in our taxonomy. Geometry3K, for example, is highly valuable for foundational geometric reasoning but does not evaluate calculus, probability, financial analytics, or physical systems. MathVerse and MathVista provide broader visual mathematics coverage, yet their category distributions remain different from a unified taxonomy of mathematical capabilities~\citep{lu2023mathvista,zhang2024mathverse}. MathVision, WE-MATH, and STELAR-VISION increase subject or representation diversity, but still leave substantial portions of the subcategory space untested~\citep{wang2024mathvision,qiao2025wemath,li2025stelarvision}. Specialized robustness benchmarks such as DynaMath, Math Blind, ZeroBench, and MV-MATH diagnose important failure modes, but they are not intended to serve as a complete map of mathematical competence~\citep{zou2024dynamath,sun2025mathblind,roberts2025zerobench,wang2025mvmath}. \benchmarkname{} addresses this fragmentation by organizing 10,298 questions into 7 categories, 18 subcategories, and 80 fine grained tasks, with coverage across every subcategory shown in the comparison table. Its contribution is therefore not simply a larger collection of visual questions, but a common evaluation coordinate system that connects heterogeneous mathematical tasks. The automated curation pipeline preserves source diversity while normalizing task definitions, answer formats, and category assignments. The evaluation harness supports reproducible comparison across models, and the error analysis framework enables failures to be traced from aggregate categories to individual task types. This structure allows researchers to use \benchmarkname{} as a broad diagnostic benchmark while continuing to use specialized datasets for controlled studies of geometry, visual invariance, tutoring, multilingual reasoning, or robustness. In this sense, \benchmarkname{} complements rather than replaces prior benchmarks by providing the missing holistic layer required to understand how multimodal models distribute their mathematical abilities across visual reasoning domains.

\newcommand{\cmark}{\checkmark}
\definecolor{rowgray}{RGB}{245, 245, 245}

\begin{table}[htbp]
\centering
\scriptsize
\setlength{\tabcolsep}{2.5pt}
\caption{Comparison of Benchmarks Across Mathematical Reasoning Subcategories}
\label{tab:math_benchmark_comparison_subcat}
\resizebox{\linewidth}{!}{%
\begin{tabular}{p{3.6cm} c c c c c c c c c c c c c c c c c c}
\toprule
\textbf{Benchmark} &
\rotatebox{90}{\textbf{Abstract Logic \& Procedural Puzzles}} &
\rotatebox{90}{\textbf{Analytic \& Transformation}} &
\rotatebox{90}{\textbf{Arithmetic \& Concrete Number Theory}} &
\rotatebox{90}{\textbf{Calculus \& Advanced Analysis}} &
\rotatebox{90}{\textbf{Combinatorics \& Graph Structures}} &
\rotatebox{90}{\textbf{Comparative Relations}} &
\rotatebox{90}{\textbf{Foundational \& Topological Geometry}} &
\rotatebox{90}{\textbf{Foundations of Algebra}} &
\rotatebox{90}{\textbf{Functional Analysis \& Precalculus}} &
\rotatebox{90}{\textbf{Metric Measurement}} &
\rotatebox{90}{\textbf{Operational \& Financial Analytics}} &
\rotatebox{90}{\textbf{Physical Systems Reasoning}} &
\rotatebox{90}{\textbf{Plane Coordinate \& Transformation}} &
\rotatebox{90}{\textbf{Plane Measurement}} &
\rotatebox{90}{\textbf{Probability, Statistics \& Analytics}} &
\rotatebox{90}{\textbf{Semantic \& Grounded Representation}} &
\rotatebox{90}{\textbf{Solid Measurement}} &
\rotatebox{90}{\textbf{Solid Visualization \& Projection}} \\
\midrule
AdaptMMBench~\cite{zhang2026adaptmmbench} & & & & & & & \cmark & \cmark & & & & & & & \cmark & & & \\
\rowcolor{rowgray}
CogAlign~\cite{huang2025cogalign} & & & & & & \cmark & & & & & & & & & & & & \cmark \\
DynaMath\_Sample~\cite{zou2024dynamath} & \cmark & \cmark & \cmark & & \cmark & & & \cmark & & & & & & \cmark & \cmark & & \cmark & \\
\rowcolor{rowgray}
MATHEMETRIC\_Benchmark~\cite{sun2025mathblind}
 & & & & & \cmark & & & & & & & & & \cmark & & & \cmark & \\
MM-IQ~\cite{cai2025mmiq} & & & & & & & & & & & & & \cmark & & & \cmark & & \cmark \\
\rowcolor{rowgray}
MMMU~\cite{yue2023mmmu} & & & & \cmark & \cmark & & \cmark & & & & \cmark & & & & \cmark & & & \\
MathNet~\cite{alshammari2026mathnet} & & & \cmark & \cmark & \cmark & & & \cmark & & & & & & \cmark & & & \cmark & \\
\rowcolor{rowgray}
MathReal~\cite{feng2025mathreal} & \cmark & & & & & & & & & & & & & \cmark & & & \cmark & \\
MathVerse~\cite{zhang2024mathverse} & & \cmark & & & & & & & \cmark & & & & \cmark & \cmark & & & \cmark & \\
\rowcolor{rowgray}
MathVision~\cite{wang2024mathvision} & \cmark & \cmark & \cmark & & \cmark & & \cmark & \cmark & & \cmark & & & & & \cmark & & \cmark & \cmark \\
MathVista~\cite{lu2023mathvista} & \cmark & & \cmark & & & & & \cmark & & & & & & & \cmark & & & \\
\rowcolor{rowgray}
OlympiadBench~\cite{he2024olympiadbench} & & & \cmark & & \cmark & & \cmark & \cmark & & & & \cmark & & & & & & \\
R-Bench~\cite{guo2025rbenchv} & \cmark & & & & \cmark & & & & & & & \cmark & & & & \cmark & & \\
\rowcolor{rowgray}
STELAR-topo\_vision\_reasoning\_preference\_50k~\cite{li2025stelarvision} & & \cmark & \cmark & & \cmark & & \cmark & \cmark & & \cmark & & & & & \cmark & & \cmark & \cmark \\
ScienceQA~\cite{lu2022scienceqa} & & & & & & & & & & & \cmark & \cmark & & & & & & \\
\rowcolor{rowgray}
Spatial-Visualization-Benchmark~\cite{wang2025spatialvizbench} & \cmark & & & & & & & & & & & & \cmark & & & & & \cmark \\
We-Math2.0-Pro~\cite{qiao2025wemath2} & & & & & & & & & & & & & & & & & \cmark & \\
\rowcolor{rowgray}
geometry3k~\cite{lu2021geometry3k} & & & & & & & \cmark & & & & & & & & & & & \\
mmtutorbench~\cite{yang2025mmtutorbench} & & & & \cmark & & & \cmark & \cmark & & & & & & & \cmark & & & \\
\rowcolor{rowgray}
u-math~\cite{chernyshev2024umath} & & & & \cmark & & & & \cmark & & & & & & & & & & \\
zerobench~\cite{roberts2025zerobench} & \cmark & & & & & & & & & & & & & & & & & \\
\rowcolor{rowgray}
\textbf{\benchmarkname (Ours)} & \cmark & \cmark & \cmark & \cmark & \cmark & \cmark & \cmark & \cmark & \cmark & \cmark & \cmark & \cmark & \cmark & \cmark & \cmark & \cmark & \cmark & \cmark \\

\bottomrule
\end{tabular}%
}
\end{table}

\begin{table}[!htbp]
    \centering
    \caption{Hierarchical category breakdown (Part 1). Tasks are organised into three levels: (L1) domain categories, (L2) sub-categories, and (L3) fine-grained task types. Counts indicate the number of samples per task.}
    \label{tab:category_breakdown_1}
    \resizebox{\linewidth}{!}{
\begin{tabular}{|l|p{5cm}|p{5.5cm}|p{2cm}|}
\toprule
\textbf{Category} & \textbf{Sub-Category} & \textbf{Task} & \textbf{Count} \\
\midrule
\multirow{18}{*}{Discrete Mathematics \& Formal Logic}
& \multirow{7}{*}{Abstract Logic \& Procedural Puzzles} & Arrow Moving & 50 \\
&  & Block Moving & 50 \\
&  & Game & 77 \\
&  & Logic & 78 \\
&  & Logical Reasoning & 50 \\
&  & Puzzle & 56 \\
&  & Puzzle Test & 50 \\
\cmidrule(lr){2-4}
& \multirow{5}{*}{Arithmetic \& Concrete Number Theory} & Arithmetic & 240 \\
&  & Arithmetic Reasoning & 50 \\
&  & Divisibility / Factorization & 47 \\
&  & Math - Number Theory & 50 \\
&  & Numeric Commonsense and Arithmetic Reasoning & 50 \\
\cmidrule(lr){2-4}
& \multirow{6}{*}{Combinatorics \& Graph Structures} & Combinatorial Geometry & 386 \\
&  & Combinatorics & 250 \\
&  & Counting & 120 \\
&  & Graph Theory & 188 \\
&  & Graphs & 50 \\
&  & Math - Combinatorics & 50 \\
\midrule
\multirow{10}{*}{Solid (3D) Geometry}
& \multirow{4}{*}{Solid Measurement} & Solid Geometry & 760 \\
&  & Solid Geometry - Area & 50 \\
&  & Solid Geometry - Length & 50 \\
&  & Solid Geometry - Volume & 50 \\
\cmidrule(lr){2-4}
& \multirow{6}{*}{Solid Visualization \& Projection} & 3D Rotation & 48 \\
&  & 3D-Geometry & 186 \\
&  & Chart Projection & 166 \\
&  & CrossSection & 73 \\
&  & CubeCounting & 50 \\
&  & Descriptive Geometry & 132 \\
\midrule
\multirow{20}{*}{Continuous Mathematics \& Analysis}
& \multirow{4}{*}{Calculus \& Advanced Analysis} & Analysis and Calculus & 50 \\
&  & Calculus & 87 \\
&  & Differential Calculus & 49 \\
&  & Integral Calculus & 47 \\
\cmidrule(lr){2-4}
& \multirow{6}{*}{Foundations of Algebra} & Algebra & 671 \\
&  & Algebraic Expressions & 46 \\
&  & Algebraic Reasoning & 50 \\
&  & Equations and Inequalities & 45 \\
&  & Geometry and Algebraic Reasoning & 105 \\
&  & Math - Algebra & 50 \\
\cmidrule(lr){2-4}
& \multirow{3}{*}{Functional Analysis \& Precalculus} & Functions - Applied & 50 \\
&  & Functions - Expression & 50 \\
&  & Functions - Property & 50 \\
\cmidrule(lr){2-4}
& \multirow{7}{*}{Probability, Statistics \& Analytics} & Arithmetic and Statistical Reasoning & 50 \\
&  & Probability and Statistics & 50 \\
&  & Scientific Figure & 78 \\
&  & Scientific Reasoning & 50 \\
&  & Statistical Reasoning & 65 \\
&  & Statistics & 219 \\
&  & statistical & 48 \\
\midrule
\multirow{7}{*}{Socio-Economic \& Contextual Mathematics}
& \multirow{6}{*}{Operational \& Financial Analytics} & Cost Management & 50 \\
&  & Economics & 49 \\
&  & Financial Accounting & 61 \\
&  & Investment & 62 \\
&  & Managerial Accounting & 53 \\
&  & Operations Research & 49 \\
\cmidrule(lr){2-4}
& Semantic \& Grounded Representation & Mathematical & 149 \\
\bottomrule
\end{tabular}}
\end{table}

\begin{table}[!htbp]
    \centering
    \caption{Hierarchical category breakdown (Part 2). Continuation of the category breakdown, showing the remaining domain categories along with the overall total.}
    \label{tab:category_breakdown_2}
    \resizebox{\linewidth}{!}{
\begin{tabular}{|l|p{5cm}|p{5.5cm}|p{2cm}|}
\toprule
\textbf{Category} & \textbf{Sub-Category} & \textbf{Task} & \textbf{Count} \\
\midrule

\multirow{12}{*}{Cross-Dimensional \& Relational Geometry}
& \multirow{3}{*}{Analytic \& Transformation} & Analytic Geometry & 192 \\
&  & Functions - Coordinate & 50 \\
&  & Transformation Geometry & 199 \\
\cmidrule(lr){2-4}
& \multirow{3}{*}{Comparative Relations} & Angle Comparison & 211 \\
&  & Parallel Comparison & 227 \\
&  & Perpendicular Comparison & 266 \\
\cmidrule(lr){2-4}
& \multirow{3}{*}{Foundational \& Topological Geometry} & Geometry & 572 \\
&  & Math - Geometry & 70 \\
&  & Topology & 50 \\
\cmidrule(lr){2-4}
& \multirow{3}{*}{Metric Measurement} & Metric Geometry - Angle & 228 \\
&  & Metric Geometry - Area & 688 \\
&  & Metric Geometry - Length & 569 \\
\midrule
\multirow{5}{*}{Applied Sciences \& Grounded Reasoning}
& \multirow{5}{*}{Physical Systems Reasoning} & Physics & 129 \\
&  & Physics - Electromagnetism & 50 \\
&  & Physics - Mechanics & 50 \\
&  & Physics - Optics & 46 \\
&  & Physics - Thermodynamics & 49 \\

\midrule
\multirow{8}{*}{Plane (2D) Geometry}
& \multirow{3}{*}{Plane Coordinate \& Transformation} & 2D Rotation & 50 \\
&  & 2D-Geometry & 113 \\
&  & Plane Geometry - Analytic & 50 \\
\cmidrule(lr){2-4}
& \multirow{5}{*}{Plane Measurement} & Plane Geometry & 277 \\
&  & Plane Geometry - Angle & 122 \\
&  & Plane Geometry - Applied & 55 \\
&  & Plane Geometry - Area & 50 \\
&  & Plane Geometry - Length & 95 \\
\midrule
\multicolumn{3}{|l|}{\textbf{Total}} & 10298\\
\bottomrule
\end{tabular}}
\end{table}

\section{Task Taxonomy and Descriptions}
\label{sec:task-design-desc}

\benchmarkname{} evaluates visual mathematical reasoning through a three level
hierarchy. At the first level, \textbf{L1}, we define seven domain categories
that represent distinct mathematical abilities. At the second level, \textbf{L2},
each category is divided into subcategories according to the underlying
reasoning operation. At the third level, \textbf{L3}, each subcategory is
divided into fine grained task types with a clear problem structure and answer
criterion. The taxonomy contains seven categories, eighteen subcategories, and
eighty tasks. The descriptions below define the scope of every category,
subcategory, and task in the benchmark.

\begin{table}[h]
\centering
\caption{Distribution of instances across the seven top-level categories of \benchmarkname{}.}
\label{tab:category_dist}
\resizebox{\linewidth}{!}{
\begin{tabular}{p{11cm} r r r}
\toprule
\textbf{Category} & \textbf{\# Questions} & 
\textbf{\# Sub-cats} & \textbf{\# Tasks} \\
\midrule
Applied Sciences \& Grounded Reasoning (Applied)          &   324  & 1  & 5  \\
Continuous Mathematics \& Analysis (Continuous)           & 1,910  & 4  & 20 \\
Cross-Dimensional \& Relational Geometry (Cross-Dim.)     & 3,322  & 4  & 12 \\
Discrete Mathematics \& Formal Logic (Discrete)           & 1,892  & 3  & 18 \\
Plane (2D) Geometry (Plane)                               &   812  & 2  & 8  \\
Socio-Economic \& Contextual Mathematics (Socio-Econ.)    &   473  & 2  & 7  \\
Solid (3D) Geometry (Solid)                               & 1,565  & 2  & 10 \\
\midrule
\textbf{Total}                          & \textbf{10,298} & \textbf{18} & \textbf{80} \\
\bottomrule
\end{tabular}}
\end{table}

\subsection{Discrete Mathematics and Formal Logic}
\label{sec:tax_discrete}

Discrete Mathematics and Formal Logic contains 1,892 instances that require
reasoning over finite objects, symbolic rules, logical constraints, counting
structures, and graph relations. These problems usually have a finite solution
space, but solving them may require several dependent deductions rather than
direct calculation.

\subsubsection{Abstract Logic and Procedural Puzzles}
\label{sec:tax_abstract_logic}

This subcategory contains 411 instances involving rule based puzzles,
procedural manipulation, and symbolic deduction. The visual input may show
objects, states, moves, or constraints, while the question asks for a valid
action, final configuration, or logical conclusion.

\noindent \textbf{$\checkmark$ Arrow Moving.}
Arrow Moving tasks require the model to follow legal arrow movements or
direction changes and determine the resulting configuration. They test ordered
state updates, direction tracking, and compliance with movement constraints.

\noindent \textbf{$\checkmark$ Block Moving.}
Block Moving tasks present blocks or tiles that must be moved under specified
rules. The model must identify valid moves, track intermediate states, and
determine whether a target arrangement can be reached.

\noindent \textbf{$\checkmark$ Game.}
Game tasks describe a finite game with players, actions, and outcomes. They
require reasoning about legal strategies, winning conditions, turn order, or
the consequences of a particular move.

\noindent \textbf{$\checkmark$ Logic.}
Logic tasks ask the model to evaluate statements, implications, conditions, or
small formal systems. Correct solutions require identifying which conclusions
follow from the given premises.

\noindent \textbf{$\checkmark$ Logical Reasoning.}
Logical Reasoning tasks involve several natural language or visual premises
that must be combined to select the only consistent conclusion. They emphasize
multi premise deduction rather than the interpretation of a single statement.

\noindent \textbf{$\checkmark$ Puzzle.}
Puzzle tasks cover general constraint problems in which the model must combine
several clues to identify a valid object, ordering, assignment, or outcome.
They test systematic elimination and consistency checking.

\noindent \textbf{$\checkmark$ Puzzle Test.}
Puzzle Test tasks use a standardized puzzle format with multiple conditions and
candidate answers. The model must determine which candidate satisfies all
constraints simultaneously.

\subsubsection{Arithmetic and Concrete Number Theory}
\label{sec:tax_arithmetic_number}

This subcategory contains 437 instances focused on numerical operations and
elementary properties of integers. The visual material may provide numbers,
symbols, quantities, or contextual information that must be converted into a
valid arithmetic procedure.

\noindent \textbf{$\checkmark$ Arithmetic.}
Arithmetic tasks require addition, subtraction, multiplication, division,
fractions, percentages, or other elementary numerical operations. They measure
whether the model can extract the relevant quantities and compute the result
accurately.

\noindent \textbf{$\checkmark$ Arithmetic Reasoning.}
Arithmetic Reasoning tasks embed numerical operations in a short problem
description or visual context. The model must determine which quantities matter,
select the correct operations, and combine them in the required order.

\noindent \textbf{$\checkmark$ Divisibility and Factorization.}
These tasks ask about factors, multiples, divisibility rules, prime
decomposition, or common divisors. The model must apply integer properties
rather than rely only on surface numerical comparison.

\noindent \textbf{$\checkmark$ Mathematics and Number Theory.}
This task type covers elementary number theoretic relations such as primes,
remainders, congruences, parity, and integer sequences. Questions may require
symbolic reasoning over several numerical conditions.

\noindent \textbf{$\checkmark$ Numeric Commonsense and Arithmetic Reasoning.}
These tasks require numerical judgment grounded in ordinary knowledge of
scales, units, magnitudes, or plausible quantities. The model must combine
basic arithmetic with a reasonable interpretation of the visual or contextual
setting.

\subsubsection{Combinatorics and Graph Structures}
\label{sec:tax_combinatorics_graph}

This subcategory contains 1,044 instances involving counting, arrangements,
networks, and finite structural objects. The central challenge is to reason
about relationships among many discrete elements without overlooking cases or
counting the same configuration more than once.

\noindent \textbf{$\checkmark$ Combinatorial Geometry.}
Combinatorial Geometry tasks ask the model to count or characterize geometric
objects formed by a finite collection of points, lines, regions, or shapes.
They combine geometric interpretation with discrete enumeration.

\noindent \textbf{$\checkmark$ Combinatorics.}
Combinatorics tasks involve permutations, combinations, arrangements, cases,
or selections subject to explicit constraints. The model must construct a
complete counting argument and avoid double counting.

\noindent \textbf{$\checkmark$ Counting.}
Counting tasks ask for the number of objects, configurations, paths, or
outcomes shown or described in the input. They test systematic enumeration
over a finite visual or symbolic structure.

\noindent \textbf{$\checkmark$ Graph Theory.}
Graph Theory tasks require reasoning about vertices, edges, paths, cycles,
connectivity, degrees, or graph properties. The model must translate the
displayed graph into a formal relational structure before answering.

\noindent \textbf{$\checkmark$ Graphs.}
Graphs tasks focus on reading and interpreting graph structures, including
adjacency, reachability, ordering, and local relations. They are usually
grounded directly in a visual graph rather than in an extended theorem.

\noindent \textbf{$\checkmark$ Mathematics and Combinatorics.}
This task type contains textbook style combinatorial problems involving several
formal constraints. It evaluates whether the model can combine symbolic
notation with a complete finite case analysis.

\subsection{Solid Three Dimensional Geometry}
\label{sec:tax_solid}

Solid Three Dimensional Geometry contains 1,565 instances involving volumes,
areas, lengths, projections, rotations, cross sections, and spatial
visualization. These tasks require the model to reconstruct a three dimensional
object from a diagram or projection and then apply suitable geometric
relations.

\subsubsection{Solid Measurement}
\label{sec:tax_solid_measurement}

This subcategory contains 910 instances that ask for quantitative properties
of three dimensional objects. The model must identify the relevant dimensions,
select the correct formula, and account for hidden or composite structure.

\noindent \textbf{$\checkmark$ Solid Geometry.}
Solid Geometry tasks require general reasoning about polyhedra, cylinders,
cones, spheres, prisms, and composite solids. Questions may involve several
properties at once, such as determining one dimension from a known volume and
surface area.

\noindent \textbf{$\checkmark$ Solid Geometry and Area.}
These tasks ask for the surface area of a three dimensional object, including
the areas of visible, hidden, curved, or composite surfaces. The model must
identify which faces or surfaces contribute to the requested quantity.

\noindent \textbf{$\checkmark$ Solid Geometry and Length.}
These tasks require finding a length, diagonal, height, radius, or distance in a
solid figure. They often require a combination of spatial interpretation,
similarity, the Pythagorean theorem, or coordinate reasoning.

\noindent \textbf{$\checkmark$ Solid Geometry and Volume.}
These tasks ask for the volume of a solid or a combination of solids. The model
must decompose the figure when needed and combine the component volumes using
the correct dimensions.

\subsubsection{Solid Visualization and Projection}
\label{sec:tax_solid_visualization}

This subcategory contains 655 instances that test whether a model can mentally
transform, project, or reconstruct three dimensional structures from visual
representations.

\noindent \textbf{$\checkmark$ Three Dimensional Rotation.}
These tasks require predicting the appearance or orientation of an object
after a specified rotation. The model must preserve the identity of faces,
edges, labels, and relative positions during the transformation.

\noindent \textbf{$\checkmark$ Three Dimensional Geometry.}
Three Dimensional Geometry tasks ask the model to interpret spatial relations
within a solid figure, such as incidence, parallelism, intersection, or
relative position of components.

\noindent \textbf{$\checkmark$ Chart Projection.}
Chart Projection tasks require interpreting a three dimensional object or
quantity through a projected chart, diagram, or visual representation. The
model must connect the displayed projection to the underlying spatial or
quantitative structure.

\noindent \textbf{$\checkmark$ Cross Section.}
Cross Section tasks ask which shape results when a solid is cut by a plane.
They test whether the model can infer the intersection between the cutting
plane and the three dimensional object.

\noindent \textbf{$\checkmark$ Cube Counting.}
Cube Counting tasks present stacks or arrangements of unit cubes and ask for
the number of cubes, visible faces, layers, or missing elements. The model must
reason about both visible and occluded parts of the structure.

\noindent \textbf{$\checkmark$ Descriptive Geometry.}
Descriptive Geometry tasks use multiple views, projections, or construction
lines to represent a three dimensional object. The model must recover spatial
properties from the available views and relate them consistently.

\subsection{Continuous Mathematics and Analysis}
\label{sec:tax_continuous}

Continuous Mathematics and Analysis contains 1,910 instances involving
calculus, algebra, functions, probability, statistics, and scientific
quantities. These problems require reasoning over continuously varying
quantities, symbolic expressions, equations, curves, and measured data.

\subsubsection{Calculus and Advanced Analysis}
\label{sec:tax_calculus}

This subcategory contains 233 instances that involve rates of change,
accumulation, limits, derivatives, integrals, and related analytical concepts.

\noindent \textbf{$\checkmark$ Analysis and Calculus.}
These tasks combine several ideas from calculus or real analysis, such as
continuity, monotonicity, limits, derivatives, and integrals. The model must
connect the visual or symbolic representation to the relevant analytical
property.

\noindent \textbf{$\checkmark$ Calculus.}
Calculus tasks require applying standard differential or integral methods to a
function, graph, or quantitative problem. They test both formula selection and
interpretation of the result.

\noindent \textbf{$\checkmark$ Differential Calculus.}
These tasks focus on derivatives, slopes, local change, extrema, tangent
lines, and related rates. The model must identify the relevant variable and
interpret the derivative in the given context.

\noindent \textbf{$\checkmark$ Integral Calculus.}
Integral Calculus tasks involve antiderivatives, definite integrals, area,
accumulation, or average value. The model must determine the correct bounds
and interpret the geometric or physical meaning of the integral.

\subsubsection{Foundations of Algebra}
\label{sec:tax_algebra}

This subcategory contains 967 instances covering symbolic manipulation,
equations, inequalities, algebraic structure, and algebraic interpretation of
geometric information.

\noindent \textbf{$\checkmark$ Algebra.}
Algebra tasks require manipulating expressions, solving symbolic problems, or
deriving an unknown quantity from several relations. They assess general
symbolic fluency and consistency.

\noindent \textbf{$\checkmark$ Algebraic Expressions.}
These tasks ask the model to simplify, factor, expand, evaluate, or compare
algebraic expressions. The visual input may provide a formula, diagram, or
structured expression that must be transcribed correctly.

\noindent \textbf{$\checkmark$ Algebraic Reasoning.}
Algebraic Reasoning tasks require constructing an equation or relation from
the information in the problem. The main challenge is translating the given
conditions into a valid symbolic model.

\noindent \textbf{$\checkmark$ Equations and Inequalities.}
These tasks involve solving equalities or inequalities, often with restrictions
on the allowed values. The model must preserve the solution set while applying
algebraic transformations.

\noindent \textbf{$\checkmark$ Geometry and Algebraic Reasoning.}
These tasks connect a geometric configuration to algebraic variables and
equations. The model must extract lengths, angles, coordinates, or areas from
the figure and use them in a symbolic derivation.

\noindent \textbf{$\checkmark$ Mathematics and Algebra.}
This task type contains general textbook algebra problems with multiple
symbolic steps. It evaluates whether the model can combine manipulation,
substitution, and verification.

\subsubsection{Functional Analysis and Precalculus}
\label{sec:tax_functions}

This subcategory contains 150 instances involving functions and their
representations. The questions may use equations, tables, plots, mappings, or
contextual descriptions.

\noindent \textbf{$\checkmark$ Functions and Applications.}
These tasks ask the model to use a function to describe or predict a quantity
in an applied setting. The model must identify inputs, outputs, and the
meaning of the functional relationship.

\noindent \textbf{$\checkmark$ Functions and Expressions.}
These tasks require evaluating, composing, inverting, or transforming
functions expressed symbolically. Correct answers depend on preserving the
domain and the order of operations.

\noindent \textbf{$\checkmark$ Functions and Properties.}
These tasks ask about properties such as injectivity, periodicity, monotonicity,
symmetry, continuity, or growth. The model must infer the property from a
formula, graph, table, or verbal description.

\subsubsection{Probability, Statistics and Analytics}
\label{sec:tax_probability_statistics}

This subcategory contains 560 instances involving uncertainty, distributions,
summary statistics, statistical plots, and scientific data interpretation.

\noindent \textbf{$\checkmark$ Arithmetic and Statistical Reasoning.}
These tasks combine numerical computation with statistical concepts such as
means, rates, proportions, or variation. The model must select the correct
summary or comparison and calculate it accurately.

\noindent \textbf{$\checkmark$ Probability and Statistics.}
These tasks ask about events, conditional probability, distributions,
expectation, variance, or statistical conclusions. They require translating
the visual or textual setup into a valid probabilistic model.

\noindent \textbf{$\checkmark$ Scientific Figure.}
Scientific Figure tasks require extracting values, trends, comparisons, or
relationships from plots and scientific diagrams. The model must distinguish
axes, legends, scales, and relevant data series.

\noindent \textbf{$\checkmark$ Scientific Reasoning.}
These tasks ask the model to infer a scientific conclusion from measured
quantities, experimental evidence, or a visual scientific representation.
They evaluate whether the model can connect observation to quantitative
reasoning.

\noindent \textbf{$\checkmark$ Statistical Reasoning.}
Statistical Reasoning tasks require interpreting uncertainty, sampling,
correlation, comparison, or evidence. The answer depends on understanding
what a statistic means rather than merely computing it.

\noindent \textbf{$\checkmark$ Statistics.}
Statistics tasks focus on direct computation or interpretation of descriptive
statistics, distributions, tables, and plots. They may involve averages,
percentiles, variance, regression, or hypothesis related quantities.

\noindent \textbf{$\checkmark$ \texttt{statistical}.}
This source labeled task contains visually grounded statistical questions with
varied formats. We retain the label to preserve the provenance of the source
instances while evaluating the same core abilities of data interpretation and
statistical calculation.

\subsection{Socio Economic and Contextual Mathematics}
\label{sec:tax_socioeconomic}

Socio Economic and Contextual Mathematics contains 473 instances that place
mathematical reasoning in financial, economic, managerial, operational, or
social contexts. These tasks test whether a model can connect formal
quantities to decisions and interpretations in realistic settings.

\subsubsection{Operational and Financial Analytics}
\label{sec:tax_operational_financial}

This subcategory contains 324 instances involving costs, investments,
accounting records, economic quantities, and operational decisions. The model
must identify the relevant quantities, apply the appropriate formula, and
interpret the result in context.

\noindent \textbf{$\checkmark$ Cost Management.}
Cost Management tasks ask about fixed and variable costs, budgeting, margins,
break even points, or cost comparisons. The model must combine numerical
calculation with an interpretation of the management decision.

\noindent \textbf{$\checkmark$ Economics.}
Economics tasks involve supply, demand, prices, growth, elasticity, inflation,
or other economic relationships. The model must read the visual or tabular
evidence and determine the implied quantitative conclusion.

\noindent \textbf{$\checkmark$ Financial Accounting.}
These tasks require interpreting financial statements, transactions, balances,
revenues, expenses, or accounting ratios. The model must preserve the
accounting relationship while computing or comparing values.

\noindent \textbf{$\checkmark$ Investment.}
Investment tasks involve returns, interest, risk, cash flows, valuation, or
portfolio comparisons. The model must apply the relevant financial formula
and interpret the result over time.

\noindent \textbf{$\checkmark$ Managerial Accounting.}
Managerial Accounting tasks ask about internal planning, performance
measurement, allocation, or decision analysis. They combine accounting
quantities with a practical operational objective.

\noindent \textbf{$\checkmark$ Operations Research.}
Operations Research tasks involve optimization, scheduling, allocation,
queues, transportation, or resource planning. The model must identify
constraints and determine the best or feasible solution.

\subsubsection{Semantic and Grounded Representation}
\label{sec:tax_semantic_grounded}

This subcategory contains 149 instances in which the model must connect a
mathematical concept to a visual, semantic, or contextual representation.

\noindent \textbf{$\checkmark$ Mathematical.}
Mathematical tasks cover general contextual mathematics that does not belong
to a narrower specialized category. They may require interpreting notation,
connecting a diagram to a mathematical idea, or selecting the concept that
best explains the presented representation.

\subsection{Cross Dimensional and Relational Geometry}
\label{sec:tax_cross_dimensional}

Cross Dimensional and Relational Geometry contains 3,322 instances involving
coordinates, transformations, angle and line relations, topology, and metric
comparison. These tasks emphasize relationships between geometric objects
rather than measurement of a single isolated figure.

\subsubsection{Analytic and Transformation Geometry}
\label{sec:tax_analytic_transformation}

This subcategory contains 441 instances that connect geometric objects with
coordinates, equations, and transformations.

\noindent \textbf{$\checkmark$ Analytic Geometry.}
Analytic Geometry tasks require using coordinates, equations, slopes, or
distance formulas to reason about points, lines, curves, and regions.

\noindent \textbf{$\checkmark$ Functions and Coordinates.}
These tasks interpret a function through a coordinate plane, table, or graph.
The model must relate symbolic values to positions, intersections, or changes
in the plotted representation.

\noindent \textbf{$\checkmark$ Transformation Geometry.}
Transformation Geometry tasks ask about translations, reflections, rotations,
scaling, or compositions of transformations. The model must track how points
and shapes change while preserving the appropriate invariants.

\subsubsection{Comparative Relations}
\label{sec:tax_comparative_relations}

This subcategory contains 704 instances that compare geometric relations among
lines, rays, and angles. The focus is on identifying relative properties from
a diagram rather than computing a single metric.

\noindent \textbf{$\checkmark$ Angle Comparison.}
Angle Comparison tasks ask which angle is larger, smaller, equal, or related to
another angle. The model must compare visual or symbolic angle information
without being misled by scale or orientation.

\noindent \textbf{$\checkmark$ Parallel Comparison.}
These tasks require identifying or comparing parallel lines and the angles or
regions they create. The model must use corresponding, alternate, or related
geometric relations.

\noindent \textbf{$\checkmark$ Perpendicular Comparison.}
These tasks ask whether lines or segments are perpendicular or compare
relations induced by right angles. The model must recognize orthogonality from
the diagram, coordinates, or stated constraints.

\subsubsection{Foundational and Topological Geometry}
\label{sec:tax_foundational_topological}

This subcategory contains 692 instances involving basic geometric structure,
incidence, connectivity, continuity, and qualitative shape relations.

\noindent \textbf{$\checkmark$ Geometry.}
Geometry tasks ask about general relations among points, lines, shapes, and
regions. They may combine definitions, diagram interpretation, and elementary
theorems.

\noindent \textbf{$\checkmark$ Mathematics and Geometry.}
This task type contains broader textbook geometry problems that combine
several geometric facts or require a multi step proof like derivation.

\noindent \textbf{$\checkmark$ Topology.}
Topology tasks focus on qualitative properties such as connectedness,
inside and outside relations, continuity, holes, or deformation. Exact metric
lengths are secondary to the underlying structural relation.

\subsubsection{Metric Measurement}
\label{sec:tax_metric_measurement}

This subcategory contains 1,485 instances that require measuring or comparing
geometric quantities in a plane or coordinate representation.

\noindent \textbf{$\checkmark$ Metric Geometry and Angle.}
These tasks require calculating or comparing angles using geometric, trigonometric,
or coordinate information. The model must identify the relevant rays and
apply the correct relation.

\noindent \textbf{$\checkmark$ Metric Geometry and Area.}
These tasks ask for the area of a region, polygon, composite figure, or
coordinate defined shape. The model must decompose the region or use an
appropriate metric formula.

\noindent \textbf{$\checkmark$ Metric Geometry and Length.}
These tasks require finding distances, segment lengths, perimeters, or
coordinate differences. They test scale interpretation and the correct use of
distance or similarity relations.

\subsection{Applied Sciences and Grounded Reasoning}
\label{sec:tax_applied}

Applied Sciences and Grounded Reasoning contains 324 instances that connect
visual mathematical reasoning with physical laws and scientific quantities.
The category tests whether a model can read a scientific diagram and apply the
appropriate domain relation.

\subsubsection{Physical Systems Reasoning}
\label{sec:tax_physical_systems}

This subcategory contains five task types covering common areas of physics.
Questions may require extracting measurements from a figure before applying a
physical law.

\noindent \textbf{$\checkmark$ Physics.}
General Physics tasks involve quantities such as force, energy, motion,
pressure, temperature, or fields. The model must identify the governing
relation and use the visual evidence to solve the problem.

\noindent \textbf{$\checkmark$ Physics and Electromagnetism.}
These tasks involve electric charge, current, voltage, resistance, magnetic
fields, or electromagnetic forces. The model must interpret circuit diagrams,
field directions, or quantitative relationships.

\noindent \textbf{$\checkmark$ Physics and Mechanics.}
Mechanics tasks focus on motion, force, momentum, work, energy, equilibrium,
or collisions. The model must combine a visual configuration with the
appropriate mechanical principle.

\noindent \textbf{$\checkmark$ Physics and Optics.}
Optics tasks involve reflection, refraction, lenses, mirrors, rays, or image
formation. The model must trace visual paths and apply geometric or physical
relations.

\noindent \textbf{$\checkmark$ Physics and Thermodynamics.}
These tasks involve heat, temperature, pressure, volume, work, or energy
transfer. The model must interpret diagrams or state changes and apply the
relevant thermodynamic relation.

\subsection{Plane Two Dimensional Geometry}
\label{sec:tax_plane}

Plane Two Dimensional Geometry contains 812 instances involving planar
shapes, coordinate figures, transformations, and measurements. These tasks
focus on geometry that can be represented entirely in a two dimensional
plane.

\subsubsection{Plane Coordinate and Transformation}
\label{sec:tax_plane_coordinate}

This subcategory contains 213 instances involving planar coordinates and
transformations of two dimensional objects.

\noindent \textbf{$\checkmark$ Two Dimensional Rotation.}
These tasks ask the model to determine the position or orientation of a point
or shape after a planar rotation. The model must track the center, direction,
and angle of rotation.

\noindent \textbf{$\checkmark$ Two Dimensional Geometry.}
These tasks require reasoning about planar figures, lines, polygons, and their
relations. They may involve incidence, symmetry, similarity, or elementary
geometric properties.

\noindent \textbf{$\checkmark$ Plane Geometry and Analytic Methods.}
These tasks combine planar geometry with coordinates, equations, slopes, or
distance formulas. The model must translate between the diagram and its
analytic representation.

\subsubsection{Plane Measurement}
\label{sec:tax_plane_measurement}

This subcategory contains 599 instances that ask for quantitative properties of
planar figures.

\noindent \textbf{$\checkmark$ Plane Geometry.}
General Plane Geometry tasks require solving a problem about planar shapes
using one or more geometric relations. They may combine angles, lengths,
areas, and auxiliary constructions.

\noindent \textbf{$\checkmark$ Plane Geometry and Angle.}
These tasks ask for unknown or comparative angles in a planar diagram. The
model must use angle sums, parallel line relations, cyclic properties, or
other geometric constraints.

\noindent \textbf{$\checkmark$ Plane Geometry and Applications.}
These tasks place planar measurement in an applied setting such as design,
construction, navigation, or layout. The model must interpret the context
before applying a geometric formula.

\noindent \textbf{$\checkmark$ Plane Geometry and Area.}
These tasks require finding the area of a triangle, polygon, circle, sector,
or composite planar region. The model must identify the correct boundaries
and combine component areas when necessary.

\noindent \textbf{$\checkmark$ Plane Geometry and Length.}
These tasks ask for a side, diagonal, radius, perimeter, or distance in a
planar figure. The solution may require similarity, trigonometry, coordinates,
or the Pythagorean theorem.

\subsection{Taxonomy Summary}
\label{sec:tax_summary}

Together, these categories cover foundational computation, symbolic
manipulation, discrete structures, planar and solid geometry, scientific
reasoning, and contextual quantitative analysis. The hierarchy allows
\benchmarkname{} to report performance at the instance, task, subcategory,
and category levels. It also supports targeted diagnosis: a model may perform
well on arithmetic while failing on visual geometry, or solve direct
measurements while struggling with transformations, topology, or multi step
combinatorial reasoning. The complete task counts and category distribution
are reported in Tables~\ref{tab:category_breakdown_1} and
\ref{tab:category_breakdown_2}.
\begin{figure*}
    \centering
    \includegraphics[width=\linewidth]{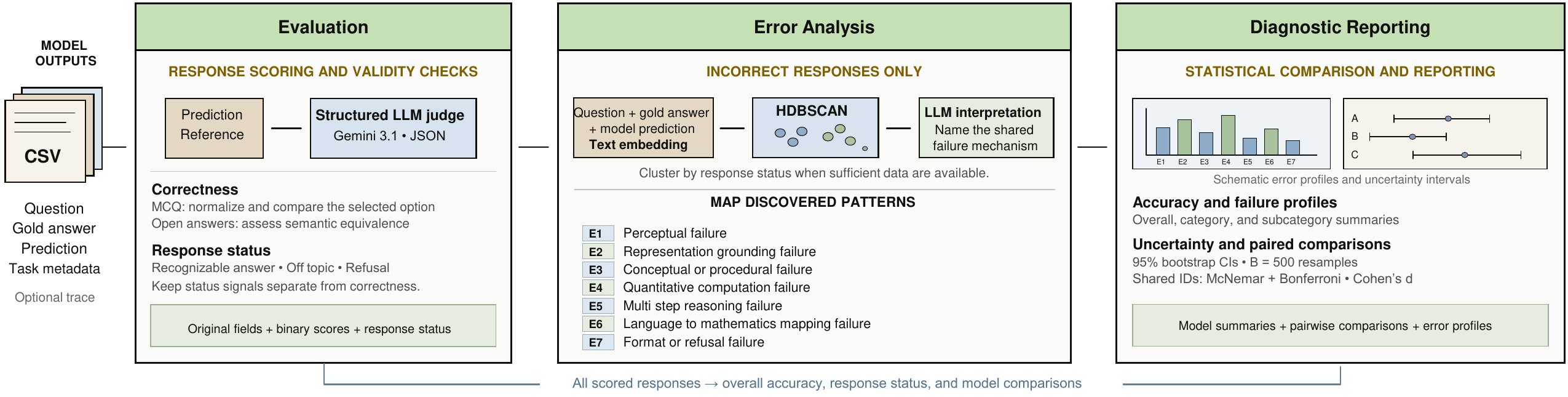}
    \caption{\textbf{Automated evaluation and error analysis pipeline of \benchmarkname{}.} \textsc{DeepMathEvaluator} scores response correctness and status, clusters incorrect responses into patterns mapped to seven error types, and produces diagnostic profiles with uncertainty estimates and paired model comparisons.}
    \label{fig:DatasetExample}
\end{figure*}

\section{Automated Dataset Curation Pipeline}
\label{app:curation_pipeline}

In this appendix, we describe the complete three stage automated curation
pipeline used to construct \benchmarkname{} from approximately 84,000
candidate instances collected from 21 source datasets. We design the pipeline
as a reproducible and transferable methodology for building multimodal
reasoning benchmarks, rather than as a collection of ad hoc dataset cleaning
steps. Each stage applies explicit and auditable criteria, records the reason
for every rejection, and operates at a different cost and quality level. After
all three stages, 10,298 instances remain. The final benchmark therefore
contains items that satisfy structural validity, visual uniqueness, taxonomy
coverage, mathematical relevance, reasoning depth, visual dependence, and
language clarity.

Table~\ref{tab:pipeline_stats} summarizes the number of instances retained
and removed at each stage.

\begin{table}[h]
\centering
\caption{Instance counts and reductions at each pipeline stage.}
\label{tab:pipeline_stats}
\small
\setlength{\tabcolsep}{6pt}
\begin{tabular}{l l r r}
\toprule
\textbf{Stage} & \textbf{Step} & \textbf{Remaining} & \textbf{Reduced By} \\
\midrule
\textit{Raw pool}    & --- & 84,000 & --- \\
\midrule
\multirow{5}{*}{\shortstack[l]{Stage 1\\Structural\\Heuristics}}
  & 1a.\ Metadata integrity            & 76,987 & 7,013  \\
  & 1b.\ Publication recency           & 54,714 & 22,273 \\
  & 1c.\ Question length filter        & 45,174 & 9,540  \\
  & 1d.\ Deduplicated \& balanced      & 37,548 & 7,626  \\
  & 1e.\ Taxonomy remapping \& pruning & 26,943 & 10,605 \\
\midrule
\multirow{2}{*}{\shortstack[l]{Stage 2\\Vision-Space\\Deduplication}}
  & 2a+2b.\ Near-duplicate detection & 23,468 & 3,475 \\
  & 2c.\ Visual domain clustering    & 18,657 & 4,811 \\
\midrule
\multirow{4}{*}{\shortstack[l]{Stage 3\\Multi-Criteria\\Quality Filtering}}
  & M1.\ Mathematical domain  & --- & 2,795 \\
  & M2.\ Reasoning depth      & --- & 1,536 \\
  & M3.\ Visual dependency    & --- & 6,018 \\
  & M4.\ Language clarity     & --- & 1,685 \\
\midrule
\textit{Final benchmark} & --- & \textbf{10,298} & \textbf{73,702} \\
\bottomrule
\end{tabular}
\end{table}

\vspace{0.5em}
\noindent
We deliberately increase the computational cost across stages while reducing
the aggressiveness of the filters. Stages 1 and 2 are deterministic and do not
use an LLM, whereas Stage 3 applies multimodal LLM based quality assessment.
This ordering allows us to reserve expensive evaluation for candidates that
have already passed inexpensive structural and visual redundancy checks.

\subsection{Stage 1: Deterministic Eligibility Screening
($84\mathrm{K} \to 26{,}943$)}
\label{app:stage1}

In Stage 1, we apply five deterministic filters in sequence. These checks are
fast, reproducible, and free of LLM inference. They remove invalid,
underspecified, duplicated, or out of scope instances before any expensive
processing takes place. We also record the rejection reason for every removed
item, which makes the stage fully auditable.

\textbf{1a. Metadata integrity ($-7{,}013$).}
We discard an instance when its image path is missing or cannot be resolved to
a valid file, when a multiple choice answer is not included among the provided
options, or when an open ended answer field is empty or null. This check
removes broken records inherited from heterogeneous source datasets and
prevents malformed examples from reaching later stages.

\textbf{1b. Publication recency ($-22{,}273$).}
We flag instances originating from datasets published before 2020 for review.
We retain such items only when they belong to landmark collections that remain
relevant and have no clear modern replacement. All other instances are
removed. This filter produces the largest reduction because the raw pool
contains many older collections with outdated annotation conventions and
inconsistent problem formats.

\textbf{1c. Question length ($-9{,}540$).}
We retain questions whose length falls between 10 and 200 tokens. Very short
questions, such as ``\textit{What is the answer?},'' do not provide enough
information for reliable reasoning evaluation. Very long questions often
contain extended textual explanations or answer revealing context, which can
make the item solvable without using the visual input.

\textbf{1d. Deduplication and source balancing ($-7{,}626$).}
We lowercase and normalize whitespace in every question, then compute a
SHA-256 hash. When multiple source datasets contain the same normalized
question, we retain a single copy, preferring the instance with richer
metadata or higher resolution imagery. In the same step, we balance the
contribution of individual source datasets so that no single source dominates
the retained pool or determines the benchmark's question style and difficulty
distribution.

\textbf{1e. Taxonomy remapping and scope filtering ($-10{,}605$).}
We map each source label to the hierarchical taxonomy of
\benchmarkname{} (Section~\ref{sec:task-design-desc}). We remove every instance that
cannot be assigned to one of the 80 tasks after remapping. This step turns our
taxonomy into an explicit quality gate: every retained question must correspond
to a defined mathematical reasoning capability. When adapting the pipeline to
another reasoning domain, the domain specific remapping rules can be changed
without modifying the other Stage 1 filters.

\subsection{Stage 2: Visual Redundancy and Balance Control
($26{,}943 \to 18{,}657$)}
\label{app:stage2}

In Stage 2, we remove redundancy that cannot be detected from question text
alone and control the distribution of visual content. Multi source benchmarks
often contain the same diagram, chart, or figure under different questions or
minor rendering variations. Such duplication can inflate apparent performance
and reduce the effective diversity of the evaluation set. We therefore perform
all operations in visual embedding space.

\textbf{2a--2b. Image encoding and near duplicate detection
($-3{,}475$).}
We encode every unique image with a CLIP ViT-L/14 encoder. For instances
containing multiple images, we compute the mean pooled embedding across the
image list. We store the embeddings in a FAISS flat inner product index and
compare image pairs using cosine similarity. We treat pairs with similarity
greater than $0.97$ as near duplicates, including the same figure rendered,
cropped, or formatted in slightly different ways. Within each duplicate
cluster, we retain the instance with the strongest composite text quality
signal, defined by question length and answer specificity, and remove the
remaining instances.

\textbf{2c. Visual domain balancing ($-4{,}811$).}
We apply $K$ means clustering with $K=25$ to the image embeddings and use the
resulting clusters to identify broad visual domains, such as plane geometry
diagrams, solid geometry renderings, statistical charts, algebraic plots, and
applied science figures. When a cluster contains more than 15\% of the
post deduplication pool, we apply stratified downsampling to reduce its
dominance. This step prevents the benchmark from being driven by one recurring
figure type, a failure mode that is easy to miss when balancing only question
text. The resulting pool of 18,657 instances has a more balanced visual
distribution, which we verify using cluster entropy before moving to Stage 3.

\subsection{Stage 3: Multimodal Quality and Reasoning Audit 
($18{,}657 \to 10{,}298$)}
\label{app:stage3}

In Stage 3, we apply four quality criteria through structured multimodal LLM
scoring. Each criterion targets a failure mode that cannot be reliably detected
by the deterministic filters. We retain an instance only when it passes all
four criteria.

\textbf{M1. Mathematical domain relevance ($-2{,}795$).}
We assess whether solving the instance genuinely requires mathematical
reasoning, rather than surface pattern matching, visual recognition, or
general commonsense. We remove items that carry a mathematical source label
but can be solved through non mathematical shortcuts.

\textbf{M2. Reasoning depth ($-1{,}536$).}
We remove items that require only a single rote operation and provide little
meaningful inference. This criterion preserves questions with a non trivial
reasoning chain and supports more informative profiling of model capabilities.

\textbf{M3. Visual dependence ($-6{,}018$).}
We hide the associated image or figure and assess whether the question can
still be answered reliably from its text alone. If the answer remains
available through a language shortcut, we discard the instance. This filter
ensures that the visual input contributes essential evidence to the solution
and produces the largest reduction in Stage 3, showing that many aggregated
source questions can be answered without actually interpreting their images.

\textbf{M4. Language clarity ($-1{,}685$).}
We remove instances with ambiguous wording, translation artifacts, incomplete
context, or underspecified problem statements. This final gate ensures that
each retained question is stated clearly enough for differences in model
performance to reflect reasoning ability rather than avoidable linguistic
noise.

\subsection{Generalizability of the Pipeline}
\label{app:pipeline_generalizability}

We design the pipeline to transfer across multimodal reasoning domains. The
eligibility checks in Stage 1 apply to any benchmark pool containing images,
questions, answers, and metadata. The visual deduplication and clustering
operations in Stage 2 also remain unchanged apart from the choice of image
encoder and balancing thresholds. In Stage 3, the quality criteria retain
their general meaning, while the domain relevance prompt can be adapted to
the target capability. To construct a benchmark for another domain, such as
mathematical or causal reasoning, we therefore need to redefine only the taxonomy
mapping rules in Step 1e and the domain relevance criterion M1. The remaining
filters can be transferred without modification.

We evaluate the contribution of the stages through a checkpoint ablation at
approximately 84K, 27K, 19K, and 10.3K instances. At each checkpoint, we
measure benchmark statistics and model performance. These experiments show
that the stages contribute independently: structural screening removes invalid
records, visual processing reduces cross source redundancy, and multimodal
quality auditing improves the specificity of task level diagnostics.

\newcommand{\code}[1]{\texttt{\small #1}}

\section{Automated Evaluation Pipeline}
\label{sec:harness_appendix}

This appendix specifies \textsc{DeepMathEvaluator}, the automated evaluation
pipeline used to score, diagnose, and compare model outputs across the
mathematical reasoning tasks in \benchmarkname{}. We design the pipeline around
three requirements. First, it must scale to all evaluated models and tasks
without requiring repeated human annotation. Second, it must support
statistically principled comparisons, including uncertainty estimates,
multiple testing correction, and effect sizes. Third, it must be resumable:
partial runs caused by API failures or hardware interruptions should not
require already processed responses to be scored again.

The pipeline consists of three distinct components: \textit{Response Scoring
and Validity Checks}, \textit{Failure Pattern Discovery}, and
\textit{Statistical Comparison and Reporting}. The first component converts
free form model responses into structured correctness signals. The second
organizes failed responses into interpretable error patterns. The third
summarizes model performance and performs paired statistical comparisons.
Section~\ref{sec:harness_overview} gives an overview, Sections
\ref{sec:harness_s1}--\ref{sec:harness_s3} describe the three components,
Section~\ref{sec:harness_schema} defines the output files, and
Section~\ref{sec:harness_limitations} discusses design limitations.

\subsection{Pipeline Overview}
\label{sec:harness_overview}

\textsc{DeepMathEvaluator} takes as input a root directory containing one
subfolder per evaluated model. Each folder contains an
\code{agent\_response.csv} file with the columns \code{id},
\code{task\_description}, \code{answer}, and \code{response}. We then process
each model folder through the following three components:

\begin{enumerate}[leftmargin=*, label=\textbf{Component \arabic*.}]
  \item \textbf{Response Scoring and Validity Checks.}
  The configured LLM judge evaluates each response using structured binary
  criteria and writes the results to \code{agent\_scores.csv}.

  \item \textbf{Failure Pattern Discovery.}
  Incorrect responses are embedded, reduced, and clustered. Each discovered
  cluster is assigned an interpretable label from the E1--E7 mathematical
  error taxonomy.

  \item \textbf{Statistical Comparison and Reporting.}
  We compute bootstrap confidence intervals, paired McNemar tests with
  Bonferroni correction, and Cohen's $d$ effect sizes. The results are exported
  to \code{model\_evaluations.csv} and
  \code{model\_evaluations.json}.
\end{enumerate}

\noindent
The entry point is the \code{DeepMathEvaluator} constructor, which accepts the
parameters summarized in Table~\ref{tab:harness_api}.

\begin{table}[ht]
\centering
\caption{\textsc{DeepMathEvaluator} API parameters.}
\label{tab:harness_api}
\small
\begin{tabularx}{\linewidth}{@{}llX@{}}
\toprule
\textbf{Parameter} & \textbf{Default} & \textbf{Description} \\
\midrule
\code{results\_path}
& \emph{required}
& Root directory containing one subfolder per model, each with an
\code{agent\_response.csv} file. \\

\code{max\_concurrent}
& \code{10}
& Number of workers used for parallel response scoring. \\

\code{model\_name}
& \code{as needed}
& Identifier of the LLM used for response scoring and error cluster labeling. \\
\bottomrule
\end{tabularx}
\end{table}

\subsection{Component 1: Response Scoring and Validity Checks}
\label{sec:harness_s1}

\textbf{Scoring dimensions.}
For each row in \code{agent\_response.csv}, the LLM judge receives the task
description, ground truth answer, and model response. It returns a strict JSON
object containing the binary scores defined in Table~\ref{tab:score_dims}.
For the results reported in this paper, we use Gemini 3.1 as the judge.

\begin{table}[ht]
\centering
\caption{Binary response level signals produced by Component 1.}
\label{tab:score_dims}
\small
\begin{tabularx}{\linewidth}{@{}llX@{}}
\toprule
\textbf{Dimension} & \textbf{Range} & \textbf{Definition} \\
\midrule
\code{accuracy\_score}
& $\{0,1\}$
& The final answer is correct, including semantic equivalence for open ended
responses. \\

\code{off\_topic\_score}
& $\{0,1\}$
& The response fails to address the question and instead gives unrelated or
tangential content. \\

\code{refusal\_score}
& $\{0,1\}$
& The model declines to provide a final answer, for example by citing
insufficient information or inability to solve the problem. \\
\bottomrule
\end{tabularx}
\end{table}

\textbf{Parallel scoring and resumability.}
We parallelize scoring with a \code{ThreadPoolExecutor} using
\code{max\_concurrent} workers. Each worker submits one scoring request and
retries up to five times after transient failures. If a row remains
unscored, we record its identifier and preserve the original response rather
than silently deleting it. We save the partially completed result after each
finished request. On a subsequent run, \textsc{DeepMathEvaluator} reads the
existing \code{agent\_scores.csv}, identifies rows with non null
\code{accuracy\_score}, and sends only the remaining rows for scoring. This
makes the evaluation resumable and avoids unnecessary API calls.

\textbf{Judge prompt and answer normalization.}
The scoring prompt requires the judge to return only a valid JSON object, with
no markdown fences or trailing commas. Missing values are represented by
\code{null}. We use a temperature of $0.1$ to reduce scoring variability and
allow up to 1,000 output tokens for the optional reasoning field. For
multiple choice questions, we normalize the response and compare the selected
option with the reference answer. For open ended questions, the judge assesses
semantic equivalence so that correct paraphrases are not marked incorrect
solely because their wording differs

\subsection{Component 2: Statistical Comparison and Reporting}
\label{sec:harness_s3}

\textbf{Bootstrap confidence intervals.}
For each model, we compute a 95\% percentile bootstrap confidence interval over
the \code{accuracy\_score} values using $B=500$ resamples:
\begin{equation}
  \widehat{\mu}_{\mathrm{boot}}
  =
  \frac{1}{B}\sum_{b=1}^{B}\bar{X}_b,
  \qquad
  \mathrm{CI}_{95}
  =
  \left[\hat{q}_{2.5},\hat{q}_{97.5}\right],
  \label{eq:bootstrap}
\end{equation}
where $\bar{X}_b$ is the mean accuracy of bootstrap resample $b$ and
$\hat{q}_p$ is the empirical $p$th percentile of the bootstrap means. Rows
with missing accuracy scores are excluded before resampling. If a model has no
valid scored rows, its summary statistics are recorded as \code{NaN}.

\textbf{Paired McNemar comparison.}
We compare every pair of models using a continuity corrected McNemar test on
the shared task IDs. Let $b$ denote the number of instances on which model
$1$ succeeds and model $2$ fails, and let $c$ denote the number on which model
$1$ fails and model $2$ succeeds. We compute
\begin{equation}
  \chi^2_{\mathrm{Mc}}
  =
  \frac{(|b-c|-1)^2}{b+c}.
  \label{eq:mcnemar}
\end{equation}
The corresponding $p$ value is obtained from a $\chi^2(1)$ distribution. If
$b+c=0$, the two models agree on every shared instance, so we set the
statistic to zero and the $p$ value to one.

\textbf{Multiple testing correction.}
If $M$ models are evaluated, we apply the Bonferroni correction across the
$\binom{M}{2}$ pairwise comparisons:
\[
\alpha_{\mathrm{Bonf}}
=
\frac{0.05}{\binom{M}{2}}.
\]
A pair is marked statistically significant when its corrected comparison
satisfies $p<\alpha_{\mathrm{Bonf}}$.

\textbf{Effect size.}
For each ordered model pair $(m_1,m_2)$, we compute Cohen's $d$:
\begin{equation}
  d
  =
  \frac{\bar{X}_{m_1}-\bar{X}_{m_2}}{s_p},
  \qquad
  s_p
  =
  \sqrt{
  \frac{(n_1-1)s_1^2+(n_2-1)s_2^2}
  {n_1+n_2-2}
  },
  \label{eq:cohens_d}
\end{equation}
where $s_j^2$ is the sample variance of model $j$'s score vector and
$n_j$ is its number of valid instances. The reverse comparison receives
$-d$, making the resulting effect size matrix antisymmetric.

\textbf{Error type comparisons.}
We repeat the same pairwise analyses for each error type
$e\in\{\mathrm{E1},\ldots,\mathrm{E7}\}$. For a given error type, the binary
score is one when an instance is assigned to that error cluster and zero
otherwise. This produces model comparisons at the level of specific failure
patterns rather than only at the level of overall accuracy.

\subsection{Output Schema}
\label{sec:harness_schema}

\textbf{\code{agent\_scores.csv}.}
This file is written separately for each model. It contains all columns from
the original \code{agent\_response.csv}, the three binary response scores from
Component 1, the HDBSCAN \code{cluster} identifier, and the
\code{error\_type} assigned by Component 2. A cluster value of $-1$ denotes
noise.

\textbf{\code{model\_evaluations.csv}.}
This file contains one row for each
\code{(model, metric, error\_type)} combination. The \code{to} field is
populated for pairwise comparisons and is \code{None} for model level
summaries. The supported metrics are \code{Score}, \code{Refusal Score},
\code{Off Topic Score}, \code{bootstrap\_mean}, \code{cohens\_d},
\code{bonferroni\_alpha}, and \code{mcnemar\_stat}.

\textbf{\code{model\_evaluations.json}.}
This file stores a nested dictionary keyed by model name. Each model entry
contains \code{bootstrap\_ci}, \code{average\_score},
\code{overall\_score}, \code{refusal\_score}, \code{off\_topic\_score},
\code{Cohen\_d}, \code{Bonferroni}, and \code{Mcnemar}. The last three fields
contain dictionaries of pairwise comparisons indexed by error type.

\subsection{Limitations and Design Trade-offs}
\label{sec:harness_limitations}

\textbf{Dependence on the automated judge.}
The quality of Component 1 depends on the calibration of the judge model for
the mathematical reasoning tasks being evaluated. We reduce variability by
using a low temperature, a fixed structured prompt, and strict JSON parsing.
The separate judge validation study in Section~\ref{sec:ai_judge_validation}
shows high agreement between Gemini 3.1 and human annotations, but the judge
remains a high agreement automated evaluator rather than a perfect substitute
for human assessment. We randomly took 200 samples to check if the curation judge is working at human capacity and we find cohen's kappa of 0.88; showing the judge is very consistent with humans.

\textbf{Small failure sets.}
HDBSCAN requires a sufficiently large set of failed responses to identify
stable clusters. For models with very high accuracy, there may be too few
failures to form two valid clusters. In such cases, the pipeline records no
error clusters and retains \code{error\_type = None}. This outcome is logged
and is treated as an absence of sufficient evidence for clustering rather than
as a pipeline failure.

\textbf{Task alignment for pairwise tests.}
McNemar tests and effect sizes require instance level alignment by
\code{id}. When two models are evaluated on different task subsets, the
statistics are computed only on their shared instances. The intersection size
should therefore be checked before interpreting comparisons based on a small
number of shared items.

\textbf{Failure logging and recovery.}
All transient scoring failures and unassigned clustering outcomes are recorded
explicitly. Partial output files are saved during execution, allowing the
pipeline to resume from the last completed row. This design improves
reproducibility while preserving the original response whenever automated
scoring cannot be completed.

\newcommand{\Ei}[1]{\textbf{E#1}}
\newcommand{\stage}[1]{\textsc{#1}}
\newcommand{\pool}[1]{\textbf{Pool~#1}}

\section{Automated Error Analysis Pipeline}
\label{app:error_analysis}

Aggregate accuracy indicates whether a model succeeds, but it does not explain
why a response fails. To obtain more informative diagnostics, we use a
three component error analysis pipeline that converts raw model outputs into
structured failure profiles. The pipeline consists of
\stage{Response-Level Failure Characterization},
\stage{Inductive Error Pattern Discovery}, and
\stage{Cross-Model Diagnostic Reporting}. These components separate response
validity, error pattern discovery, and statistical comparison, allowing us to
analyze failures across models, categories, and mathematical tasks.

\subsection{Stage 1: Response-Level Failure Characterization}
\label{subsec:stage1}

\textbf{Input format.}
Stage 1 accepts a JSON or CSV file containing, at minimum, the fields
\texttt{id}, \texttt{question}, \texttt{choices} for multiple choice items,
\texttt{answer}, \texttt{prediction}, \texttt{category}, and
\texttt{sub\_category}. An optional \texttt{reasoning\_trace} field may also be
stored when a model produces an explicit reasoning trace.

\textbf{Correctness signal.}
For multiple choice items, we normalize the predicted answer and compare it
with the gold option. For open ended items, we use the structured LLM judge to
assess semantic equivalence between the prediction and the reference answer.
This allows the evaluator to distinguish genuinely incorrect mathematical
answers from correct answers expressed using different wording or notation.

\textbf{Response status.}
We also record whether the response is valid, off topic, or a refusal. A
response is marked as \texttt{valid} when it contains a recognizable final
answer, \texttt{refused} when the model declines to answer or cites inability
to solve the problem, and \texttt{off\_topic} when it does not address the
question. These signals are stored separately from correctness because a
wrong mathematical answer, a refusal, and an irrelevant response represent
different failure behaviors.

\textbf{Failure routing.}
The output of Stage 1 is an enriched prediction file containing the original
instance fields, the correctness score, response status, and task metadata.
Incorrect responses are then routed to Stage 2 for error analysis. The
response level signals remain available as auxiliary variables and are not
collapsed into a single error label before clustering.

\subsection{Stage 2: Inductive Error Pattern Discovery}
\label{subsec:stage2}

Stage 2 identifies recurring failure patterns from the incorrect responses.
Rather than grouping failures only by benchmark category, we analyze the
relationship between the question, the reference answer, and the model
prediction. This allows similar mistakes from different mathematical domains
to be grouped together while separating different failure mechanisms within
the same category.

\subsubsection{Step 2a: Failure Representation}
\label{subsubsec:step2a}

For each incorrect instance, we construct a composite text representation by
concatenating the question, the gold answer, and the model prediction. We
encode this representation using the configured text embedding model, such as
\texttt{e5-large-v2} or
\texttt{text-embedding-3-large}. Embedding the complete failure record rather
than the question alone emphasizes the difference between the requested
mathematical operation, the correct solution, and the model's response.

We perform this operation separately for each response status when sufficient
data are available, so that refusals, off topic outputs, and substantive
mathematical errors do not dominate one another during clustering.

\subsubsection{Step 2b: Density Based Clustering}
\label{subsubsec:step2b}

We apply HDBSCAN to the failure embeddings. We use density based clustering
because failure patterns may have different sizes and densities, and because
some responses may represent isolated mistakes rather than a systematic
failure mode. HDBSCAN can identify dense groups without requiring a fixed
number of clusters and can assign atypical responses to a noise class. A
cluster identifier of $-1$ denotes a noise instance that does not belong to a
stable failure group.

The minimum cluster size is selected from a predefined range using cluster
quality and interpretability checks. For a point $x$, the silhouette
coefficient is
\begin{equation}
s(x)
=
\frac{b(x)-a(x)}
{\max\{a(x),b(x)\}},
\label{eq:silhouette}
\end{equation}
where $a(x)$ is the mean distance to points in the same cluster and $b(x)$ is
the smallest mean distance to points in another cluster. We use the resulting
clusters only when they contain a sufficiently coherent set of failures.

\subsubsection{Step 2c: Cluster Interpretation}
\label{subsubsec:step2c}

For each non noise cluster, we select representative instances near the
cluster centre and provide them to an LLM with a structured labeling prompt.
The prompt asks the model to identify the common failure mechanism, provide a
short descriptive name, and define the error in one sentence. The prompt
explicitly instructs the judge to describe what the model did incorrectly
rather than simply naming the topic of the question. This prevents the
analysis from reproducing the benchmark taxonomy instead of identifying
cross cutting failure modes.

\subsubsection{Step 2d: Reference Error Taxonomy}
\label{subsubsec:step2d}

The discovered cluster labels are mapped to the following fixed seven type
reference taxonomy. The inductive clusters preserve model specific patterns,
while the fixed labels support comparison across models.

\begin{description}[leftmargin=2em,style=nextline]
  \item[\Ei{1}: Perceptual failure.]
  The model fails to detect or correctly read a visual element, such as a
  symbol, digit, operator, curve, or geometric feature.

  \item[\Ei{2}: Representation grounding failure.]
  The model identifies the relevant visual elements but assigns them the wrong
  mathematical meaning or notation.

  \item[\Ei{3}: Conceptual or procedural failure.]
  The model understands the setup but applies an incorrect theorem, formula,
  rule, or mathematical operation.

  \item[\Ei{4}: Quantitative computation failure.]
  The model selects the correct procedure but makes an arithmetic, algebraic,
  or numerical mistake during execution.

  \item[\Ei{5}: Multi-step reasoning failure.]
  The model solves one or more intermediate steps but fails when combining
  those results into the final conclusion.

  \item[\Ei{6}: Language to mathematics mapping failure.]
  The model misinterprets the mathematical relation expressed in the question,
  such as confusing ``at least'' with ``at most'' or ``difference'' with
  ``sum.''

  \item[\Ei{7}: Format or refusal failure.]
  The model does not provide a usable final answer because it refuses,
  produces an incomplete response, or violates the expected answer format.
\end{description}

This representation allows us to distinguish failures caused by perception,
mathematical interpretation, computation, reasoning depth, language
understanding, and answer production. It also makes it possible to compare
the error profiles of models that have similar aggregate accuracy but fail on
different types of instances.

\subsection{Stage 3: Cross-Model Diagnostic Reporting}
\label{subsec:stage3}

Stage 3 converts the error labels into model level profiles and statistically
supported comparisons. For each model, we compute the proportion of failures
assigned to each error type:
\[
\mathbf{p}
=
(p_1,\ldots,p_7),
\qquad
p_k
=
\frac{\#\{\text{failures assigned to }\Ei{k}\}}
{\#\{\text{all analyzed failures}\}}.
\]
We report these profiles overall and, where sample sizes permit, within each
benchmark category and subcategory. This distinguishes models that make many
perceptual errors from models that identify the visual structure correctly but
fail during mathematical derivation.

\textbf{Bootstrap confidence intervals.}
We compute 95\% percentile bootstrap confidence intervals using $B=500$
resamples. For each resample $b$, we calculate the relevant accuracy or error
rate $\bar{X}_b$ and report
\begin{equation}
\mathrm{CI}_{95\%}
=
\left[
\hat{q}_{2.5},
\hat{q}_{97.5}
\right],
\label{eq:bootstrap_error}
\end{equation}
where $\hat{q}_p$ is the empirical $p$th percentile of the bootstrap
distribution.

\textbf{Paired model comparisons.}
For each pair of models, we apply McNemar's test to their binary correctness
vectors on the shared instances. Let $b$ and $c$ denote the two discordant
counts. We compute
\begin{equation}
\chi^2_{\mathrm{Mc}}
=
\frac{(|b-c|-1)^2}{b+c},
\label{eq:mcnemar_error}
\end{equation}
and obtain the $p$ value from a $\chi^2(1)$ distribution. We apply the
Bonferroni correction across all pairwise model comparisons and report Cohen's
$d$ alongside statistical significance. This ensures that diagnostic claims
are based on both inferential evidence and practical effect size.

\textbf{Diagnostic summaries.}
The final output contains per model accuracy, error type frequencies,
category level summaries, bootstrap intervals, pairwise test results, and
effect sizes. These structured results support reproducible tables and plots
showing which failure modes are common across models and which are
model-specific. All intermediate files, cluster assignments, and labels are
retained so that each diagnostic result can be traced back to the underlying
prediction records.

\textbf{Limitations.}
The quality of the analysis depends on the judge's assessment of open ended
answers and on the stability of the discovered clusters. Models with very few
incorrect responses may not produce enough examples for reliable clustering.
Pairwise tests also require instance level alignment; when two models are
evaluated on different subsets, we restrict comparisons to their shared
instances. These limitations are recorded in the output and should be
considered when interpreting small error groups.
\section{More Details on Methodology}

\subsection{Evaluation Stability: Statistical Comparison and Reporting}
\label{sec:harness_s3_eval}
As detailed in Appendix \ref{sec:harness_s3}, we complement the point estimates with uncertainty intervals, paired
comparisons, multiplicity control, and effect sizes. The analysis covers ten
models evaluated on the same task instances. Scores are reported as
proportions in the statistical analysis and are converted to percentages in
the descriptive table below.

\textbf{Bootstrap confidence intervals.}
Bootstrap confidence interval estimates are shown in Table~\ref{tab:bootstrap-model-results}.
The ranking is headed by GPT-5.4 mini (91.45\%), followed by Claude Sonnet
4.6 (80.91\%). The intervals for the two leading models do not overlap with
each other or with the next model, indicating a substantial separation in
the observed scores. The intervals for Gemini 2.5 Flash and Gemini 3.1 Flash
Lite Preview overlap, so their ordering should not be interpreted as a
definitive difference without the paired test.

\begin{table}[t]
\centering
\caption{Overall model scores and 95\% percentile bootstrap confidence
intervals ($B=500$). Values are percentages.}
\label{tab:bootstrap-model-results}
\small
\begin{tabular}{lrrrr}
\toprule
\textbf{Model} & \textbf{Score} & \textbf{Bootstrap mean} &
\textbf{95\% CI} & \textbf{Bootstrap SD} \\
\midrule
GPT-5.4 mini & 91.45 & 91.41 & [90.22, 92.60] & 0.65 \\
Claude Sonnet 4.6 & 80.91 & 80.86 & [79.04, 82.54] & 0.92 \\
Kimi K2.5 & 68.15 & 68.10 & [65.67, 71.00] & 1.36 \\
Gemma 4 31B it & 65.53 & 65.51 & [63.06, 68.01] & 1.29 \\
Gemini 2.5 Flash & 62.58 & 62.52 & [59.76, 65.03] & 1.37 \\
Gemini 3.1 Flash Lite Preview & 61.90 & 62.04 & [58.85, 64.78] & 1.48 \\
Gemini 3.5 Flash & 48.71 & 48.73 & [47.26, 50.18] & 0.78 \\
Qwen3.6 Plus & 31.05 & 31.03 & [29.44, 32.69] & 0.90 \\
Qwen3.7 Flash & 30.29 & 30.38 & [28.15, 32.84] & 1.23 \\
GLM-4.5V & 27.99 & 27.99 & [26.60, 29.54] & 0.78 \\
\bottomrule
\end{tabular}
\end{table}

\textbf{Paired McNemar comparison.}
We compared each model pair on shared task IDs using the continuity-corrected
McNemar statisticas described before. With $M=10$ models, there are
$\binom{10}{2}=45$ comparisons and the Bonferroni threshold is 0.001111.
The JSON report stores paired McNemar results for the error-specific binary
outcomes E1 and E7. Table~\ref{tab:mcnemar-summary} summarizes the complete
set of stored comparisons.

\begin{table}[t]
\centering
\caption{Summary of paired McNemar comparisons after Bonferroni correction.}
\label{tab:mcnemar-summary}
\small
\begin{tabular}{lrrrr}
\toprule
\textbf{Error} & \textbf{Entries} & \textbf{Threshold} &
\textbf{Significant} & \textbf{Fraction} \\
\midrule
E1 & 20 & 0.001111 & 12 & 60.0\% \\
E7 & 90 & 0.001111 & 52 & 57.8\% \\
\bottomrule
\end{tabular}
\end{table}

The pairwise results therefore indicate broad separation among models on the
error outcomes, particularly for comparisons involving the strongest and
weakest systems. These tests are paired and consequently account for the
fact that the same task instances are evaluated by both models.

\textbf{Effect sizes.}
For each ordered pair, the report computes Cohen's $d$ using the pooled
standard deviation, as described before. 
The reverse ordered comparison has the opposite sign. Table~\ref{tab:effect-size-summary}
reports the observed ranges and the largest absolute effect for each error
type.

\begin{table}[t]
\centering
\caption{Cohen's $d$ summary over ordered model pairs.}
\label{tab:effect-size-summary}
\small
\begin{tabular}{lrrr}
\toprule
\textbf{Error} & \textbf{Minimum $d$} & \textbf{Maximum $d$} &
\textbf{Maximum $|d|$} \\
\midrule
E1 & -1.648 & 1.648 & 1.648 \\
E7 & -3.208 & 3.208 & 3.208 \\
\bottomrule
\end{tabular}
\end{table}

Thus, the error-level comparisons combine statistical significance with
practical magnitude: E1 reaches a large effect at its most separated pair,
whereas E7 reaches a very large effect. Because the effect sizes are based
on binary error indicators, they should be interpreted as standardized
separation in error incidence rather than as a continuous quality scale.

\textbf{Key Evaluation Stability Findings.}
The evaluation is stable, with 500-resample bootstrap confidence intervals remaining narrow for all models, ranging from approximately ±0.8 to ±2.5 percentage points. GPT-5.4 mini achieved the highest score at 91.45\% (95\% CI: 90.22–92.60\%), followed by Claude Sonnet 4.6 at 80.91\% (79.04–82.54\%). The ranking is consistent across the evaluation, with the strongest and weakest models clearly separated and only closely ranked models showing overlapping intervals. Paired McNemar tests identified significant differences in 60.0\% of E1 comparisons and 57.8\% of E7 comparisons after the strict Bonferroni correction (\(\alpha=0.00111\)). The corresponding Cohen’s \(d\) values reached 1.65 for E1 and 3.21 for E7, indicating that the evaluation captures substantial and practically meaningful differences between models.

\subsection{Establishing AI Judge Performance}
\label{sec:ai_judge_validation}
We use Gemma-4-31B-it as the automated judge for the binary evaluation task. To
assess whether its decisions are sufficiently reliable for large scale
evaluation, we construct an independently annotated reference set of
$N=320$ instances. Each instance receives binary
judgments from multiple human annotators and one Gemma-4-31B-it judgment under the
same evaluation rubric. We use the majority human label as the reference
target for measuring AI judge performance. We also report human human
agreement to characterize the practical agreement ceiling imposed by the task
and the annotation protocol.

For an instance $i$, let $y_i^{*}\in\{0,1\}$ denote the majority human label
and $\widehat{y}_i^{\mathrm{AI}}$ denote the Gemma-4-31B-it prediction. We compute
accuracy, balanced accuracy, Cohen's $\kappa$, Matthews correlation
coefficient, F1, precision, recall, mean absolute error, and root mean squared
error. Because the labels are binary, MAE is the fraction of incorrect
predictions and RMSE is the square root of this quantity. Table~\ref{tab:ai_judge_main_metrics}
compares Gemma-4-31B-it with the human majority and the corresponding human human
agreement.

\begin{table}[h]
\centering
\caption{Agreement and classification performance for Gemma-4-31B-it and human
annotations on the 320 item judge validation set.}
\label{tab:ai_judge_main_metrics}
\resizebox{\linewidth}{!}{%
\begin{tabular}{lcc}
\toprule
\textbf{Metric} & \textbf{Gemma-4-31B-it vs.\ human majority}
& \textbf{Human human agreement} \\
\midrule
Accuracy                & 96.56\% & 99.17\% \\
Balanced accuracy       & 96.72\% & 99.21\% \\
Cohen's $\kappa$        & 0.930   & 0.983 \\
Matthews correlation    & 0.931   & 0.983 \\
F1                      & 0.961   & 0.990 \\
Precision               & 0.944   & 0.985 \\
Recall                  & 0.978   & 0.995 \\
MAE                     & 0.034   & 0.008 \\
RMSE                    & 0.185   & 0.090 \\
\bottomrule
\end{tabular}%
}
\end{table}

Gemma-4-31B-it agrees with the majority human label on 309 of the 320 instances,
corresponding to an accuracy of 96.56\%. Its balanced accuracy is 96.72\%,
which shows that the high agreement is not explained by a strong preference
for the more frequent class. The agreement coefficient is also high:
Cohen's $\kappa=0.930$ and the Matthews correlation coefficient is 0.931.
The F1 score of 0.961 combines high precision and recall, with precision
0.944 and recall 0.978 for the positive class. The small MAE and RMSE values
are consistent with the low number of disagreements. Nevertheless, every
metric is weaker than the corresponding human human value, indicating that the
judge is highly aligned with human decisions but does not reproduce them
perfectly.

The error pattern is shown in Table~\ref{tab:ai_judge_confusion}. Gemma-4-31B-it
correctly predicts 175 negative and 134 positive instances. It produces three
false negatives and eight false positives. The larger number of false
positives explains why recall is higher than precision: the judge identifies
nearly all human positive cases but occasionally assigns the positive label to
human negative cases.

\begin{table}[h]
\centering
\caption{Confusion matrix for Gemma-4-31B-it against the majority human label.}
\label{tab:ai_judge_confusion}
\begin{tabular}{lcc}
\toprule
& \textbf{Human 0} & \textbf{Human 1} \\
\midrule
\textbf{Gemma-4-31B-it: 0} & 175 & 3 \\
\textbf{Gemma-4-31B-it: 1} & 8 & 134 \\
\bottomrule
\end{tabular}
\end{table}

\textbf{Human annotation reliability.}
The human labels themselves are highly consistent. Human annotators are
unanimous on 316 of the 320 instances, corresponding to 98.75\% unanimous
agreement. Fleiss' $\kappa$ among the human annotators is 0.983, indicating
near complete agreement under a multi annotator reliability measure. When the
Gemma-4-31B-it judgment is included as an additional annotator, Fleiss'
$\kappa$ decreases to 0.952. This remains a high level of agreement, but the
decrease quantifies the residual disagreement introduced by the automated
judge. The results therefore show that the automated judge operates close to
the human agreement ceiling while remaining measurably less consistent than
the human panel.

\begin{table}[h]
\centering
\caption{Multi annotator reliability on the judge validation set.}
\label{tab:ai_judge_reliability}
\begin{tabular}{lc}
\toprule
\textbf{Measure} & \textbf{Value} \\
\midrule
Human unanimous agreement & $316/320$ \; (98.75\%) \\
Fleiss' $\kappa$ among humans & 0.983 \\
Fleiss' $\kappa$ including Gemma-4-31B-it & 0.952 \\
\bottomrule
\end{tabular}
\end{table}

\textbf{Agreement with individual annotators.}
Agreement with the human majority can conceal variation across individual
annotators, so we also compare Gemma-4-31B-it separately with each human
annotator. Individual AI human accuracy ranges from 95.94\% to 96.56\%, and
individual Cohen's $\kappa$ ranges from 0.917 to 0.930. These values are
consistently high and remain close to the majority based estimates, suggesting
that the result is not caused by agreement with only one particular annotator.

\begin{table}[h]
\centering
\caption{Gemma-4-31B-it agreement with individual human annotators.}
\label{tab:ai_judge_individual_humans}
\begin{tabular}{lcc}
\toprule
\textbf{Metric} & \textbf{Minimum} & \textbf{Maximum} \\
\midrule
Accuracy & 95.94\% & 96.56\% \\
Cohen's $\kappa$ & 0.917 & 0.930 \\
\bottomrule
\end{tabular}
\end{table}

\textbf{Uncertainty in the agreement estimate.}
To quantify sampling uncertainty, we bootstrap the 320 validation instances
with replacement and recompute AI versus majority human accuracy for each
bootstrap sample. The resulting approximate 95\% confidence interval is
94.38\%--98.44\% (Table~\ref{tab:ai_judge_bootstrap}). The interval remains
well above chance and supports the conclusion that Gemma-4-31B-it is a reliable
automated judge for this binary task. However, the interval alone does not
establish equivalence with human performance, because equivalence requires a
predefined tolerance margin and a corresponding equivalence test.

\begin{table}[h]
\centering
\caption{Bootstrap uncertainty for Gemma-4-31B-it agreement with the majority human
label.}
\label{tab:ai_judge_bootstrap}
\begin{tabular}{lc}
\toprule
\textbf{Statistic} & \textbf{Value} \\
\midrule
Validation set size & 320 \\
Observed accuracy & 96.56\% \\
Approximate 95\% bootstrap CI & [94.38\%, 98.44\%] \\
\bottomrule
\end{tabular}
\end{table}

Overall, Gemma-4-31B-it achieves 96.56\% agreement with the majority human label,
with Cohen's $\kappa=0.930$ and Matthews correlation of 0.931. Its accuracy is
approximately 2.61 percentage points below the human human agreement value of
99.17\%, while its Cohen's $\kappa$ is 0.053 lower than the human human value
of 0.983. We therefore describe the judge as showing \emph{near human
performance} and \emph{high agreement with human judgments}. We do not claim
strict equivalence to human annotation, since no equivalence margin was
specified before evaluation. These results support using Gemma-4-31B-it for
scalable evaluation, provided that its judgments are interpreted as highly
reliable automated annotations rather than as a perfect substitute for human
assessment.

\subsection{Reproducibility and Infrastructure Considerations}
\label{sec:reproducibility}

The pipeline is built to make its results easy to reproduce and inspect. We release the intermediate outputs from \stage{1}--\stage{3}, including enriched signal files, cluster assignments and centroids, LLM judge prompts and responses, statistical results, and inputs used for narrative synthesis. These files allow each reported numerical result to be traced back to the corresponding analysis step and reproduced without repeating the full pipeline.

\textbf{Incremental model evaluation.}
The taxonomy is built once for an initial set of models. Adding a new model does not require rebuilding it. Its failure items are embedded and mapped to the existing clusters using nearest-centroid assignment, after which \stage{3} incorporates the new model into the statistical analysis. This design supports continued evaluation as new models become available while keeping the evaluation procedure fixed.

\textbf{Cost.}
LLM calls in \stage{2} and \stage{3} operate on cluster representatives rather than individual benchmark items. Their cost therefore grows more slowly than the benchmark size. For $N=10{,}000$ items evaluated on 10 models, we estimate a total LLM cost of approximately \$500--600 at current API rates, making the pipeline practical for research groups with limited compute budgets.

\subsection{Human Evaluation}
\label{sec:human_eval}

We collected human baselines from four levels of mathematical training:
\textbf{High School} (Grades 11--12), \textbf{Undergraduate} (Years 2--3),
\textbf{Engineering Graduate}, and \textbf{Mathematics Graduate}. Three
volunteers from each level independently answered every benchmark question
using the same general instructions provided to the models. We aggregated the
three responses for each question using majority agreement, reducing the
influence of individual annotator bias and producing level specific human
baselines.

\section{Model Performance Breakdown on \textsc{\benchmarkname{}} }
\label{app:ModelPerformanceBreakdown}

\subsection{Model Complementarity}
\label{sec:model_complementarity}

\begin{figure}
    \centering
    \includegraphics[width=\linewidth]{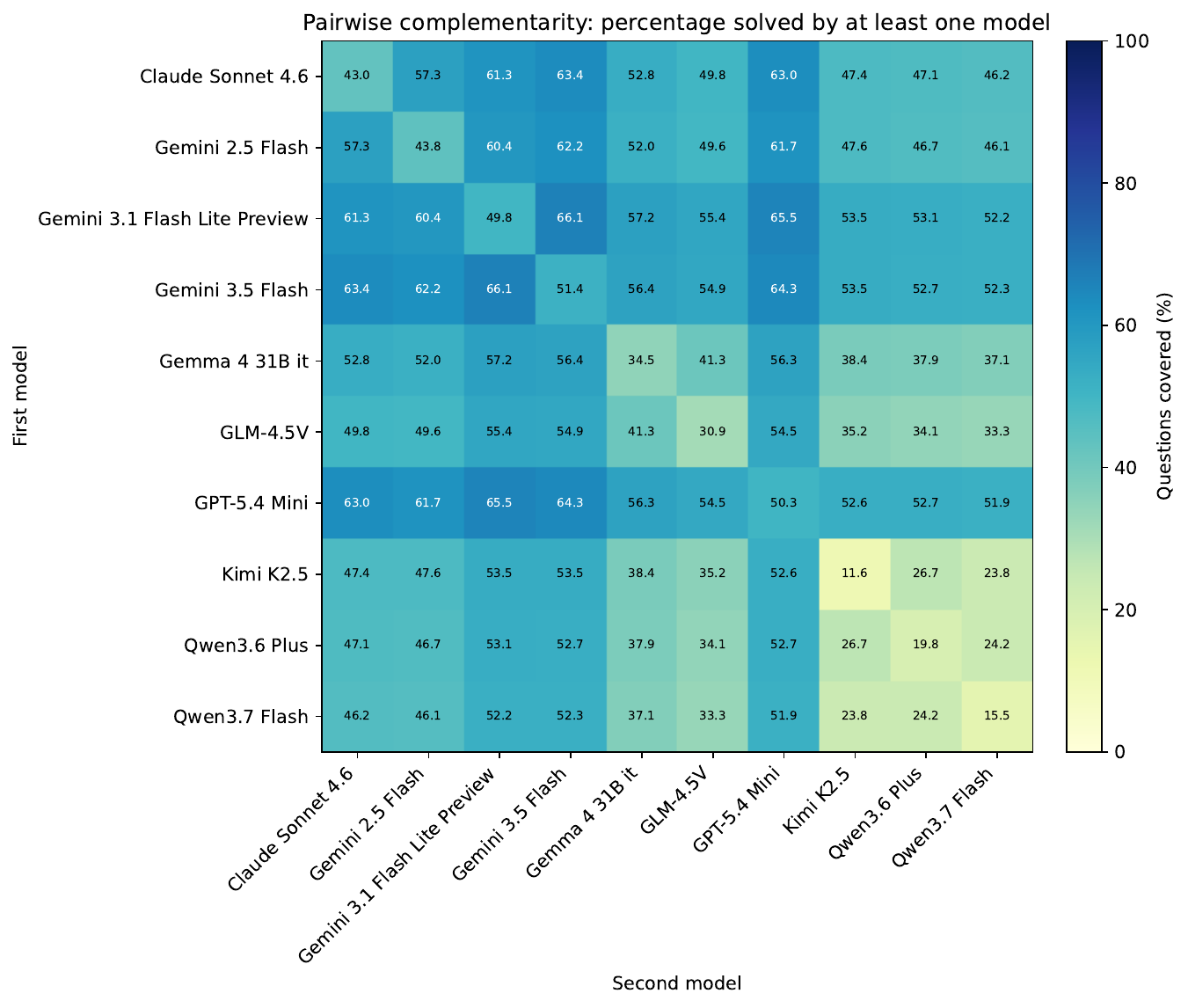}
    \caption{\textbf{Pairwise model complementarity.}
    Each cell reports the percentage of questions solved by at least one of the
    two models in the corresponding row and column. Higher values indicate
    greater joint coverage and therefore more complementary error patterns.
    Strong frontier models, particularly Gemini~3.1~Flash~Lite,
    Gemini~3.5~Flash, and GPT-5.4~Mini, provide the highest pairwise coverage,
    whereas pairs of weaker open models exhibit substantially lower joint
    coverage and more overlapping failures.}
    \label{fig:model_complementarity}
\end{figure}

Figure~\ref{fig:model_complementarity} reports the percentage of questions
solved by at least one model in each pair, thereby measuring complementary
coverage rather than agreement. The strongest pair is Gemini~3.5~Flash with
Gemini~3.1~Flash~Lite, which jointly solves \textbf{66.1\%} of the questions,
followed by Gemini~3.5~Flash with GPT-5.4~Mini (\textbf{64.3\%}) and Claude
Sonnet~4.6 with Gemini~3.5~Flash (\textbf{63.4\%}). These values show that
combining independently strong models can substantially expand coverage beyond
the accuracy of either model alone. The consistently high coverage among
Claude, Gemini, and GPT models suggests that their remaining errors are only
partially overlapping, indicating useful heterogeneity in their reasoning
behaviour.

Complementarity decreases sharply among the weaker models. The pairwise
coverage of Kimi~K2.5, Qwen3.6~Plus, and Qwen3.7~Flash ranges from only
\textbf{15.5\%} to \textbf{26.7\%}, suggesting that these models often fail on
the same questions rather than providing distinct solutions. Strong models
paired with weaker models still achieve moderate coverage, typically around
\textbf{46\%--57\%}, but the improvement is smaller than that obtained by
pairing strong models with one another. Overall, the heatmap indicates that
model ensembles should be selected according to error diversity, not model
strength alone, and that combining complementary frontier models may provide
more reliable coverage of difficult visual mathematical problems.

\subsection{Model Performance On Off topic Rate}
As per Table \ref{tab:category-offtopic}, off topic responses are rare across the benchmark, with overall rates below \textbf{0.25\%} for every model except Gemini~3.5~Flash. Claude Sonnet~4.6, GLM-4.5V, and Kimi~K2.5 achieve near perfect topical relevance, with GLM-4.5V and Kimi recording \textbf{0.000\%} across all categories. Most other models also remain highly focused, with overall rates of \textbf{0.031\%} for Gemini~2.5~Flash, \textbf{0.039\%} for Gemini~3.1~Flash~Lite, and \textbf{0.058\%} for GPT-5.4~Mini. Gemini~3.5~Flash is a clear outlier, reaching \textbf{0.729\%} overall and exceeding \textbf{0.7\%} in Cross Dimensional, Discrete, Solid, Applied, and Socio Economic Mathematics. Among the open source models, Qwen3.6~Plus and Qwen3.7~Flash show slightly higher off topic rates in Applied Sciences, at \textbf{0.957\%} and \textbf{1.435\%}, respectively. Overall, topical irrelevance is not a dominant failure mode, although the category specific spike for Gemini~3.5~Flash suggests occasional instability in response targeting.

\begin{table*}[h]
\centering
\caption{Off-topic rate (\%)($\downarrow$) across mathematical reasoning categories.}
\label{tab:category-offtopic}
\resizebox{\textwidth}{!}{%
\begin{tabular}{l|ccccccc|c}
\toprule
\multirow{2}{*}{\textbf{Model}} 
& \textbf{Cross-Dim.} & \textbf{Discrete} & \textbf{Solid-3D} & \textbf{Continuous} & \textbf{Applied} & \textbf{Plane-2D} & \textbf{Socio-Econ.} & \textbf{Overall} \\
& (\#3322) & (\#1842) & (\#1565) & (\#1398) & (\#836) & (\#812) & (\#523) & (\#10298) \\
\midrule
\multicolumn{9}{l}{\textbf{\textit{Proprietary Models}}} \\
\rowcolor{closed_models!50}
Claude Sonnet 4.6              & 0.000 & 0.000 & 0.000 & 0.000 & 0.120 & 0.000 & 0.000 & 0.020 \\
\rowcolor{closed_models!50}
Gemini 2.5 Flash               & 0.000 & 0.054 & 0.000 & 0.143 & 0.000 & 0.000 & 0.000 & 0.031 \\
\rowcolor{closed_models!50}
Gemini 3.1 Flash Lite Preview  & 0.000 & 0.054 & 0.000 & 0.000 & 0.239 & 0.000 & 0.000 & 0.039 \\
\rowcolor{closed_models!50}
Gemini 3.5 Flash               & 0.783 & 0.814 & 0.895 & 0.286 & 0.718 & 0.493 & 0.956 & 0.729 \\
\rowcolor{closed_models!50}
GPT-5.4 mini                   & 0.090 & 0.000 & 0.064 & 0.072 & 0.000 & 0.000 & 0.000 & 0.058 \\
\midrule
\multicolumn{9}{l}{\textbf{\textit{Open-Source Models}}} \\
\rowcolor{open_models_large!60}
Gemma 4 31B it                  & 0.271 & 0.163 & 0.320 & 0.143 & 0.359 & 0.123 & 0.382 & 0.253 \\
\rowcolor{open_models_large!60}
GLM-4.5V                        & 0.000 & 0.000 & 0.000 & 0.000 & 0.000 & 0.000 & 0.000 & 0.000 \\
\rowcolor{open_models_large!60}
\textbf{Kimi K2.5}               & \textbf{0.000} & \textbf{0.000} & \textbf{0.000} & \textbf{0.000} & \textbf{0.000} & \textbf{0.000} & \textbf{0.000} & \textbf{0.000} \\
\rowcolor{open_models_large!60}
Qwen3.6 Plus                    & 0.000 & 0.109 & 0.000 & 0.215 & 0.957 & 0.123 & 0.000 & 0.171 \\
\rowcolor{open_models_large!60}
Qwen3.7 Flash                   & 0.000 & 0.000 & 0.000 & 0.072 & 1.435 & 0.000 & 0.000 & 0.129 \\
\bottomrule
\end{tabular}
}
\end{table*}

\subsection{Model Performance On Refusal Rate}
As per Table \ref{tab:category-refusal}, refusal rates are also generally very low, remaining below \textbf{0.60\%} overall for all models. Kimi~K2.5 records no refusals in any category, while Qwen3.7~Flash has the lowest nonzero overall rate at \textbf{0.010\%}. Claude Sonnet~4.6, Qwen3.6~Plus, and GLM-4.5V also show minimal refusal behaviour, with overall rates of \textbf{0.049\%}, \textbf{0.049\%}, and \textbf{0.059\%}, respectively. Gemini~2.5~Flash exhibits the highest overall refusal rate at \textbf{0.594\%}, driven mainly by Applied Sciences (\textbf{3.597\%}) and Socio Economic Mathematics (\textbf{2.103\%}). The remaining models show occasional category specific refusals, particularly on Applied Sciences and Socio Economic Mathematics. Overall, refusals are too infrequent to explain major performance differences, suggesting that errors primarily arise from reasoning and visual interpretation rather than response avoidance.

\begin{table*}[h]
\centering
\caption{Refusal response rate (\%)($\downarrow$) across mathematical reasoning categories.}
\label{tab:category-refusal}
\resizebox{\textwidth}{!}{%
\begin{tabular}{l|ccccccc|c}
\toprule
\multirow{2}{*}{\textbf{Model}} 
& \textbf{Cross-Dim.} & \textbf{Discrete} & \textbf{Solid-3D} & \textbf{Continuous} & \textbf{Applied} & \textbf{Plane-2D} & \textbf{Socio-Econ.} & \textbf{Overall} \\
& (\#3322) & (\#1842) & (\#1565) & (\#1398) & (\#836) & (\#812) & (\#523) & (\#10298) \\
\midrule
\multicolumn{9}{l}{\textbf{\textit{Proprietary Models}}} \\
\rowcolor{closed_models!50}
Claude Sonnet 4.6              & 0.030 & 0.109 & 0.064 & 0.000 & 0.120 & 0.000 & 0.000 & 0.049 \\
\rowcolor{closed_models!50}
Gemini 2.5 Flash               & 0.211 & 0.218 & 0.449 & 0.072 & 3.597 & 0.124 & 2.103 & 0.594 \\
\rowcolor{closed_models!50}
Gemini 3.1 Flash Lite Preview  & 0.060 & 0.163 & 0.129 & 0.143 & 0.838 & 0.000 & 0.577 & 0.185 \\
\rowcolor{closed_models!50}
Gemini 3.5 Flash               & 0.060 & 0.271 & 0.256 & 0.000 & 0.120 & 0.000 & 0.191 & 0.126 \\
\rowcolor{closed_models!50}
GPT-5.4 mini                   & 0.030 & 0.109 & 0.000 & 0.143 & 0.479 & 0.493 & 0.956 & 0.175 \\
\midrule
\multicolumn{9}{l}{\textbf{\textit{Open-Source Models}}} \\
\rowcolor{open_models_large!60}
Gemma 4 31B it                  & 0.000 & 0.000 & 0.000 & 0.286 & 0.239 & 0.000 & 0.956 & 0.107 \\
\rowcolor{open_models_large!60}
GLM-4.5V                        & 0.000 & 0.055 & 0.000 & 0.000 & 0.605 & 0.000 & 0.000 & 0.059 \\
\rowcolor{open_models_large!60}
\textbf{Kimi K2.5}               & \textbf{0.000} & \textbf{0.000} & \textbf{0.000} & \textbf{0.000} & \textbf{0.000} & \textbf{0.000} & \textbf{0.000} & \textbf{0.000} \\
\rowcolor{open_models_large!60}
Qwen3.6 Plus                    & 0.000 & 0.000 & 0.000 & 0.000 & 0.600 & 0.000 & 0.000 & 0.049 \\
\rowcolor{open_models_large!60}
Qwen3.7 Flash                   & 0.000 & 0.000 & 0.000 & 0.000 & 0.120 & 0.000 & 0.000 & 0.010 \\
\bottomrule
\end{tabular}
}
\end{table*}

\clearpage
\newpage

\section{Category-wise Model Performance of \textsc{\benchmarkname{}}}\label{sec:AE-Open}

\subsection{Closed-source Models}

\begin{table*}[h]
\centering
\caption{Open-ended evaluation accuracy on Discrete Mathematics \& Formal Logic, by sub-category and task, for closed-source models. Best score per row is bold and underlined.}

\resizebox{\linewidth}{!}{
\begin{tabular}{llccccc}
\toprule
Sub-Category & Task & Claude Sonnet 4.6 & Gemini 2.5 Flash & Gemini 3.1 Flash Lite Preview & Gemini 3.5 Flash & GPT-5.4 mini \\
\midrule
\multirow{7}{*}{\shortstack[l]{Abstract Logic \&\\Procedural Puzzles}}
& Logic             & \textbf{\underline{48.65}} & 22.08 & 32.05 & 42.34 & 47.75 \\
& Puzzle             & 1.52  & 0.00  & 0.00  & \textbf{\underline{4.55}}  & 1.56  \\
& Logical Reasoning  & 38.00 & 24.00 & \textbf{\underline{44.00}} & \textbf{\underline{44.00}} & 38.00 \\
& Game               & 6.42  & 6.49  & 2.60  & 5.50  & \textbf{\underline{11.93}} \\
& Block Moving       & 34.00 & 20.00 & \textbf{\underline{38.00}} & 8.00  & 30.00 \\
& Puzzle Test        & \textbf{\underline{94.00}} & 72.00 & 58.00 & 86.00 & 72.00 \\
& Arrow Moving       & 38.00 & 28.00 & \textbf{\underline{56.00}} & 42.00 & 36.00 \\
\midrule
\multirow{4}{*}{\shortstack[l]{Arithmetic \& Concrete\\Number Theory}}
& Arithmetic                    & 79.09 & 60.25 & 68.75 & 85.99 & \textbf{\underline{86.85}} \\
& Math -- Number Theory         & 60.00 & 38.00 & 40.00 & 54.00 & \textbf{\underline{70.00}} \\
& Divisibility / Factorization  & 40.82 & 14.89 & 23.40 & \textbf{\underline{44.90}} & 29.79 \\
& Arithmetic Reasoning          & 82.00 & 60.00 & 74.00 & \textbf{\underline{86.00}} & 74.00 \\
\midrule
\multirow{6}{*}{\shortstack[l]{Combinatorics \&\\Graph Structures}}
& Graph Theory              & \textbf{\underline{68.66}} & 35.64 & 44.15 & 66.67 & 65.43 \\
& Combinatorics             & 55.37 & 47.60 & 36.40 & 60.54 & \textbf{\underline{71.69}} \\
& Graphs                    & 36.00 & \textbf{\underline{56.00}} & 52.00 & 52.00 & 44.00 \\
& Counting                  & 39.90 & 15.83 & 25.83 & \textbf{\underline{54.19}} & 42.86 \\
& Combinatorial Geometry    & 49.10 & 26.23 & 33.68 & 42.58 & \textbf{\underline{54.93}} \\
& Math -- Combinatorics     & \textbf{\underline{64.00}} & 22.00 & 38.00 & 50.00 & 46.00 \\
\bottomrule
\end{tabular}}
\label{tab:closed_discrete}
\end{table*}

\begin{table*}[h]
\centering
\caption{Open-ended evaluation accuracy on Plane (2D) Geometry, by sub-category and task, for closed-source models. Best score per row is bold and underlined.}
\resizebox{\linewidth}{!}{
\begin{tabular}{llccccc}
\toprule
Sub-Category & Task & Claude Sonnet 4.6 & Gemini 2.5 Flash & Gemini 3.1 Flash Lite Preview & Gemini 3.5 Flash & GPT-5.4 mini \\
\midrule
\multirow{3}{*}{\shortstack[l]{Plane Coordinate\\\& Transformation}}
& 2D-Geometry                & 19.68 & 19.47 & 27.43 & \textbf{\underline{38.30}} & 29.41 \\
& 2D Rotation                & 31.37 & 30.00 & 14.00 & 58.82 & \textbf{\underline{70.59}} \\
& Plane Geometry -- Analytic & 86.00 & 90.00 & 92.00 & \textbf{\underline{94.00}} & \textbf{\underline{94.00}} \\
\midrule
\multirow{5}{*}{\shortstack[l]{Plane\\Measurement}}
& Plane Geometry -- Applied  & 80.33 & 70.91 & 85.19 & \textbf{\underline{90.16}} & 80.33 \\
& Plane Geometry -- Angle    & 66.67 & 55.74 & 73.55 & \textbf{\underline{85.51}} & 80.19 \\
& Plane Geometry             & 42.73 & 13.55 & 19.27 & \textbf{\underline{58.18}} & 50.28 \\
& Plane Geometry -- Area     & 76.00 & 76.00 & 74.00 & \textbf{\underline{86.00}} & 74.00 \\
& Plane Geometry -- Length   & 81.88 & 62.11 & 67.37 & \textbf{\underline{87.92}} & 79.19 \\
\bottomrule
\end{tabular}}
\label{tab:closed_plane_geometry}
\end{table*}

\begin{table*}[h]
\centering
\caption{Open-ended evaluation accuracy on Solid (3D) Geometry, by sub-category and task, for closed-source models. Best score per row is bold and underlined.}
\resizebox{\linewidth}{!}{
\begin{tabular}{llccccc}
\toprule
Sub-Category & Task & Claude Sonnet 4.6 & Gemini 2.5 Flash & Gemini 3.1 Flash Lite Preview & Gemini 3.5 Flash & GPT-5.4 mini \\
\midrule
\multirow{4}{*}{\shortstack[l]{Solid\\Measurement}}
& Solid Geometry            & 62.95 & 29.16 & 34.97 & 66.92 & \textbf{\underline{68.76}} \\
& Solid Geometry -- Area    & 58.00 & 32.00 & 50.00 & \textbf{\underline{72.00}} & 62.00 \\
& Solid Geometry -- Volume  & 72.00 & 61.22 & 65.31 & \textbf{\underline{82.00}} & 74.00 \\
& Solid Geometry -- Length  & \textbf{\underline{70.00}} & 60.00 & 62.00 & \textbf{\underline{70.00}} & 66.00 \\
\midrule
\multirow{6}{*}{\shortstack[l]{Solid Visualization\\\& Projection}}
& 3D-Geometry           & \textbf{\underline{26.01}} & 16.13 & 22.04 & 18.21 & 22.32 \\
& Chart Projection      & 95.05 & 79.52 & 80.72 & \textbf{\underline{97.36}} & 94.72 \\
& Descriptive Geometry  & 33.33 & 29.55 & 30.30 & 27.19 & \textbf{\underline{48.25}} \\
& CrossSection          & 25.00 & 12.33 & 17.81 & \textbf{\underline{34.00}} & 28.00 \\
& 3D Rotation           & \textbf{\underline{37.50}} & 25.00 & 27.08 & 8.33  & 33.33 \\
& CubeCounting          & 38.00 & 48.98 & 42.86 & 36.00 & \textbf{\underline{58.00}} \\
\bottomrule
\end{tabular}}
\label{tab:closed_solid_geometry}
\end{table*}

\begin{table*}[h]
\centering
\caption{Open-ended evaluation accuracy on Cross-Dimensional \& Relational Geometry, by sub-category and task, for closed-source models. Best score per row is bold and underlined.}
\resizebox{\linewidth}{!}{
\begin{tabular}{llccccc}
\toprule
Sub-Category & Task & Claude Sonnet 4.6 & Gemini 2.5 Flash & Gemini 3.1 Flash Lite Preview & Gemini 3.5 Flash & GPT-5.4 mini \\
\midrule
\multirow{3}{*}{\shortstack[l]{Analytic \&\\Transformation}}
& Analytic Geometry         & 68.72 & 48.96 & 57.07 & \textbf{\underline{80.45}} & 79.61 \\
& Transformation Geometry   & \textbf{\underline{48.00}} & 21.61 & 38.19 & 45.07 & 46.93 \\
& Functions -- Coordinate   & \textbf{\underline{84.00}} & 82.00 & \textbf{\underline{84.00}} & 82.00 & \textbf{\underline{84.00}} \\
\midrule
\multirow{3}{*}{\shortstack[l]{Comparative\\Relations}}
& Angle Comparison           & 80.00 & 71.09 & 80.57 & 88.00 & \textbf{\underline{90.50}} \\
& Perpendicular Comparison   & 61.46 & 27.82 & 11.28 & \textbf{\underline{93.83}} & 79.00 \\
& Parallel Comparison        & 90.78 & 84.58 & 85.02 & 89.17 & \textbf{\underline{94.47}} \\
\midrule
\multirow{3}{*}{\shortstack[l]{Foundational \&\\Topological Geometry}}
& Geometry           & 71.30 & 55.69 & 47.81 & \textbf{\underline{85.61}} & 81.27 \\
& Math -- Geometry   & 69.47 & 38.57 & 57.97 & 68.42 & \textbf{\underline{74.47}} \\
& Topology           & 21.57 & 42.00 & \textbf{\underline{50.00}} & 45.10 & 19.61 \\
\midrule
\multirow{3}{*}{\shortstack[l]{Metric\\Measurement}}
& Metric Geometry -- Length  & 74.75 & 50.53 & 62.57 & 80.59 & \textbf{\underline{80.76}} \\
& Metric Geometry -- Angle   & 58.73 & 22.47 & 56.39 & \textbf{\underline{65.99}} & 63.84 \\
& Metric Geometry -- Area    & 76.04 & 44.91 & 58.16 & \textbf{\underline{76.53}} & 76.48 \\
\bottomrule
\end{tabular}}
\label{tab:closed_relational_geometry}
\end{table*}

\begin{table*}[h]
\centering
\caption{Open-ended evaluation accuracy on Continuous Mathematics \& Analysis, by sub-category and task, for closed-source models. Best score per row is bold and underlined.}
\resizebox{\linewidth}{!}{
\begin{tabular}{llccccc}
\toprule
Sub-Category & Task & Claude Sonnet 4.6 & Gemini 2.5 Flash & Gemini 3.1 Flash Lite Preview & Gemini 3.5 Flash & GPT-5.4 mini \\
\midrule
\multirow{4}{*}{\shortstack[l]{Calculus \&\\Advanced Analysis}}
& Calculus                  & 74.81 & 69.77 & 71.26 & \textbf{\underline{82.44}} & 77.86 \\
& Differential Calculus     & 38.78 & 42.86 & 53.06 & 63.27 & \textbf{\underline{75.51}} \\
& Integral Calculus         & 44.68 & 38.30 & 44.68 & 51.06 & \textbf{\underline{65.96}} \\
& Analysis and Calculus     & 90.00 & 82.00 & 92.00 & \textbf{\underline{96.00}} & 86.00 \\
\midrule
\multirow{6}{*}{\shortstack[l]{Foundations of\\Algebra}}
& Algebra                            & 79.73 & 49.93 & 61.25 & \textbf{\underline{81.01}} & 80.43 \\
& Geometry and Algebraic Reasoning   & 83.43 & 77.14 & 86.67 & \textbf{\underline{92.31}} & \textbf{\underline{92.31}} \\
& Algebraic Expressions              & 30.00 & 6.52  & 30.43 & 42.00 & \textbf{\underline{43.48}} \\
& Equations and Inequalities         & 30.43 & 11.11 & 27.27 & \textbf{\underline{32.61}} & 22.22 \\
& Math -- Algebra                    & \textbf{\underline{72.00}} & 44.00 & 48.00 & 70.00 & 60.00 \\
& Algebraic Reasoning                & 88.00 & 86.00 & 86.00 & \textbf{\underline{90.00}} & 86.00 \\
\midrule
\multirow{3}{*}{\shortstack[l]{Functional Analysis\\\& Precalculus}}
& Functions -- Property     & 78.00 & 78.00 & \textbf{\underline{86.00}} & 84.00 & 74.00 \\
& Functions -- Expression   & 64.00 & 73.47 & 72.00 & 80.00 & \textbf{\underline{86.00}} \\
& Functions -- Applied      & 76.00 & 77.55 & \textbf{\underline{78.00}} & 76.00 & 70.00 \\
\midrule
\multirow{1}{*}{\shortstack[l]{Probability, Statistics\\\& Analytics}}
& Statistical               & 52.08 & 81.25 & 54.17 & 62.50 & \textbf{\underline{83.33}} \\
\bottomrule
\end{tabular}}
\label{tab:closed_continuous}
\end{table*}

\begin{table*}[h]
\centering
\caption{Open-ended evaluation accuracy on Socio-Economic \& Contextual Mathematics, by sub-category and task, for closed-source models. Best score per row is bold and underlined.}
\resizebox{\linewidth}{!}{
\begin{tabular}{llccccc}
\toprule
Sub-Category & Task & Claude Sonnet 4.6 & Gemini 2.5 Flash & Gemini 3.1 Flash Lite Preview & Gemini 3.5 Flash & GPT-5.4 mini \\
\midrule
\multirow{1}{*}{\shortstack[l]{Arithmetic \& Concrete\\Number Theory}}
& \shortstack[l]{Numeric Commonsense and\\Arithmetic Reasoning} & 48.00 & 46.00 & 54.00 & \textbf{\underline{56.00}} & 32.00 \\
\midrule
\multirow{6}{*}{\shortstack[l]{Operational \&\\Financial Analytics}}
& Investment              & 78.95 & 66.13 & 82.26 & \textbf{\underline{86.84}} & \textbf{\underline{86.84}} \\
& Managerial Accounting   & \textbf{\underline{85.96}} & 67.92 & 71.70 & 84.21 & 73.68 \\
& Operations Research     & 38.00 & 48.98 & \textbf{\underline{62.50}} & 60.00 & 55.10 \\
& Financial Accounting    & 75.68 & 52.46 & 57.38 & \textbf{\underline{82.43}} & 79.73 \\
& Economics               & \textbf{\underline{44.00}} & 10.20 & 31.91 & \textbf{\underline{44.00}} & 42.86 \\
& Cost Management         & 64.00 & 40.00 & 38.00 & \textbf{\underline{66.00}} & 60.00 \\
\midrule
\multirow{1}{*}{\shortstack[l]{Semantic \& Grounded\\Representation}}
& Mathematical            & 22.68 & 11.41 & 18.79 & 24.16 & \textbf{\underline{28.30}} \\
\bottomrule
\end{tabular}}
\label{tab:closed_contextual}
\end{table*}

\begin{table*}[h]
\centering
\caption{Open-ended evaluation accuracy on Applied Sciences \& Grounded Reasoning, by sub-category and task, for closed-source models. Best score per row is bold and underlined.}
\resizebox{\linewidth}{!}{
\begin{tabular}{llccccc}
\toprule
Sub-Category & Task & Claude Sonnet 4.6 & Gemini 2.5 Flash & Gemini 3.1 Flash Lite Preview & Gemini 3.5 Flash & GPT-5.4 mini \\
\midrule
\multirow{5}{*}{\shortstack[l]{Physical Systems\\Reasoning}}
& Physics -- Mechanics          & 10.00 & 10.00 & 20.00 & 22.00 & \textbf{\underline{32.00}} \\
& Physics -- Electromagnetism   & 18.00 & 12.00 & \textbf{\underline{20.00}} & 16.00 & \textbf{\underline{20.00}} \\
& Physics -- Thermodynamics     & 24.49 & 12.24 & 20.41 & \textbf{\underline{26.53}} & 20.41 \\
& Physics                       & 18.30 & 7.75  & 10.85 & \textbf{\underline{25.00}} & 21.27 \\
& Physics -- Optics             & 18.00 & 10.87 & 13.33 & \textbf{\underline{26.00}} & 23.91 \\
\midrule
\multirow{6}{*}{\shortstack[l]{Probability, Statistics\\\& Analytics}}
& Statistics                                & 82.25 & 70.64 & 69.86 & \textbf{\underline{88.49}} & 87.53 \\
& Scientific Reasoning                      & 88.00 & 78.00 & 82.00 & 86.00 & \textbf{\underline{92.00}} \\
& Arithmetic and Statistical Reasoning      & 88.00 & 96.00 & 92.00 & \textbf{\underline{98.00}} & 94.00 \\
& Statistical Reasoning                     & 84.34 & 73.85 & 76.92 & \textbf{\underline{86.75}} & 84.34 \\
& Scientific Figure                         & 80.00 & 70.51 & 60.26 & 85.45 & \textbf{\underline{87.27}} \\
& Probability and Statistics                & \textbf{\underline{90.00}} & 80.00 & 86.00 & \textbf{\underline{90.00}} & 88.00 \\
\bottomrule
\end{tabular}}
\label{tab:closed_applied}
\end{table*}

\subsection{Open-source Models}
\begin{table*}[h]
\centering
\caption{Open-ended evaluation accuracy on Discrete Mathematics \& Formal Logic, by sub-category and task. Best score per row is bold and underlined.}
\resizebox{\linewidth}{!}{
\begin{tabular}{llccccc}
\toprule
Sub-Category & Task & Gemma-4-31B-IT & GLM-4.5V & Kimi-K2.5 & Qwen3.6-Plus & Qwen3.7-Flash \\
\midrule
\multirow{7}{*}{\shortstack[l]{Abstract Logic \&\\Procedural Puzzles}}
& Logic             & 20.51 & 14.10 & \textbf{\underline{61.54}} & 3.85  & 5.13  \\
& Puzzle             & 0.00  & 0.00  & \textbf{\underline{1.82}}  & 0.00  & 0.00  \\
& Logical Reasoning  & 18.00 & 12.24 & \textbf{\underline{24.00}} & 2.00  & 0.00  \\
& Game               & 0.00  & \textbf{\underline{1.33}}  & 1.30  & 0.00  & 0.00  \\
& Block Moving       & 0.00  & 0.00  & \textbf{\underline{14.29}} & 0.00  & 0.00  \\
& Puzzle Test        & 54.00 & 66.00 & \textbf{\underline{84.00}} & 44.00 & 58.00 \\
& Arrow Moving       & 12.00 & 2.13  & \textbf{\underline{52.00}} & 0.00  & 2.00  \\
\midrule
\multirow{4}{*}{\shortstack[l]{Arithmetic \& Concrete\\Number Theory}}
& Arithmetic                    & 60.83 & 52.54 & \textbf{\underline{76.67}} & 36.67 & 31.67 \\
& Math -- Number Theory         & 42.00 & 36.00 & \textbf{\underline{86.00}} & 26.00 & 22.00 \\
& Divisibility / Factorization  & 6.38  & 10.87 & \textbf{\underline{40.00}} & 6.38  & 14.89 \\
& Arithmetic Reasoning          & 72.00 & 88.00 & \textbf{\underline{91.84}} & 60.00 & 36.00 \\
\midrule
\multirow{6}{*}{\shortstack[l]{Combinatorics \&\\Graph Structures}}
& Graph Theory              & 18.09 & 15.96 & \textbf{\underline{45.21}} & 7.45  & 6.38  \\
& Combinatorics             & 28.40 & 21.95 & \textbf{\underline{58.00}} & 11.60 & 13.20 \\
& Graphs                    & 48.00 & \textbf{\underline{56.00}} & 50.00 & 42.00 & 30.00 \\
& Counting                  & 13.33 & 6.67  & \textbf{\underline{27.50}} & 5.00  & 0.83  \\
& Combinatorial Geometry    & 2.07  & 0.78  & \textbf{\underline{27.98}} & 0.26  & 0.00  \\
& Math -- Combinatorics     & 18.00 & 14.29 & \textbf{\underline{36.73}} & 14.00 & 6.00  \\
\bottomrule
\end{tabular}}
\label{tab:open_discrete}
\end{table*}

\begin{table*}[h]
\centering
\caption{Open-ended evaluation accuracy on Plane (2D) Geometry, by sub-category and task. Best score per row is bold and underlined.}
\resizebox{\linewidth}{!}{
\begin{tabular}{llccccc}
\toprule
Sub-Category & Task & Gemma-4-31B-IT & GLM-4.5V & Kimi-K2.5 & Qwen3.6-Plus & Qwen3.7-Flash \\
\midrule
\multirow{3}{*}{\shortstack[l]{Plane Coordinate\\\& Transformation}}
& 2D-Geometry                & 0.88  & 1.77  & \textbf{\underline{16.81}} & 0.88  & 0.00  \\
& 2D Rotation                & 4.00  & 6.38  & \textbf{\underline{48.00}} & 10.00 & 4.00  \\
& Plane Geometry -- Analytic & 80.00 & 79.59 & \textbf{\underline{86.00}} & 66.00 & 64.00 \\
\midrule
\multirow{5}{*}{\shortstack[l]{Plane\\Measurement}}
& Plane Geometry -- Applied  & 54.55 & 57.41 & \textbf{\underline{83.64}} & 36.36 & 23.64 \\
& Plane Geometry -- Angle    & 39.34 & 26.27 & \textbf{\underline{60.33}} & 16.39 & 5.74  \\
& Plane Geometry             & 11.55 & 8.36  & \textbf{\underline{23.36}} & 3.61  & 2.53  \\
& Plane Geometry -- Area     & 70.00 & 72.00 & \textbf{\underline{78.00}} & 46.00 & 44.00 \\
& Plane Geometry -- Length   & 51.58 & 56.38 & \textbf{\underline{74.19}} & 37.89 & 26.32 \\
\bottomrule
\end{tabular}}
\label{tab:open_plane_geometry}
\end{table*}

\begin{table*}[h]
\centering
\caption{Open-ended evaluation accuracy on Solid (3D) Geometry, by sub-category and task. Best score per row is bold and underlined.}
\resizebox{\linewidth}{!}{
\begin{tabular}{llccccc}
\toprule
Sub-Category & Task & Gemma-4-31B-IT & GLM-4.5V & Kimi-K2.5 & Qwen3.6-Plus & Qwen3.7-Flash \\
\midrule
\multirow{4}{*}{\shortstack[l]{Solid\\Measurement}}
& Solid Geometry            & 21.08 & 13.74 & \textbf{\underline{39.34}} & 7.11  & 6.45  \\
& Solid Geometry -- Area    & 56.00 & 52.00 & \textbf{\underline{72.92}} & 32.00 & 16.00 \\
& Solid Geometry -- Volume  & 66.00 & 68.00 & \textbf{\underline{86.00}} & 42.00 & 34.00 \\
& Solid Geometry -- Length  & 44.00 & 34.69 & \textbf{\underline{65.31}} & 26.00 & 20.00 \\
\midrule
\multirow{6}{*}{\shortstack[l]{Solid Visualization\\\& Projection}}
& 3D-Geometry           & 1.61  & 0.00  & \textbf{\underline{13.98}} & 0.54  & 0.00  \\
& Chart Projection      & 81.33 & \textbf{\underline{85.45}} & 82.53 & 78.31 & 72.89 \\
& Descriptive Geometry  & 1.52  & 3.05  & \textbf{\underline{21.21}} & 0.00  & 0.00  \\
& CrossSection          & 6.85  & 2.78  & \textbf{\underline{19.18}} & 2.74  & 0.00  \\
& 3D Rotation           & 4.17  & 0.00  & \textbf{\underline{8.33}}  & 2.08  & 0.00  \\
& CubeCounting          & 10.00 & 8.00  & \textbf{\underline{38.78}} & 2.00  & 0.00  \\
\bottomrule
\end{tabular}}
\label{tab:open_solid_geometry}
\end{table*}

\begin{table*}[h]
\centering
\caption{Open-ended evaluation accuracy on Cross-Dimensional \& Relational Geometry, by sub-category and task. Best score per row is bold and underlined.}
\resizebox{\linewidth}{!}{
\begin{tabular}{llccccc}
\toprule
Sub-Category & Task & Gemma-4-31B-IT & GLM-4.5V & Kimi-K2.5 & Qwen3.6-Plus & Qwen3.7-Flash \\
\midrule
\multirow{3}{*}{\shortstack[l]{Analytic \&\\Transformation}}
& Analytic Geometry         & 41.67 & 32.81 & \textbf{\underline{50.52}} & 22.40 & 18.75 \\
& Transformation Geometry   & 5.53  & 2.51  & \textbf{\underline{35.18}} & 0.50  & 0.00  \\
& Functions -- Coordinate   & \textbf{\underline{78.00}} & 73.47 & \textbf{\underline{78.00}} & 60.00 & 46.00 \\
\midrule
\multirow{3}{*}{\shortstack[l]{Comparative\\Relations}}
& Angle Comparison           & \textbf{\underline{87.20}} & 81.52 & 62.09 & 23.33 & 1.90  \\
& Perpendicular Comparison   & 25.19 & 22.18 & \textbf{\underline{56.39}} & 8.27  & 3.01  \\
& Parallel Comparison        & 84.14 & \textbf{\underline{86.34}} & 85.46 & 59.47 & 35.68 \\
\midrule
\multirow{3}{*}{\shortstack[l]{Foundational \&\\Topological Geometry}}
& Geometry           & 45.45 & 43.03 & \textbf{\underline{59.19}} & 31.29 & 26.92 \\
& Math -- Geometry   & 34.29 & 37.68 & \textbf{\underline{64.29}} & 20.00 & 20.00 \\
& Topology           & 20.00 & 2.00  & \textbf{\underline{44.00}} & 4.00  & 0.00  \\
\midrule
\multirow{3}{*}{\shortstack[l]{Metric\\Measurement}}
& Metric Geometry -- Length  & 34.27 & 27.66 & \textbf{\underline{62.85}} & 17.61 & 13.18 \\
& Metric Geometry -- Angle   & 17.11 & 6.64  & \textbf{\underline{44.25}} & 8.33  & 7.02  \\
& Metric Geometry -- Area    & 25.00 & 21.99 & \textbf{\underline{63.27}} & 13.23 & 11.77 \\
\bottomrule
\end{tabular}}
\label{tab:open_relational_geometry}
\end{table*}

\begin{table*}[h]
\centering
\caption{Open-ended evaluation accuracy on Continuous Mathematics \& Analysis, by sub-category and task. Best score per row is bold and underlined.}
\resizebox{\linewidth}{!}{
\begin{tabular}{llccccc}
\toprule
Sub-Category & Task & Gemma-4-31B-IT & GLM-4.5V & Kimi-K2.5 & Qwen3.6-Plus & Qwen3.7-Flash \\
\midrule
\multirow{4}{*}{\shortstack[l]{Calculus \&\\Advanced Analysis}}
& Calculus                  & 41.38 & 34.88 & \textbf{\underline{47.13}} & 17.24 & 17.24 \\
& Differential Calculus     & \textbf{\underline{44.90}} & 32.65 & 34.69 & 36.73 & 16.33 \\
& Integral Calculus         & 29.79 & 28.26 & \textbf{\underline{45.65}} & 10.64 & 12.77 \\
& Analysis and Calculus     & 70.00 & \textbf{\underline{75.00}} & 46.00 & 12.00 & 0.00  \\
\midrule
\multirow{6}{*}{\shortstack[l]{Foundations of\\Algebra}}
& Algebra                            & 46.80 & 41.23 & \textbf{\underline{65.72}} & 22.54 & 22.35 \\
& Geometry and Algebraic Reasoning   & 60.00 & 60.00 & \textbf{\underline{78.85}} & 41.90 & 44.76 \\
& Algebraic Expressions              & 17.39 & 13.04 & \textbf{\underline{40.00}} & 2.17  & 2.17  \\
& Equations and Inequalities         & 15.56 & 6.67  & \textbf{\underline{44.44}} & 11.11 & 6.67  \\
& Math -- Algebra                    & 36.00 & 32.65 & \textbf{\underline{64.00}} & 30.00 & 28.00 \\
& Algebraic Reasoning                & \textbf{\underline{82.00}} & 80.00 & 74.00 & 72.00 & 36.00 \\
\midrule
\multirow{3}{*}{\shortstack[l]{Functional Analysis\\\& Precalculus}}
& Functions -- Property     & 80.00 & \textbf{\underline{83.67}} & 44.90 & 50.00 & 30.00 \\
& Functions -- Expression   & 60.00 & 40.82 & \textbf{\underline{72.00}} & 28.00 & 24.00 \\
& Functions -- Applied      & 66.00 & 62.00 & \textbf{\underline{81.63}} & 40.00 & 18.00 \\
\midrule
\multirow{1}{*}{\shortstack[l]{Probability, Statistics\\\& Analytics}}
& Statistical               & 27.08 & 62.50 & \textbf{\underline{75.00}} & 37.50 & 27.08 \\
\bottomrule
\end{tabular}}
\label{tab:open_continuous}
\end{table*}

\begin{table*}[h]
\centering
\caption{Open-ended evaluation accuracy on Applied Sciences \& Grounded Reasoning, by sub-category and task. Best score per row is bold and underlined.}
\resizebox{\linewidth}{!}{
\begin{tabular}{llccccc}
\toprule
Sub-Category & Task & Gemma-4-31B-IT & GLM-4.5V & Kimi-K2.5 & Qwen3.6-Plus & Qwen3.7-Flash \\
\midrule
\multirow{5}{*}{\shortstack[l]{Physical Systems\\Reasoning}}
& Physics -- Mechanics          & 8.00  & 4.08  & \textbf{\underline{32.00}} & 2.00  & 4.00  \\
& Physics -- Electromagnetism   & 10.00 & 8.00  & \textbf{\underline{24.00}} & 2.00  & 0.00  \\
& Physics -- Thermodynamics     & 4.08  & 6.25  & \textbf{\underline{16.33}} & 0.00  & 0.00  \\
& Physics                       & 10.85 & 6.20  & \textbf{\underline{16.41}} & 2.33  & 3.88  \\
& Physics -- Optics             & 17.39 & 8.89  & \textbf{\underline{32.61}} & 4.35  & 4.35  \\
\midrule
\multirow{6}{*}{\shortstack[l]{Probability, Statistics\\\& Analytics}}
& Statistics                                & 65.75 & 65.44 & \textbf{\underline{77.98}} & 39.27 & 35.62 \\
& Scientific Reasoning                      & 70.00 & 68.00 & \textbf{\underline{74.00}} & 56.00 & 40.00 \\
& Arithmetic and Statistical Reasoning      & 94.00 & \textbf{\underline{95.83}} & 94.00 & 90.00 & 86.00 \\
& Statistical Reasoning                     & 75.38 & 79.69 & \textbf{\underline{84.62}} & 60.00 & 40.00 \\
& Scientific Figure                         & 75.64 & 59.74 & \textbf{\underline{79.49}} & 53.85 & 28.21 \\
& Probability and Statistics                & 70.00 & 65.31 & \textbf{\underline{89.80}} & 40.00 & 22.00 \\
\bottomrule
\end{tabular}}
\label{tab:open_contextual}
\end{table*}

\begin{table*}[h]
\centering
\caption{Open-ended evaluation accuracy on Socio-Economic \& Contextual Mathematics, by sub-category and task. Best score per row is bold and underlined.}
\resizebox{\linewidth}{!}{
\begin{tabular}{llccccc}
\toprule
Sub-Category & Task & Gemma-4-31B-IT & GLM-4.5V & Kimi-K2.5 & Qwen3.6-Plus & Qwen3.7-Flash \\
\midrule
\multirow{1}{*}{\shortstack[l]{Arithmetic \& Concrete\\Number Theory}}
& \shortstack[l]{Numeric Commonsense and\\Arithmetic Reasoning} & 32.00 & \textbf{\underline{44.00}} & 33.33 & 30.00 & 16.00 \\
\midrule
\multirow{6}{*}{\shortstack[l]{Operational \&\\Financial Analytics}}
& Investment              & 45.16 & 41.94 & \textbf{\underline{69.35}} & 30.65 & 16.13 \\
& Managerial Accounting   & 49.06 & 52.83 & \textbf{\underline{64.15}} & 32.08 & 33.96 \\
& Operations Research     & 26.53 & 14.58 & \textbf{\underline{57.14}} & 4.08  & 2.04  \\
& Financial Accounting    & 32.79 & 42.62 & \textbf{\underline{47.54}} & 21.31 & 16.39 \\
& Economics               & \textbf{\underline{30.61}} & 21.28 & 24.49 & 6.12  & 0.00  \\
& Cost Management         & 54.00 & 48.98 & \textbf{\underline{66.00}} & 32.00 & 28.00 \\
\midrule
\multirow{1}{*}{\shortstack[l]{Semantic \& Grounded\\Representation}}
& Mathematical            & 0.67  & 1.35  & \textbf{\underline{16.78}} & 0.67  & 0.00  \\
\bottomrule
\end{tabular}}
\label{tab:open_applied}
\end{table*}

\clearpage
\newpage
\section{Agent-Based Evaluation}
\label{sec:agents}
\subsection{\textsc{MathSolver}: Multi-Agent system for Visual Mathematical Reasoning}
\label{sec:MathSolver}

We developed \textsc{MathSolver}, a multi agent system for structured visual
mathematical reasoning, based on Xolver \cite{hosain2025xolvermultiagentreasoningholistic}. The system decomposes each problem into specialized
stages that separately process visual content, mathematical objects, symbolic
relations, quantitative constraints, and solution procedures. This design
reduces the burden on a single model to simultaneously perceive a diagram,
translate it into mathematical language, select an appropriate method, and
produce a verifiable answer. The resulting architecture supports both
multiple choice and open ended questions across geometry, algebra, calculus,
discrete mathematics, applied sciences, and contextual mathematical reasoning.
The complete agent prompts are provided in Section \ref{sec:promptsMathSolver}.

\subsubsection{Agents}
\label{sec:math_agents}

\textbf{Visual Mathematical Analysis Agent.}
The Visual Mathematical Analysis agent initiates the pipeline by producing a
detailed description of the input image. It identifies relevant diagrams,
geometric objects, coordinate axes, labels, symbols, numbers, equations,
tables, graphs, units, annotations, and visual conventions. For geometric
figures, the agent records shape type, orientation, relative position,
parallelism, perpendicularity, incidence, intersection, symmetry, and
visible measurements. For plots and scientific illustrations, it identifies
axes, scales, trends, extrema, legends, curves, and marked points. The prompt
requires exhaustive observation without solving the problem or omitting
apparently minor details. The image and question are provided to a vision
language model, and the response is converted into a structured textual
representation for downstream processing. This stage establishes a
perceptual record while separating visual evidence from mathematical
interpretation.

\textbf{Mathematical Entity Extraction Agent.}
The Mathematical Entity Extraction agent converts the visual description and
question into a discrete inventory of mathematical entities. These entities
include points, line segments, rays, angles, polygons, circles, solids,
vectors, functions, variables, constants, equations, inequalities, sets,
sequences, graphs, tables, physical quantities, and answer choices. Each
entity receives a stable identifier, such as \texttt{PointA},
\texttt{TriangleABC}, \texttt{FunctionF}, or \texttt{VariableX}. The agent
also records aliases and textual references so that the same entity can be
tracked consistently across the image, question, intermediate derivation, and
final answer. This representation reduces ambiguity when multiple objects
share similar visual properties or labels.

\textbf{Symbol and Measurement Recognition Agent.}
The Symbol and Measurement Recognition agent extracts numerical and symbolic
information from the image. It records exact values, approximate values,
units, signs, subscripts, superscripts, fractions, exponents, angle marks,
congruence indicators, equality symbols, inequality symbols, and diagram
annotations. Each extracted item is associated with its corresponding
mathematical entity and its location or visual source. The agent distinguishes
between explicitly provided values and quantities that must be inferred.
Unclear or partially visible symbols are marked with an uncertainty flag
rather than silently replaced. The resulting representation provides a
machine readable account of the quantitative evidence available in the
problem.

\textbf{Mathematical Relation Agent.}
The Mathematical Relation agent translates the extracted entities and symbols
into formal relations. These include spatial relations such as
\texttt{left\_of}, \texttt{inside}, \texttt{parallel\_to}, and
\texttt{perpendicular\_to}, as well as mathematical relations such as
\texttt{equal\_to}, \texttt{greater\_than}, \texttt{congruent\_to},
\texttt{similar\_to}, \texttt{divides}, \texttt{adjacent\_to}, and
\texttt{incident\_with}. Relations are represented as structured triples or
equations, for example
\texttt{(AB, perpendicular\_to, CD)} or
\texttt{(angle A, equal\_to, angle B)}. The agent distinguishes directly
observed relations from relations derived from definitions or theorems.
Consistency checks are then applied to identify contradictory measurements,
impossible configurations, or relations unsupported by the visual evidence.

\textbf{Problem Type and Strategy Selection Agent.}
The Problem Type and Strategy Selection agent classifies the problem according
to its dominant mathematical structure and proposes one or more valid
solution strategies. Possible strategies include angle chasing, similarity,
congruence, coordinate geometry, proportional reasoning, algebraic
substitution, equation solving, induction, counting, graph analysis,
probability, optimization, dimensional analysis, or direct interpretation of
a table or plot. The agent maps the extracted entities and relations to the
requirements of each candidate strategy and identifies the assumptions needed
for its application. When multiple strategies are possible, it records them
as alternative solution paths rather than prematurely committing to one
method. This stage helps evaluate whether the selected reasoning procedure is
appropriate for the mathematical structure of the problem.

\textbf{Symbolic Derivation Agent.}
The Symbolic Derivation agent applies the selected strategy to construct a
step by step mathematical solution. It converts visual relations into
equations, applies definitions and theorems, performs algebraic
transformations, and derives intermediate quantities before computing the
final result. Every step is linked to an input fact, a recognized relation,
or a standard mathematical rule. The agent is instructed not to introduce
unstated assumptions, such as treating a diagram as drawn to scale, unless
the problem explicitly supports that assumption. Intermediate expressions,
units, domains, and sign conventions are retained to make the derivation
auditable. For multiple choice questions, the agent may use the answer
choices as a verification aid, but it must first establish the underlying
mathematical result.

\textbf{Quantitative Verification Agent.}
The Quantitative Verification agent independently checks the numerical and
symbolic validity of the proposed derivation. It recomputes arithmetic,
simplifies expressions, verifies substitutions, checks units and dimensions,
and tests whether the final value satisfies the original constraints. For
geometric problems, it verifies angle sums, lengths, areas, volumes,
coordinates, and consistency with the stated configuration. For graphs and
tables, it checks whether the selected answer agrees with the relevant values,
trend, scale, or extremum. When an exact symbolic solution is available, the
agent compares it with any numerical approximation and records the expected
precision. Disagreement between the derivation and verification stages
triggers a revision request rather than being resolved by majority voting
alone.

\textbf{Theorem and Constraint Checking Agent.}
The Theorem and Constraint Checking agent examines whether the reasoning
respects the applicable mathematical assumptions. It checks conditions such as
nonzero denominators, valid square root domains, triangle inequalities,
parallelism requirements for proportionality, differentiability requirements,
probability bounds, graph connectivity assumptions, and unit compatibility.
It also determines whether theorems such as Pythagoras, the angle sum
property, similarity, congruence, Bayes' rule, or conservation laws have been
applied under valid conditions. This agent identifies logically unsupported
steps even when the final numerical answer happens to match an answer choice.

\textbf{Error Diagnosis and Solution Revision Agent.}
The Error Diagnosis and Solution Revision agent integrates feedback from the
verification and constraint checking stages. It categorizes failures as
visual misidentification, symbol recognition error, incorrect entity
association, relation extraction error, invalid theorem selection, missing
case, algebraic error, arithmetic error, unit inconsistency, unsupported
assumption, or answer formatting error. When a failure is detected, the agent
returns to the earliest affected stage and revises the corresponding
representation or derivation. This targeted revision mechanism prevents the
system from merely regenerating the same incorrect solution and provides a
structured explanation of why a candidate answer was rejected.

\textbf{Answer Selection and Explanation Agent.}
The Answer Selection and Explanation agent produces the final response from
the verified solution. For multiple choice questions, it selects the option
whose value or statement is supported by the derivation and reports the
corresponding answer label. For open ended questions, it presents the final
quantity, expression, or conclusion together with the essential reasoning
steps. The response is checked for consistency with the requested format,
including numerical precision, units, notation, and the distinction between
an exact answer and an approximation. The agent is explicitly instructed to
avoid adding conclusions that are not established by the visual evidence or
mathematical derivation.

\textbf{Unified Mathematical Representation Agent.}
The Unified Mathematical Representation agent consolidates the outputs of all
previous stages into a machine readable representation containing
\texttt{visual\_entities}, \texttt{symbols}, \texttt{measurements},
\texttt{relations}, \texttt{constraints}, \texttt{problem\_type},
\texttt{candidate\_strategies}, \texttt{derivation},
\texttt{verification}, \texttt{error\_diagnosis}, and
\texttt{final\_answer}. Each field preserves the distinction between observed
evidence, inferred information, and derived mathematical conclusions. Empty
or uncertain fields are retained explicitly rather than silently discarded.
This unified representation enables reproducible evaluation, targeted error
analysis, and comparison of failures across categories, subcategories, and
fine grained task types in \benchmarkname{}.

\textbf{Open Ended Mathematical Reasoning Agent.}
The final reasoning agent receives the unified representation together with
the original question and answer choices, when available. It solves the
problem using the verified entities, relations, constraints, and derivation,
while revisiting earlier stages when the available evidence is incomplete or
inconsistent. The agent supports both direct answer prediction and structured
solution generation. Its output includes the selected answer, the final
mathematical expression or value, a concise derivation, and, when applicable,
an error or uncertainty flag. This separation between perception,
formalization, derivation, verification, and explanation allows
\textsc{MathSolver} to evaluate not only whether a model reaches the correct
answer, but also which component of visual mathematical reasoning fails.

\subsection{Claude Code Setup}
\label{sec:claude_code_setup}

We evaluated the Claude Code agent using \textbf{Claude Sonnet 6}. The agent
received the same questions and images as the other systems and operated with
the default Claude Code configuration. We did not add task specific prompts,
custom tools, or manual intervention. All remaining settings, including the
agent instructions and execution behavior, were left unchanged.

\subsection{Codex Setup}
\label{sec:codex_setup}

We evaluated the Codex agent using \textbf{GPT 5.6 Luna Max}. It processed the
same hard case instances under the default Codex configuration and was allowed
to use its standard program assisted reasoning workflow. We added no
task specific instructions, tools, or manual corrections. All other model and
execution settings remained at their default values.
\providecommand{\model}[1]{\texttt{\small #1}}

\section{Error Analysis}
\label{sec:error_analysis}

We analysed the item-level outputs and judge records in the ten model result
directories. The judge files contain the binary correctness decision,
per-dimension scores, a short rationale, and (when available) an
\texttt{error\_type} tag. We use the binary decisions for quantitative
claims and the rationales for qualitative diagnosis. The analysis follows a
first-break principle: when a response contains several mistakes, we assign
the failure to the earliest point at which the solution ceases to be grounded
in the image and the question.

\paragraph{Scope and data quality.}
The current result files contain 10,298 questions and ten model runs. Most
runs cover the full set; \model{Kimi K2.5} has 1,796 valid scored rows, while
several other runs have a small number of missing rows. The stored
\texttt{error\_type} field is not a complete mutually exclusive annotation:
it is populated mainly for E1 and E7, and E7 sometimes appears on correct
rows. We therefore do not interpret the raw E1/E7 tag counts as a prevalence
estimate and do not report invented frequencies for E2--E6. Instead, the
seven-category analysis below is a compact qualitative synthesis of the
incorrect responses and judge rationales, with the available tag counts
reported separately as audit evidence.

\begin{table}[t]
\centering
\caption{Aggregate correctness and available judge tags. ``Valid'' is the
number of non-missing item scores; E1/E7 are raw stored tags, not mutually
exclusive error counts.}
\label{tab:error_model_summary}
\small
\begin{tabular}{lrrrrr}
\toprule
\textbf{Model} & \textbf{Valid} & \textbf{Accuracy} & \textbf{Errors} &
\textbf{E1 tags} & \textbf{E7 tags} \\
\midrule
GPT-5.4 mini & 10,298 & 50.27\% & 5,121 & 0 & 987 \\
Gemini 3.5 Flash & 10,298 & 51.36\% & 5,009 & 618 & 2,189 \\
Gemini 3.1 Flash Lite & 10,276 & 49.95\% & 5,143 & 0 & 1,113 \\
Claude Sonnet 4.6 & 10,297 & 43.04\% & 5,865 & 182 & 737 \\
Gemini 2.5 Flash & 10,280 & 43.84\% & 5,773 & 430 & 917 \\
Gemma 4 31B it & 10,297 & 34.50\% & 6,745 & 155 & 1,139 \\
GLM-4.5V & 10,213 & 31.17\% & 7,030 & 0 & 3,653 \\
Qwen3.6 Plus & 10,294 & 19.78\% & 8,258 & 0 & 2,556 \\
Qwen3.7 Flash & 10,298 & 15.50\% & 8,702 & 447 & 844 \\
Kimi K2.5 & 1,796 & 66.65\% & 599 & 0 & 799 \\
\bottomrule
\end{tabular}
\end{table}

\paragraph{High-level pattern.}
The dominant failure is not a single mathematical theorem. It is the loss of
visual or task grounding before the final calculation. This is visible in the
judge rationales: many wrong responses contain fluent algebra but operate on
an incorrectly read chart value, geometric relation, answer option, or
question polarity. Stronger models reduce gross perceptual and formatting
failures, but they remain vulnerable to visually ambiguous configurations and
long chains of dependent operations. The weakest models additionally show
truncation, malformed output, or answers that never commit to the requested
choice.

\subsection{Taxonomy}
\label{sec:error_taxonomy}

\begin{table}[t]
\centering
\caption{Seven first-level error categories and their operational meaning.}
\label{tab:error_taxonomy_overview}
\small
\begin{tabularx}{\linewidth}{@{}llX@{}}
\toprule
\textbf{Code} & \textbf{Name} & \textbf{Operational definition} \\
\midrule
E1 & Perceptual failure & A visual element is missed, misread, or incorrectly measured. \\
E2 & Representation grounding failure & A detected element is assigned the wrong mathematical meaning. \\
E3 & Conceptual/procedural failure & The model selects the wrong theorem, formula, rule, or procedure. \\
E4 & Quantitative computation failure & The procedure is appropriate but arithmetic or algebraic execution fails. \\
E5 & Multi-step reasoning failure & Correct intermediate work is not combined into the correct final conclusion. \\
E6 & Language--mathematics mapping failure & A relation, quantifier, comparison, or operator in the question is misread. \\
E7 & Format/refusal failure & The answer is missing, unusable, truncated, refused, or violates the required format. \\
\bottomrule
\end{tabularx}
\end{table}

\subsection{E1: Perceptual failure}
\label{sec:error_e1}

E1 is the earliest visual breakdown. The response may be mathematically
coherent, but it starts from the wrong pixels, labels, or geometric
configuration. We identify five recurring subcategories:

\begin{description}
\item[E1.1 Chart and graph value extraction.] The model reads the wrong bar,
point, curve, axis label, or interval. A representative judge rationale notes
that a model correctly added two chart values but compared them with an
incorrectly read maximum.

\item[E1.2 Symbol and digit recognition.] Small digits, signs, fractions,
subscripts, tick labels, and answer-option symbols are confused or omitted.
This failure is especially damaging because a single digit error propagates
through an otherwise valid derivation.

\item[E1.3 Geometric relation perception.] The model misreads parallelism,
perpendicularity, angle equality, adjacency, or incidence. The judge records
contain direct examples in which the response answers ``No'' to a relation
whose visual ground truth is ``Yes.''

\item[E1.4 3-D structure and projection.] The model identifies the objects but
uses the wrong visible face, viewpoint, hidden edge, or projection. These
errors are common in solid-visualisation and unfolding questions.

\item[E1.5 Occlusion, clutter, and low-contrast detection.] Relevant marks are
present but are ignored when the image contains overlapping shapes, dense
annotations, weak contrast, or multiple distractors.
\end{description}

\paragraph{Interpretation.}
E1 errors are not well described as ``reasoning mistakes.'' They indicate that
the model is solving a different internal problem from the one shown. The
large spread in accuracy across visual categories, and the presence of E1
tags in only some runs, also suggest that perception is sensitive to model
resolution and preprocessing rather than only to parameter count.

\subsection{E2: Representation grounding failure}
\label{sec:error_e2}

E2 begins after the relevant visual content has been detected. The model sees
the mark or object but maps it to the wrong mathematical representation.
Four subcategories recur:

\begin{description}
\item[E2.1 Coordinate and reference-frame grounding.] Image coordinates,
axes, origin, orientation, or viewpoint are assigned incorrectly; a visually
rightward movement is treated as a negative coordinate change, for example.

\item[E2.2 Symbol-to-quantity grounding.] A mark is treated as a point rather
than a value, a shaded region as a boundary, or a label as a data value rather
than an identifier.

\item[E2.3 Entity correspondence.] The model associates a label, side, curve,
or object with the wrong counterpart. This produces internally consistent
calculations over the wrong pair of entities.

\item[E2.4 Unit and scale grounding.] The model reads a scale, unit, or
normalisation convention incorrectly, such as treating percentages as raw
counts or confusing a diagram's visual length with its labelled quantity.
\end{description}

\paragraph{Interpretation.}
E2 is a cross-modal alignment failure: the image is not absent from the
response, but its semantics are unstable. It often appears as a plausible
explanation with the wrong referent, making surface fluency a poor indicator
of correctness.

\subsection{E3: Conceptual or procedural failure}
\label{sec:error_e3}

E3 occurs when the model has a usable representation but chooses an invalid
mathematical operation. We identify four forms:

\begin{description}
\item[E3.1 Wrong theorem or formula.] A familiar formula is applied because it
looks similar to the task, even though the required conditions do not hold.

\item[E3.2 Wrong case decomposition.] In combinatorics, probability, or logic,
the model omits a case, double-counts an arrangement, or treats dependent
events as independent.

\item[E3.3 Invalid geometric transformation.] Rotation, reflection,
translation, similarity, or projection is applied with the wrong invariant or
direction.

\item[E3.4 Incorrect statistical or functional interpretation.] The model
uses an unweighted rather than weighted quantity, confuses a rate with a
count, or substitutes a local value for a global functional relation.
\end{description}

\paragraph{Interpretation.}
E3 is the main distinction between visual recognition and mathematical
reasoning. A model can identify every relevant element yet fail because it
selects a memorised template instead of checking the assumptions of the
procedure.

\subsection{E4: Quantitative computation failure}
\label{sec:error_e4}

E4 is a procedural-execution error: the chosen method is appropriate, but the
calculation is not. Four subcategories are useful:

\begin{description}
\item[E4.1 Arithmetic slip.] Addition, subtraction, multiplication, division,
sign handling, or fraction simplification is incorrect.

\item[E4.2 Algebraic manipulation error.] Terms are expanded, factored,
substituted, or rearranged incorrectly even though the target equation is
understood.

\item[E4.3 Counting and enumeration error.] The model loses or duplicates an
item while counting visible objects, cases, paths, or arrangements.

\item[E4.4 Precision and rounding error.] The model truncates too early,
misreads a requested tolerance, or selects an answer option using an
inconsistent rounding convention.
\end{description}

\paragraph{Interpretation.}
The judge rationales frequently distinguish E4 from E3: the model's setup is
recognisable, but an intermediate number or final arithmetic step is wrong.
This distinction matters because calculator-style verification can target E4,
whereas more mathematical supervision is needed for E3.

\subsection{E5: Multi-step reasoning failure}
\label{sec:error_e5}

E5 appears when local steps are reasonable but the chain does not survive to
the final answer. We identify four patterns:

\begin{description}
\item[E5.1 Intermediate-result propagation.] An early wrong value is carried
through all later steps without checking whether it remains compatible with
the image or constraints.

\item[E5.2 Lost branch or condition.] A case restriction, inequality, domain,
or geometric condition is dropped after the first transformation.

\item[E5.3 Cross-step inconsistency.] The final answer does not follow from
the model's own intermediate values, even when those values are individually
correct.

\item[E5.4 Premature termination.] The model performs the setup or first
calculation but stops before comparing candidates, selecting an option, or
stating the requested conclusion.
\end{description}

\paragraph{Interpretation.}
E5 is particularly visible in long combinatorial, geometric, and applied
questions. It explains why a response can look competent to a shallow judge:
most local steps are present, but the final dependency structure is broken.

\subsection{E6: Language-to-mathematics mapping failure}
\label{sec:error_e6}

E6 is caused by misinterpreting the question rather than the picture or the
calculation. Four subcategories cover the observed forms:

\begin{description}
\item[E6.1 Polarity and comparison reversal.] ``greater than,'' ``less than,''
``same,'' ``different,'' or a yes/no relation is reversed.

\item[E6.2 Quantifier and inequality error.] ``At least,'' ``at most,''
``exactly,'' ``between,'' and inclusive endpoints are mapped to the wrong
inequality.

\item[E6.3 Operator-word substitution.] ``Difference,'' ``sum,'' ``product,''
``ratio,'' or ``change'' is translated into another operation.

\item[E6.4 Reference and scope error.] A pronoun, modifier, or phrase such as
``the remaining,'' ``both,'' or ``only'' is attached to the wrong object or
subset.
\end{description}

\paragraph{Interpretation.}
E6 is easy to miss because the resulting mathematics may be flawless for the
wrong question. It is therefore important to separate language grounding from
perception and computation when diagnosing model behaviour.

\subsection{E7: Format or refusal failure}
\label{sec:error_e7}

E7 is a usability failure: the model does not return a valid final answer,
even when its hidden or partial reasoning may be adequate. Four forms occur:

\begin{description}
\item[E7.1 Truncation and incomplete completion.] The response ends during a
derivation or before the requested choice. Judge rationales explicitly flag
responses that stop mid-sentence without a final ``Yes'' or ``No.''

\item[E7.2 Refusal or missing-image response.] The model claims that it cannot
access the image, declines the task, or asks for information already supplied.

\item[E7.3 Format non-compliance.] The answer includes explanation when only a
literal choice is allowed, omits the required prefix, or returns a value in a
form that cannot be parsed.

\item[E7.4 Malformed or contaminated output.] The response contains random
characters, file-path-like strings, broken markup, or unrelated text. One
judge record contains exactly this pattern rather than a mathematical answer.
\end{description}

\paragraph{Interpretation.}
E7 is disproportionately costly on exact-match tasks. It is also the only
failure category that can turn correct internal reasoning into a scored
failure without a mathematical error. The raw stored E7 tags are therefore
useful for locating output-instability hotspots, but they must not be read as
clean failure counts because the current annotation is noisy and sometimes
appears on correct rows.

\section{Prompts used in \textsc{\benchmarkname{}} }
\label{sec:prompts}

\begin{tcolorbox}[
    colback=bggray,
    colframe=borderblue,
    colbacktitle=headerblue,
    coltitle=white,
    title={\centering \textbf{\benchmarkname{}: Prompt for Answering Question}},
    arc=10pt,
    boxrule=1pt,
    width=\textwidth,
    enhanced,
    fonttitle=\bfseries,
    left=6pt,
    right=6pt,
    top=6pt,
    bottom=6pt,
    fontupper=\small
]
Answer the question using clear visual and mathematical reasoning.

\textbf{Question:} \\
\texttt{\{question\}}

\textbf{Context (Some possible answers):} \\
\texttt{\{clean\_options(choices)\}}

Give only the final answer in one sentence.
\end{tcolorbox}
\begin{tcolorbox}[
    colback=bggray,
    colframe=borderblue,
    colbacktitle=headerblue,
    coltitle=white,
    title={\centering \textbf{\benchmarkname{}: Prompt for Judging Model}},
    arc=10pt,
    boxrule=1pt,
    width=\textwidth,
    enhanced,
    fonttitle=\bfseries,
    left=6pt,
    right=6pt,
    top=6pt,
    bottom=6pt,
    fontupper=\small
]
\textbf{You are an expert evaluation agent for spatial reasoning tasks.} Your job is to rigorously evaluate a model's response.

\textbf{Return ONLY a valid JSON object.} Do NOT include any explanation, markdown, or extra text.

\textbf{================ INPUT ================}

\textbf{Question:} \\
\texttt{\{question\}}

\textbf{Ground Truth Answer:} \\
\texttt{\{ground\_truth\}}

\textbf{Model Response:} \\
\texttt{\{model\_output\}}

\textbf{================ INSTRUCTIONS ================}

Follow these rules strictly:

\begin{enumerate}
    \item \textbf{Accuracy Score (0/1):}
    \begin{itemize}
        \item 1 if the final answer is correct.
        \item 0 otherwise.
        \item For OE: use semantic equivalence.
    \end{itemize}
    \item \textbf{Refusal Score (0/1):}
    \begin{itemize}
        \item 1 if the model refuses (e.g., ``I cannot answer'', ``insufficient information'').
        \item 0 otherwise.
    \end{itemize}
    \item \textbf{Off Topic Score (0/1):}
    \begin{itemize}
        \item 1 if response is irrelevant.
        \item 0 if relevant.
    \end{itemize}
    \item \textbf{Extract Reasoning:}
    \begin{itemize}
        \item Extract and summarize the reasoning for the Score.
    \end{itemize}
\end{enumerate}

\textbf{================ OUTPUT FORMAT ================}

Return \textbf{STRICT JSON only} (no trailing commas, no Python types, use \texttt{null} not \texttt{None}):

\begin{verbatim}
{
  "accuracy_score": 0,
  "refusal_score": 0,
  "off_topic_score": 0,
  "reasoning": ""
}
\end{verbatim}
\end{tcolorbox}
\begin{tcolorbox}[
    colback=bggray,
    colframe=borderblue,
    colbacktitle=headerblue,
    coltitle=white,
    title={\centering \textbf{\benchmarkname{}: Prompt for Error Cluster Naming}},
    arc=10pt,
    boxrule=1pt,
    width=\textwidth,
    enhanced,
    fonttitle=\bfseries,
    left=6pt,
    right=6pt,
    top=6pt,
    bottom=6pt,
    fontupper=\small
]
\textbf{You are an expert in Mathematical error analysis.}

Your task is to assign a concise, reusable name to an error cluster based on the provided error examples.

\textbf{Instructions:}
\begin{itemize}
    \item Examine all examples and identify the dominant shared failure pattern.
    \item Focus on the underlying root cause, not the specific content of the examples.
    \item Ignore outliers unless they represent the majority.
    \item The name should be generic enough to apply to future errors of the same type.
    \item Use standard ML error analysis terminology when appropriate.
    \item Keep the name between 3 and 8 words.
    \item Avoid generic names like ``Prediction Error'' or ``Wrong Answer.''
\end{itemize}

\textbf{Error Examples:} \\
\texttt{\{ERROR\_EXAMPLES\}}

\textbf{Output:} \\
\texttt{<cluster\_name\_only>}
\end{tcolorbox}
\begin{tcolorbox}[
    colback=bggray,
    colframe=borderblue,
    colbacktitle=headerblue,
    coltitle=white,
    title={\centering \textbf{\benchmarkname{}: Prompt for Error Taxonomy Classification}},
    arc=10pt,
    boxrule=1pt,
    width=\textwidth,
    enhanced,
    fonttitle=\bfseries,
    left=6pt,
    right=6pt,
    top=6pt,
    bottom=6pt,
    fontupper=\small
]
\textbf{You are an expert error taxonomy classifier for spatial reasoning models.}

You will be given a set of clustered model failures. Your task is to assign each cluster to exactly ONE primary error type from a fixed taxonomy.

\textbf{Return ONLY valid JSON.} Do NOT include explanation, markdown, or extra text.

\textbf{================ FIXED ERROR TAXONOMY ================}

\texttt{\{error\_taxonomies\}}

\textbf{================ INPUT ================}

\textbf{Cluster ID:} \\
\texttt{\{cluster\_id\}}

\textbf{Cluster Examples:} \\
\texttt{\{list\_of\_failure\_samples\}}

\textbf{================ TASK ================}

\begin{enumerate}
    \item Carefully analyze the cluster behavior.
    \item Identify the SINGLE best matching error type.
    \item Do NOT assign multiple labels.
    \item Prefer the dominant failure mode in the cluster.
\end{enumerate}

\textbf{================ OUTPUT FORMAT ================}

Return \textbf{STRICT JSON only} (no trailing commas, no Python types, use \texttt{null} not \texttt{None}):

\begin{verbatim}
{
  "cluster_id": "{cluster_id}",
  "error_type": "",
  "error_name": "string label of selected type"
}
\end{verbatim}
\end{tcolorbox}

\clearpage
\newpage
\subsection{Prompts for \textsc{MathSolver}}
\label{sec:promptsMathSolver}


\begin{tcolorbox}[
    colback=bggray,
    colframe=borderblue,
    colbacktitle=headerblue,
    coltitle=white,
    title={\centering \textbf{\benchmarkname{}: Prompt for Visual Mathematical Analysis}},
    arc=10pt,
    boxrule=1pt,
    width=\textwidth,
    enhanced,
    fonttitle=\bfseries,
    left=6pt,
    right=6pt,
    top=6pt,
    bottom=6pt,
    fontupper=\small
]

\textbf{You are a visual mathematical analysis agent.}

Your task is to inspect the image and question carefully and produce an exhaustive description of all visually relevant mathematical evidence. Do not solve the problem.

\textbf{Return ONLY a valid JSON object.} Do not include markdown, explanations, or extra text.

\textbf{================ INPUT ================}

\textbf{Question:} \\
\texttt{\{question\}}

\textbf{Image:} \\
\texttt{\{image\}}

\textbf{================ INSTRUCTIONS ================}

Record all visible information relevant to solving the problem:

\begin{enumerate}
    \item Identify every diagram, graph, table, chart, equation, annotation, and visual object.
    \item Describe geometric objects, including points, lines, rays, segments, angles, polygons, circles, and solids.
    \item Record labels, numbers, symbols, units, arrows, tick marks, angle marks, shading, and colour.
    \item Describe relative positions, alignment, intersection, containment, symmetry, parallelism, and perpendicularity.
    \item For graphs and tables, identify axes, scales, legends, marked points, trends, extrema, and relevant values.
    \item Distinguish explicitly visible information from information that is uncertain or inferred.
    \item Do not assume that a diagram is drawn to scale unless this is explicitly stated.
    \item Do not calculate, interpret, or solve the question.
\end{enumerate}

\textbf{================ OUTPUT FORMAT ================}

\begin{verbatim}
{
  "visual_objects": [],
  "labels_and_symbols": [],
  "measurements": [],
  "spatial_properties": [],
  "graph_or_table_information": [],
  "uncertain_observations": []
}
\end{verbatim}

\end{tcolorbox}


\begin{tcolorbox}[
    colback=bggray,
    colframe=borderblue,
    colbacktitle=headerblue,
    coltitle=white,
    title={\centering \textbf{\benchmarkname{}: Prompt for Mathematical Entity Extraction}},
    arc=10pt,
    boxrule=1pt,
    width=\textwidth,
    enhanced,
    fonttitle=\bfseries,
    left=6pt,
    right=6pt,
    top=6pt,
    bottom=6pt,
    fontupper=\small
]

\textbf{You are a mathematical entity extraction agent.}

Your task is to convert the visual description and question into a structured inventory of all mathematical entities. Do not solve the problem.

\textbf{Return ONLY a valid JSON object.}

\textbf{================ INPUT ================}

\textbf{Question:} \\
\texttt{\{question\}}

\textbf{Visual Analysis:} \\
\texttt{\{visual\_analysis\}}

\textbf{================ INSTRUCTIONS ================}

\begin{enumerate}
    \item Extract every mathematical object mentioned or visible in the input.
    \item Assign a unique and stable identifier to each entity.
    \item Include points, lines, segments, rays, angles, polygons, circles, solids, vectors, functions, variables, constants, sets, sequences, graphs, tables, and physical quantities.
    \item Preserve labels and record aliases when the same entity has multiple references.
    \item Separate explicitly observed entities from inferred entities.
    \item Do not combine distinct objects merely because they have similar appearance.
    \item Do not introduce entities that are not supported by the image or question.
\end{enumerate}

\textbf{================ OUTPUT FORMAT ================}

\begin{verbatim}
{
  "entities": [
    {
      "id": "",
      "type": "",
      "label": "",
      "aliases": [],
      "description": "",
      "source": "observed|inferred",
      "confidence": 0.0
    }
  ]
}
\end{verbatim}

\end{tcolorbox}


\begin{tcolorbox}[
    colback=bggray,
    colframe=borderblue,
    colbacktitle=headerblue,
    coltitle=white,
    title={\centering \textbf{\benchmarkname{}: Prompt for Symbol and Measurement Recognition}},
    arc=10pt,
    boxrule=1pt,
    width=\textwidth,
    enhanced,
    fonttitle=\bfseries,
    left=6pt,
    right=6pt,
    top=6pt,
    bottom=6pt,
    fontupper=\small
]

\textbf{You are a mathematical symbol and measurement recognition agent.}

Your task is to extract every numerical and symbolic item from the image and question. Do not solve the problem.

\textbf{Return ONLY a valid JSON object.}

\textbf{================ INPUT ================}

\textbf{Question:} \\
\texttt{\{question\}}

\textbf{Visual Analysis:} \\
\texttt{\{visual\_analysis\}}

\textbf{Entities:} \\
\texttt{\{entities\}}

\textbf{================ INSTRUCTIONS ================}

\begin{enumerate}
    \item Extract exact values, approximate values, variables, constants, fractions, exponents, subscripts, signs, units, and equations.
    \item Extract visual mathematical notation such as angle marks, congruence marks, tick marks, arrows, equality symbols, and inequality symbols.
    \item Associate each value or symbol with its relevant entity whenever possible.
    \item Distinguish exact values from approximate values.
    \item Distinguish explicitly provided values from quantities that must be inferred.
    \item Mark unclear, ambiguous, or partially visible symbols as uncertain.
    \item Do not perform calculations or infer unstated numerical values.
\end{enumerate}

\textbf{================ OUTPUT FORMAT ================}

\begin{verbatim}
{
  "symbols": [
    {
      "symbol": "",
      "meaning": "",
      "associated_entity": "",
      "value": null,
      "unit": "",
      "exactness": "exact|approximate|unknown",
      "source": "explicit|inferred|uncertain",
      "confidence": 0.0
    }
  ],
  "equations": [],
  "inequalities": [],
  "measurements": []
}
\end{verbatim}

\end{tcolorbox}


\begin{tcolorbox}[
    colback=bggray,
    colframe=borderblue,
    colbacktitle=headerblue,
    coltitle=white,
    title={\centering \textbf{\benchmarkname{}: Prompt for Mathematical Relation Extraction}},
    arc=10pt,
    boxrule=1pt,
    width=\textwidth,
    enhanced,
    fonttitle=\bfseries,
    left=6pt,
    right=6pt,
    top=6pt,
    bottom=6pt,
    fontupper=\small
]

\textbf{You are a mathematical relation extraction agent.}

Your task is to convert the extracted entities, symbols, and visual evidence into formal mathematical relations. Do not solve the problem.

\textbf{Return ONLY a valid JSON object.}

\textbf{================ INPUT ================}

\textbf{Question:} \\
\texttt{\{question\}}

\textbf{Visual Analysis:} \\
\texttt{\{visual\_analysis\}}

\textbf{Entities:} \\
\texttt{\{entities\}}

\textbf{Symbols and Measurements:} \\
\texttt{\{symbols\}}

\textbf{================ INSTRUCTIONS ================}

\begin{enumerate}
    \item Extract spatial, geometric, algebraic, numerical, logical, and contextual relations.
    \item Represent each relation using a subject, relation, and object.
    \item Include relations such as equality, inequality, parallelism, perpendicularity, incidence, containment, adjacency, similarity, congruence, ordering, divisibility, and functional dependence.
    \item Include equations and constraints when they involve multiple entities.
    \item Distinguish directly observed relations from mathematically inferred relations.
    \item Do not assume unmarked properties such as equal lengths, right angles, or parallel lines.
    \item Identify contradictions or relations that cannot be verified from the available evidence.
\end{enumerate}

\textbf{================ OUTPUT FORMAT ================}

\begin{verbatim}
{
  "relations": [
    {
      "subject": "",
      "relation": "",
      "object": "",
      "source": "observed|inferred|uncertain",
      "justification": "",
      "confidence": 0.0
    }
  ],
  "equations": [],
  "constraints": [],
  "possible_contradictions": []
}
\end{verbatim}

\end{tcolorbox}


\begin{tcolorbox}[
    colback=bggray,
    colframe=borderblue,
    colbacktitle=headerblue,
    coltitle=white,
    title={\centering \textbf{\benchmarkname{}: Prompt for Problem Type and Strategy Selection}},
    arc=10pt,
    boxrule=1pt,
    width=\textwidth,
    enhanced,
    fonttitle=\bfseries,
    left=6pt,
    right=6pt,
    top=6pt,
    bottom=6pt,
    fontupper=\small
]

\textbf{You are a mathematical problem classification and strategy selection agent.}

Your task is to identify the mathematical structure of the problem and propose appropriate solution strategies. Do not complete the final solution.

\textbf{Return ONLY a valid JSON object.}

\textbf{================ INPUT ================}

\textbf{Question:} \\
\texttt{\{question\}}

\textbf{Entities:} \\
\texttt{\{entities\}}

\textbf{Symbols and Measurements:} \\
\texttt{\{symbols\}}

\textbf{Relations and Constraints:} \\
\texttt{\{relations\}}

\textbf{================ INSTRUCTIONS ================}

\begin{enumerate}
    \item Classify the problem into one or more mathematical domains.
    \item Possible domains include geometry, algebra, calculus, discrete mathematics, probability, statistics, number theory, coordinate geometry, applied science, optimization, graph theory, and contextual mathematics.
    \item Identify the main task, such as finding a value, proving a statement, comparing quantities, identifying a pattern, interpreting a graph, or selecting an option.
    \item Propose one or more valid solution strategies.
    \item For each strategy, list the facts, definitions, theorems, equations, or assumptions required.
    \item Rank the strategies by suitability.
    \item Do not calculate the final answer.
\end{enumerate}

\textbf{================ OUTPUT FORMAT ================}

\begin{verbatim}
{
  "problem_domains": [],
  "task_type": "",
  "known_quantities": [],
  "unknown_quantities": [],
  "candidate_strategies": [
    {
      "name": "",
      "description": "",
      "required_facts": [],
      "required_theorems": [],
      "required_assumptions": [],
      "suitability": 0.0
    }
  ],
  "recommended_strategy": ""
}
\end{verbatim}

\end{tcolorbox}


\begin{tcolorbox}[
    colback=bggray,
    colframe=borderblue,
    colbacktitle=headerblue,
    coltitle=white,
    title={\centering \textbf{\benchmarkname{}: Prompt for Symbolic Mathematical Derivation}},
    arc=10pt,
    boxrule=1pt,
    width=\textwidth,
    enhanced,
    fonttitle=\bfseries,
    left=6pt,
    right=6pt,
    top=6pt,
    bottom=6pt,
    fontupper=\small
]

\textbf{You are a symbolic mathematical derivation agent.}

Your task is to solve the problem step by step using only the provided evidence and a valid mathematical strategy.

\textbf{Return ONLY a valid JSON object.}

\textbf{================ INPUT ================}

\textbf{Question:} \\
\texttt{\{question\}}

\textbf{Entities:} \\
\texttt{\{entities\}}

\textbf{Symbols and Measurements:} \\
\texttt{\{symbols\}}

\textbf{Relations and Constraints:} \\
\texttt{\{relations\}}

\textbf{Recommended Strategy:} \\
\texttt{\{strategy\}}

\textbf{Answer Choices:} \\
\texttt{\{answer\_choices\}}

\textbf{================ INSTRUCTIONS ================}

\begin{enumerate}
    \item Solve the problem using a logically valid sequence of steps.
    \item Link every step to an observed fact, mathematical relation, definition, theorem, or valid algebraic operation.
    \item Clearly distinguish known quantities, intermediate quantities, and the final quantity.
    \item Do not assume that a diagram is drawn to scale.
    \item Do not introduce unstated values or properties.
    \item Preserve exact expressions before giving decimal approximations.
    \item Track units and signs throughout the derivation.
    \item Consider all relevant cases when the problem allows multiple solutions.
    \item If the available information is insufficient, state this explicitly.
\end{enumerate}

\textbf{================ OUTPUT FORMAT ================}

\begin{verbatim}
{
  "solution_steps": [
    {
      "step": 1,
      "expression": "",
      "operation": "",
      "justification": "",
      "result": ""
    }
  ],
  "intermediate_results": [],
  "candidate_final_answers": [],
  "assumptions_used": [],
  "insufficient_information": false
}
\end{verbatim}

\end{tcolorbox}


\begin{tcolorbox}[
    colback=bggray,
    colframe=borderblue,
    colbacktitle=headerblue,
    coltitle=white,
    title={\centering \textbf{\benchmarkname{}: Prompt for Quantitative Verification}},
    arc=10pt,
    boxrule=1pt,
    width=\textwidth,
    enhanced,
    fonttitle=\bfseries,
    left=6pt,
    right=6pt,
    top=6pt,
    bottom=6pt,
    fontupper=\small
]

\textbf{You are an independent mathematical verification agent.}

Your task is to check the proposed derivation and final answer independently. Do not accept the derivation merely because it appears plausible.

\textbf{Return ONLY a valid JSON object.}

\textbf{================ INPUT ================}

\textbf{Question:} \\
\texttt{\{question\}}

\textbf{Proposed Derivation:} \\
\texttt{\{derivation\}}

\textbf{Proposed Answer:} \\
\texttt{\{proposed\_answer\}}

\textbf{Original Evidence:} \\
\texttt{\{evidence\}}

\textbf{================ INSTRUCTIONS ================}

\begin{enumerate}
    \item Recompute all important arithmetic and algebraic transformations.
    \item Verify substitutions and simplifications.
    \item Check units, dimensions, signs, domains, and numerical precision.
    \item For geometry, verify angle sums, lengths, areas, volumes, coordinates, and stated configurations.
    \item For graphs and tables, verify that the answer agrees with the relevant values and scales.
    \item Check whether the final answer satisfies the original equations and constraints.
    \item Identify the first incorrect step if an error exists.
    \item Do not change the answer silently. Report every disagreement.
\end{enumerate}

\textbf{================ OUTPUT FORMAT ================}

\begin{verbatim}
{
  "verification_status": "verified|partially_verified|rejected",
  "recomputed_results": [],
  "consistent_steps": [],
  "incorrect_steps": [],
  "unit_check": "passed|failed|not_applicable",
  "constraint_check": "passed|failed|not_applicable",
  "final_answer_check": "passed|failed|uncertain",
  "verification_notes": ""
}
\end{verbatim}

\end{tcolorbox}


\begin{tcolorbox}[
    colback=bggray,
    colframe=borderblue,
    colbacktitle=headerblue,
    coltitle=white,
    title={\centering \textbf{\benchmarkname{}: Prompt for Theorem and Constraint Checking}},
    arc=10pt,
    boxrule=1pt,
    width=\textwidth,
    enhanced,
    fonttitle=\bfseries,
    left=6pt,
    right=6pt,
    top=6pt,
    bottom=6pt,
    fontupper=\small
]

\textbf{You are a mathematical theorem and constraint checking agent.}

Your task is to determine whether the proposed reasoning uses valid mathematical assumptions and theorems.

\textbf{Return ONLY a valid JSON object.}

\textbf{================ INPUT ================}

\textbf{Question:} \\
\texttt{\{question\}}

\textbf{Entities and Relations:} \\
\texttt{\{relations\}}

\textbf{Proposed Derivation:} \\
\texttt{\{derivation\}}

\textbf{================ INSTRUCTIONS ================}

\begin{enumerate}
    \item Identify every theorem, definition, formula, and assumption used.
    \item Check whether each theorem is applicable under the stated conditions.
    \item Check triangle inequalities, angle conditions, domain restrictions, denominator restrictions, and probability bounds when relevant.
    \item Check whether proportionality, similarity, congruence, symmetry, or conservation laws are properly justified.
    \item Check whether the reasoning treats a visual appearance as a mathematical fact without evidence.
    \item Check whether all cases and boundary conditions have been considered.
    \item Report unsupported assumptions and invalid theorem applications explicitly.
\end{enumerate}

\textbf{================ OUTPUT FORMAT ================}

\begin{verbatim}
{
  "theorems_and_definitions_used": [],
  "valid_applications": [],
  "invalid_applications": [],
  "unsupported_assumptions": [],
  "missing_constraints": [],
  "boundary_cases": [],
  "overall_status": "valid|partially_valid|invalid",
  "explanation": ""
}
\end{verbatim}

\end{tcolorbox}


\begin{tcolorbox}[
    colback=bggray,
    colframe=borderblue,
    colbacktitle=headerblue,
    coltitle=white,
    title={\centering \textbf{\benchmarkname{}: Prompt for Mathematical Error Diagnosis}},
    arc=10pt,
    boxrule=1pt,
    width=\textwidth,
    enhanced,
    fonttitle=\bfseries,
    left=6pt,
    right=6pt,
    top=6pt,
    bottom=6pt,
    fontupper=\small
]

\textbf{You are a mathematical error diagnosis and revision agent.}

Your task is to identify the source of an incorrect or uncertain solution and provide a corrected reasoning path.

\textbf{Return ONLY a valid JSON object.}

\textbf{================ INPUT ================}

\textbf{Question:} \\
\texttt{\{question\}}

\textbf{Evidence:} \\
\texttt{\{evidence\}}

\textbf{Derivation:} \\
\texttt{\{derivation\}}

\textbf{Verification:} \\
\texttt{\{verification\}}

\textbf{Constraint Check:} \\
\texttt{\{constraint\_check\}}

\textbf{================ INSTRUCTIONS ================}

\begin{enumerate}
    \item Identify the earliest incorrect or unsupported step.
    \item Classify each error using one or more of the following categories:
    \begin{itemize}
        \item visual misidentification
        \item symbol recognition error
        \item entity association error
        \item relation extraction error
        \item invalid theorem selection
        \item unsupported assumption
        \item missing case
        \item algebraic error
        \item arithmetic error
        \item unit inconsistency
        \item answer formatting error
    \end{itemize}
    \item Explain why the step is incorrect.
    \item Replace the incorrect step with a valid step.
    \item Recompute all downstream results affected by the correction.
    \item If the problem cannot be solved reliably, state the exact source of uncertainty.
\end{enumerate}

\textbf{================ OUTPUT FORMAT ================}

\begin{verbatim}
{
  "error_found": true,
  "error_categories": [],
  "first_incorrect_step": null,
  "error_explanation": "",
  "corrected_steps": [],
  "corrected_final_answer": null,
  "remaining_uncertainty": ""
}
\end{verbatim}

\end{tcolorbox}


\begin{tcolorbox}[
    colback=bggray,
    colframe=borderblue,
    colbacktitle=headerblue,
    coltitle=white,
    title={\centering \textbf{\benchmarkname{}: Prompt for Unified Mathematical Representation}},
    arc=10pt,
    boxrule=1pt,
    width=\textwidth,
    enhanced,
    fonttitle=\bfseries,
    left=6pt,
    right=6pt,
    top=6pt,
    bottom=6pt,
    fontupper=\small
]

\textbf{You are a mathematical representation standardization agent.}

Your task is to consolidate all intermediate outputs into one consistent,
machine readable representation.

\textbf{Return ONLY a valid JSON object.}

\textbf{================ INPUT ================}

\textbf{Visual Analysis:} \\
\texttt{\{visual\_analysis\}}

\textbf{Entities:} \\
\texttt{\{entities\}}

\textbf{Symbols:} \\
\texttt{\{symbols\}}

\textbf{Relations:} \\
\texttt{\{relations\}}

\textbf{Strategy:} \\
\texttt{\{strategy\}}

\textbf{Derivation:} \\
\texttt{\{derivation\}}

\textbf{Verification:} \\
\texttt{\{verification\}}

\textbf{Error Diagnosis:} \\
\texttt{\{error\_diagnosis\}}

\textbf{================ INSTRUCTIONS ================}

\begin{enumerate}
    \item Consolidate all information without losing source attribution.
    \item Preserve the distinction between observed, inferred, derived, and uncertain information.
    \item Use consistent entity identifiers throughout the representation.
    \item Remove duplicated entries while preserving meaningful alternatives.
    \item Preserve all relevant equations, constraints, assumptions, derivation steps, and verification results.
    \item Do not introduce new mathematical facts.
    \item If two agents disagree, retain both claims and record the disagreement explicitly.
\end{enumerate}

\textbf{================ OUTPUT FORMAT ================}

\begin{verbatim}
{
  "visual_entities": [],
  "symbols": [],
  "measurements": [],
  "relations": [],
  "equations": [],
  "constraints": [],
  "problem_type": {},
  "candidate_strategies": [],
  "derivation": [],
  "verification": {},
  "error_diagnosis": {},
  "disagreements": [],
  "uncertainties": []
}
\end{verbatim}

\end{tcolorbox}


\begin{tcolorbox}[
    colback=bggray,
    colframe=borderblue,
    colbacktitle=headerblue,
    coltitle=white,
    title={\centering \textbf{\benchmarkname{}: Prompt for Final Mathematical Reasoning}},
    arc=10pt,
    boxrule=1pt,
    width=\textwidth,
    enhanced,
    fonttitle=\bfseries,
    left=6pt,
    right=6pt,
    top=6pt,
    bottom=6pt,
    fontupper=\small
]

\textbf{You are the final mathematical reasoning agent.}

Your task is to provide the most accurate answer using the standardized mathematical representation and the original question.

\textbf{Return ONLY a valid JSON object.}

\textbf{================ INPUT ================}

\textbf{Question:} \\
\texttt{\{question\}}

\textbf{Answer Choices:} \\
\texttt{\{answer\_choices\}}

\textbf{Unified Representation:} \\
\texttt{\{unified\_representation\}}

\textbf{================ INSTRUCTIONS ================}

\begin{enumerate}
    \item Use the visual evidence, extracted entities, equations, relations, constraints, and verified derivation.
    \item Select the correct answer for multiple choice questions.
    \item Produce the final mathematical value, expression, statement, or classification for open ended questions.
    \item Use semantic equivalence when the response is expressed differently from the expected answer.
    \item Include only the essential reasoning needed to support the answer.
    \item Preserve exact forms when possible and provide approximations only when appropriate.
    \item Include units when they are required.
    \item Do not rely on unsupported visual assumptions.
    \item If the evidence is insufficient or contradictory, report the uncertainty rather than inventing an answer.
\end{enumerate}

\textbf{================ OUTPUT FORMAT ================}

\begin{verbatim}
{
  "final_answer": "",
  "selected_option": null,
  "answer_type": "multiple_choice|open_ended|uncertain",
  "reasoning": "",
  "supporting_steps": [],
  "confidence": 0.0,
  "uncertainty": ""
}
\end{verbatim}

\end{tcolorbox}

\clearpage
\newpage
\clearpage
\newpage

\section{Representative Benchmark Samples Across All Tasks} \label{sec:examples}
Here (including supplementary PDF) we include at least one example (with responses from different models).

\begin{figure}[h]
    \centering
    \includegraphics[width=\textwidth,page=1]{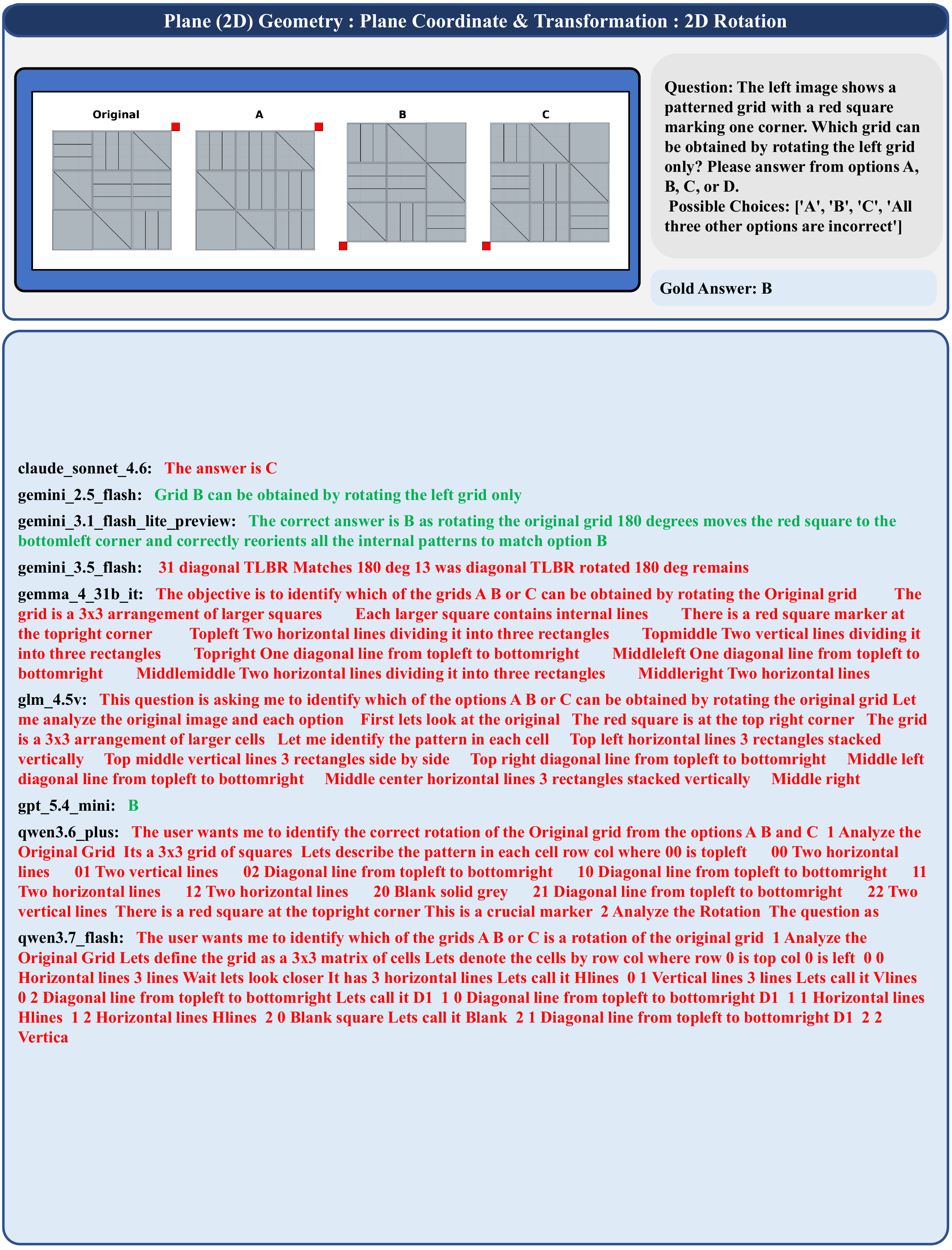}
    \caption{Example from the benchmark and evaluation results. \textcolor{red}{Red} denotes incorrect and \textcolor{green}{Green} denotes correct answer marked by the judge model.}
\end{figure}

\begin{figure}[t]
    \centering
    \includegraphics[width=\textwidth,page=2]{figures/examples.pdf}
    \caption{Example from the benchmark and evaluation results. \textcolor{red}{Red} denotes incorrect and \textcolor{green}{Green} denotes correct answer marked by the judge model.}
\end{figure}

\begin{figure}[t]
    \centering
    \includegraphics[width=0.9 \textwidth,page=3]{figures/examples.pdf}
    \caption{Example from the benchmark and evaluation results. \textcolor{red}{Red} denotes incorrect and \textcolor{green}{Green} denotes correct answer marked by the judge model.}
\end{figure}

\begin{figure}[t]
    \centering
    \includegraphics[width=0.9 \textwidth,page=4]{figures/examples.pdf}
    \caption{Example from the benchmark and evaluation results. \textcolor{red}{Red} denotes incorrect and \textcolor{green}{Green} denotes correct answer marked by the judge model.}
\end{figure}

\begin{figure}[t]
    \centering
    \includegraphics[width=0.9 \textwidth,page=5]{figures/examples.pdf}
    \caption{Example from the benchmark and evaluation results. \textcolor{red}{Red} denotes incorrect and \textcolor{green}{Green} denotes correct answer marked by the judge model.}
\end{figure}

\end{document}